\documentclass[10pt,twocolumn,letterpaper]{article}
\usepackage[pagenumbers]{cvpr}

\usepackage{amsmath, amssymb, bm}
\usepackage{booktabs, array, multirow}
\usepackage{colortbl}
\usepackage{xcolor}
\usepackage{dblfloatfix}
\definecolor{headline}{HTML}{FAEEDA}
\definecolor{gainpos}{HTML}{3B6D11}
\definecolor{gainneg}{HTML}{A32D2D}
\providecommand{\g}[1]{\textcolor{gainpos}{#1}}
\providecommand{\bd}[1]{\textcolor{gainpos}{\textbf{#1}}}
\providecommand{\bad}[1]{\textcolor{gainneg}{#1}}
\providecommand{\ns}[1]{\textcolor{gray}{#1}}
\newcommand{\lecat}{\textsc{Lecat}}
\newcommand{\geo}{\textsc{Lecat}-Geo}
\newcommand{\generic}{\textsc{Lecat}-generic}
\newcommand{\fulllpd}{\textsc{Lecat}-full/LPD}
\renewcommand{\floatpagefraction}{0.75}

\newcommand{\clickurl}[1]{\\url{#1}}
\definecolor{pendbg}{HTML}{FFF4E5}\definecolor{pendfr}{HTML}{C05600}

\usepackage{graphicx}
\usepackage{placeins}
\newcommand{\supponly}[2]{#2}

\definecolor{cvprblue}{rgb}{0.21,0.49,0.74}
\usepackage[pagebackref,breaklinks,colorlinks,allcolors=cvprblue]{hyperref}

\title{LECAT: Latent Error Correction for Atmospheric Turbulence Video Restoration}
\author{Pratyush Uppuluri \quad Naman Saxena \quad Shubhankar Jape \quad Zubin Jacob \quad Vaneet Aggarwal\\
Purdue University, West Lafayette, IN, USA\\
{\tt\small \{puppulur, saxen147, sjape, zjacob, vaneet\}@purdue.edu}}

\begin{document}
\maketitle

\begin{abstract}
Atmospheric turbulence causes local warping, blur, and frame-to-frame instability that can persist in restored video. We introduce Latent Error Correction for Atmospheric Turbulence (LECAT), a module that adjusts the features a video restoration model passes to its decoder. The same decoder reconstructs the video from both the original and the adjusted features. The model computes a weighted average of the two reconstructions, predicting a separate weight for each pixel. We train LECAT and the restoration model together and keep their parameters fixed at test time. Across nine comparisons spanning three restoration models and three datasets (ATSyn, TSRWGAN, and TMT), models trained with LECAT improve peak signal-to-noise ratio significantly in eight comparisons, by up to $+0.41$\,dB, over the same models trained separately without LECAT. On a subset of ATSyn videos, both models tested for temporal stability show less jitter in tracked points and less frame-to-frame variation in optical flow. The LECAT module is lightweight, adding $0.21$ million parameters to MambaTM, a $2.95\%$ increase.
\end{abstract}

\section{Introduction}
Atmospheric turbulence makes long-range video difficult to restore because fluctuations in the air cause local warping and blur that vary from frame to frame and interact with scene motion~\citep{turbsurvey,tiltblur}. Recent methods use techniques such as frame alignment and recurrent processing to reduce these distortions~\citep{tmt,datum,mambatm,rmfat,turbsegres}. Even after restoration, local warping and jitter can remain. We ask whether a small correction module trained alongside an existing model can reduce these remaining errors by adjusting the features the model already passes to its decoder. We study this question across state-space, transformer, and convolutional video restoration models.

\begin{figure*}[!t]
\centering
\includegraphics[width=\textwidth]{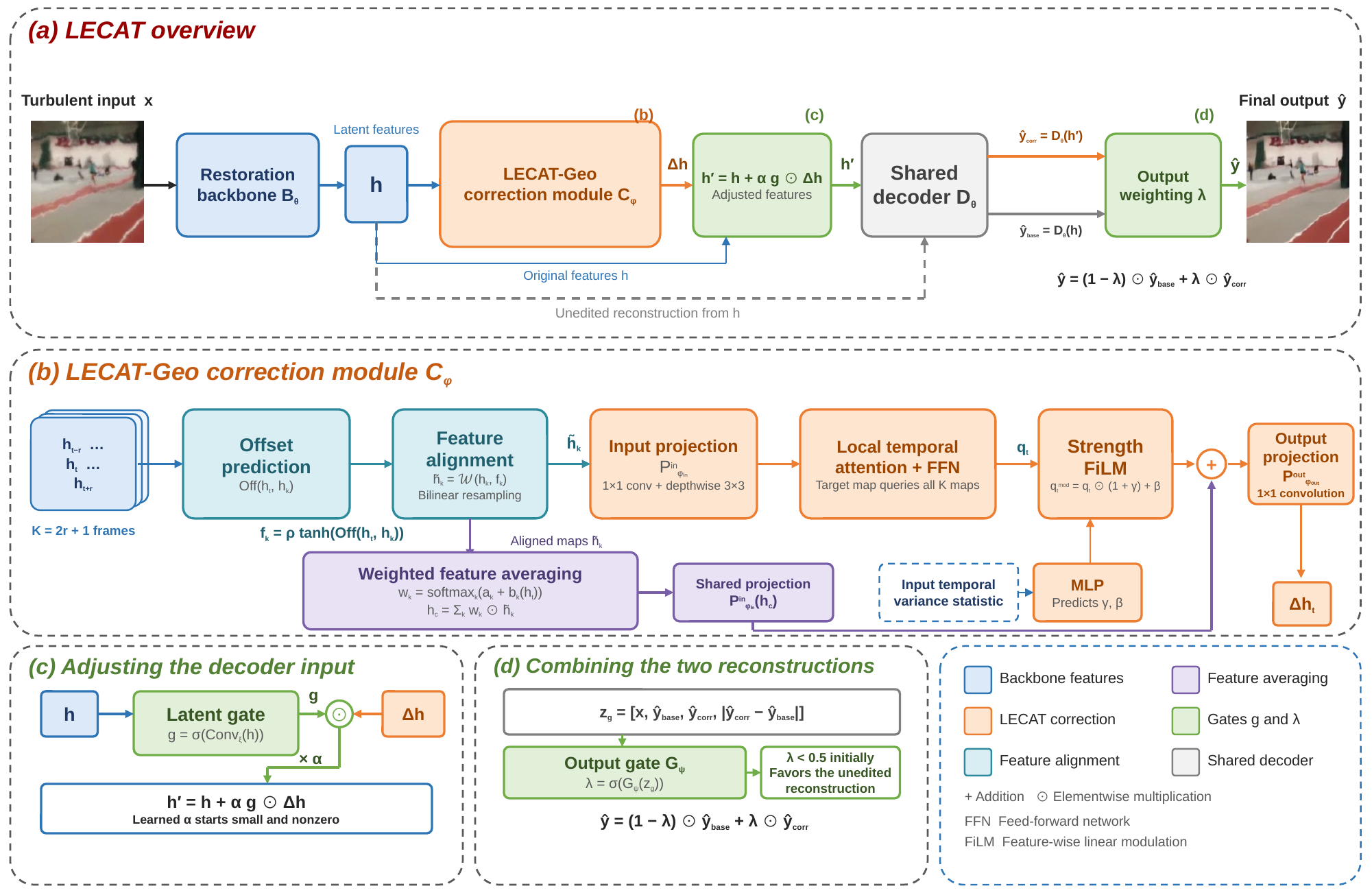}
\caption{\textbf{\lecat{} overview.} (a) The shared decoder reconstructs the video from the original features $h$ and adjusted features $h'$. (b) For each frame $t$, \geo{} aligns neighboring feature maps and uses local temporal attention, feature-wise linear modulation (FiLM), and weighted feature averaging to predict $\Delta h_t$. (c) The latent gate $g$ and learned scale $\alpha$ weight the full adjustment $\Delta h$ before it is added to $h$. (d) The output gate $G_\psi$ predicts a weight $\lambda$ per pixel to combine the two reconstructions.}
\label{fig:arch}
\end{figure*}

We propose Latent Error Correction for Atmospheric Turbulence (\lecat{}), a small module trained jointly with an existing video restoration model (Fig.~\ref{fig:arch}). We place \lecat{} just before the decoder so it can use information the model has already combined across frames and adjust the features before the video is reconstructed. Both feature sets pass through the same decoder. The final output is a weighted average of these two reconstructions, with a weight predicted for each pixel. In the geometry-aware version, \geo{}, the module aligns features from nearby frames, uses their weighted average as a reference, and adapts its adjustments to how much the input varies across frames.

We test the generality of \lecat{} on three backbone families, state-space (MambaTM~\citep{mambatm}), transformer (VRT-T~\citep{vrt}) and convolutional (SimpleUNet3D), and on three turbulence datasets (ATSyn, TSRWGAN, TMT). Each \lecat{} model is compared with a separately trained twin of the same backbone that shares its data, initialization seed, and number of updates. Checkpoints are selected on validation data and test videos are evaluated in pairs. PSNR improves significantly in eight of nine comparisons, with gains of up to $0.41$\,dB. MambaTM with \geo{} also achieves higher structural similarity (SSIM) and lower perceptual distance (LPIPS) on all three datasets. On ATSyn, MambaTM with \geo{} improves PSNR on $91\%$ of test videos and at all three turbulence levels (weak, medium, and strong), with $0.21$ million additional parameters ($2.95\%$). After 77,000 training updates, the ATSyn PSNR gain was $0.105$\,dB (Sec.~\ref{sec:results}).

We check whether restored videos are steadier and whether they preserve the motion in the clean videos. On ATSyn, MambaTM and VRT-T both show less jitter and less frame-to-frame variation in estimated motion when trained with \lecat{}. On a subset of ATSyn clips, MambaTM with \geo{} also matches the motion of visual features in the clean videos more closely than MambaTM alone. These gains come from models whose weights stay fixed across test videos. ConVRT~\citep{convrt} instead improves temporal consistency by fitting a representation to each test video. We also show a qualitative example on real long-range footage\supponly{}{ (Supplementary Sec.~\ref{sec:supp_real_nogt})}.

\smallskip
\noindent\textbf{Contributions.}
\begin{itemize}
\itemsep0.15em
\item We propose \lecat{}, a small module that adjusts the features an existing video restoration model passes to its decoder. Decoding both versions of the features with the same decoder gives two reconstructions, which the model averages with a weight predicted at each pixel.
\item We evaluate \lecat{} on three video restoration models and three turbulence datasets. Compared with the same models trained separately without \lecat{}, PSNR improves significantly in eight of nine comparisons, with gains of up to $0.41$\,dB.
\item On ATSyn, MambaTM and VRT-T trained with \lecat{} produce steadier videos, and MambaTM with \geo{} more closely reproduces the motion in the clean reference.
\end{itemize}

\section{Related Work}

\noindent\textbf{Restoring video through turbulence.}
Classical approaches align distorted frames, select the clearest observations, and deblur the resulting image~\citep{rethinkingatm}. Learned restorers incorporate these ideas in different ways. TMT separates geometric correction from deblurring~\citep{tmt}, while DATUM uses alignment and recurrence to draw on information from many frames~\citep{datum}. MambaTM uses a learned representation of phase distortion to guide a state-space model~\citep{mambatm}. RMFAT processes features at multiple scales and uses recurrence to restore video with two inputs at a time~\citep{rmfat}. These designs improve how a model reconstructs a video from distorted observations. We study whether a small module can refine the features that an existing restoration model has already built.

\noindent\textbf{Refining features before reconstruction.}
Alignment and feature propagation help restoration models gather useful information from neighboring frames~\citep{edvr,basicvsrpp,rvrt}. The resulting features can still carry degradation. Huang et al.~\citep{ncfl} address this problem in general video restoration by using learned compression to filter noisy temporal features. \lecat{} draws on the idea of a small trainable module from adapter work~\citep{adapters,resadapt}. We train it jointly with the restoration model and place it just before the decoder, where features already contain information from several frames. The geometry-aware version aligns nearby features and adjusts them using feature modulation~\citep{film}. The same decoder produces a reconstruction from each version of the features, and the model learns how much to use from each reconstruction at every pixel. In MambaTM, learned phase-distortion features still guide the backbone, while the added module receives no separate phase-distortion input.

\noindent\textbf{Preserving motion across frames.}
Good reconstructions also need to preserve how the scene moves. ConVRT separates scene content from deformation and constrains rapid changes in deformation when fitting a representation to each video~\citep{convrt}. This work motivates checking motion across frames as well as the quality of individual frames. We evaluate motion in videos restored with fixed weights by comparing the paths of visual features with those in the clean reference. \supponly{}{Supplementary Sec.~\ref{sec:supp_related} discusses additional restoration methods and test-time adaptation.}

\section{Problem Setting and Method}

\noindent\textbf{Problem setting.}
Let $x$ be a video distorted by atmospheric turbulence and $y$ its clean target when paired training data are available. Let $B_\theta$ be the part of the restoration backbone that combines information across frames and $D_\theta$ its decoder, with $\theta$ denoting the backbone's trainable parameters. We call the features passed from $B_\theta$ to $D_\theta$ the latent features $h$. Decoding them directly gives the unedited reconstruction $\hat y_{\mathrm{base}}$,
\begin{equation}
h=B_\theta(x),\qquad \hat y_{\mathrm{base}}=D_\theta(h).
\end{equation}
For backbones with encoder skip connections, both decoder passes receive the same skip features. We measure gains against a separate run of the backbone alone at the same training iteration.

\subsection{Adjusting the decoder input}
In \lecat{}, a correction module $C_\phi$ with trainable parameters $\phi$ predicts an additive change $\Delta h$ to the latent features (Fig.~\ref{fig:arch}a,c). Its optional input $c$ provides extra information, such as a measure of how much the input video varies across frames. A learned scalar $\alpha$, initialized to a small nonzero value, controls the overall size of the change. Let $\mathrm{Conv}_{\xi}$ be a pointwise convolution with trainable parameters $\xi$, and let $\sigma$ be the sigmoid. The latent gate is $g=\sigma(\mathrm{Conv}_{\xi}(h))$. Each entry of $g$ weights the correction $\Delta h$ at one feature location and channel. With $\odot$ denoting elementwise multiplication, the adjusted features $h'$ are
\begin{equation}
\Delta h=C_\phi(h,c),\qquad h'=h+\alpha\,g\odot\Delta h.
\label{eq:latent_update}
\end{equation}
The same decoder produces the edited reconstruction $\hat y_{\mathrm{corr}}=D_\theta(h')$.
Section~\ref{sec:output_weighting} describes how we combine the two reconstructions.

\subsection{Computing the feature adjustment}
For a target frame $t$, \geo{} uses $r$ neighboring frames on each side. We write $K=2r+1$ for the total number of frames and $h_k$ for the feature map at frame $k$, where $k=t-r,\dots,t+r$ (Fig.~\ref{fig:arch}b).

\noindent\textbf{Feature alignment.}
For each neighbor $k\ne t$, a convolutional network $\mathrm{Off}$ uses the concatenated maps $h_t$ and $h_k$ to predict a displacement field $f_k$. Its two components give horizontal and vertical offsets at each feature location. The scale $\rho>0$ bounds the magnitude of each offset. Bilinear resampling $\mathcal W$ uses $f_k$ to align $h_k$, producing $\tilde h_k$,
\begin{equation}
f_k=\rho\,\tanh\!\big(\mathrm{Off}(h_t,h_k)\big),\qquad
\tilde h_k=\mathcal W(h_k,f_k).
\label{eq:feature_alignment}
\end{equation}
The target map $h_t$ stays fixed, so $\tilde h_t=h_t$.

\noindent\textbf{Local temporal attention and FiLM.}
The input and output projections have trainable parameters $\phi_{\mathrm{in}}$ and $\phi_{\mathrm{out}}$ within $\phi$. The shared input projection $P^{\mathrm{in}}_{\phi_{\mathrm{in}}}$ maps $\tilde h_k$ to the correction module's channel dimension. At each location, multi-head attention uses $P^{\mathrm{in}}_{\phi_{\mathrm{in}}}(\tilde h_t)$ to query all $K$ projected features $P^{\mathrm{in}}_{\phi_{\mathrm{in}}}(\tilde h_k)$. A feed-forward network then produces $q_t$. Both operations normalize their inputs and add their outputs to the original inputs.

To let the adjustment depend on how much the input varies over time, a small multilayer perceptron takes a scalar derived from the input video's temporal variance. It predicts a scale adjustment $\gamma$ and an offset $\beta$ for each channel. This feature-wise linear modulation (FiLM) produces the modulated features $q_t^{\mathrm{mod}}$,
\begin{equation}
q_t^{\mathrm{mod}}=q_t\odot(1+\gamma)+\beta.
\end{equation}
We call this step \emph{strength FiLM}. Gradients do not pass through the variance statistic. Initially, $\gamma=\beta=0$, so $q_t^{\mathrm{mod}}=q_t$.

\noindent\textbf{Weighted feature averaging and residual prediction.}
In parallel, the module forms a weighted average $h_c$ of the aligned maps $\tilde h_k$, which we call the \emph{canonical anchor}. For each frame index $k$, a learned scalar $a_k$ and a location-dependent score $b_k(h_t)$ determine the weight map $w_k$. A softmax normalizes the scores across the $K$ frames at each feature location,
\begin{equation}
w_k=\mathrm{softmax}_k\!\big(a_k+b_k(h_t)\big),\quad
h_c=\sum_{k=t-r}^{t+r}w_k\odot\tilde h_k.
\end{equation}
At each feature location, $w_k$ is shared across channels. The scores start at zero, so initially $w_k=1/K$. We add the projected average $P^{\mathrm{in}}_{\phi_{\mathrm{in}}}(h_c)$ to $q_t^{\mathrm{mod}}$. The output projection $P^{\mathrm{out}}_{\phi_{\mathrm{out}}}$ maps the sum back to the backbone's channel dimension, giving the frame-$t$ adjustment $\Delta h_t$,
\begin{equation*}
\Delta h_t=P^{\mathrm{out}}_{\phi_{\mathrm{out}}}\!\left(q_t^{\mathrm{mod}}+P^{\mathrm{in}}_{\phi_{\mathrm{in}}}(h_c)\right).
\end{equation*}
Thus $\Delta h_t=[C_\phi(h,c)]_t$ is the frame-$t$ slice of $\Delta h$ in Eq.~\eqref{eq:latent_update}.

\subsection{Combining the two reconstructions}
\label{sec:output_weighting}
A three-layer convolutional network $G_\psi$, with trainable parameters $\psi$, predicts a weight $\lambda$ for the edited reconstruction $\hat y_{\mathrm{corr}}$ at each output pixel. We call this network the output gate (Fig.~\ref{fig:arch}d). The input $z_g=[x,\hat y_{\mathrm{base}},\hat y_{\mathrm{corr}},|\hat y_{\mathrm{corr}}-\hat y_{\mathrm{base}}|]$ concatenates the turbulent video, the two reconstructions, and their elementwise absolute difference along the channel dimension.
The final reconstruction $\hat y$ uses the same weight for all color channels at each pixel,
\begin{equation}
\lambda=\sigma(G_\psi(z_g)),\quad
\hat y=(1-\lambda)\odot\hat y_{\mathrm{base}}+\lambda\odot\hat y_{\mathrm{corr}}.
\label{eq:gate}
\end{equation}
The last layer of $G_\psi$ starts with zero weights and a negative bias, so the initial weighting favors the unedited reconstruction ($\lambda<0.5$). We train the weighting network jointly with the correction module and backbone using the restoration objective on $\hat y$.

\subsection{Variants and backbones}
We evaluate three variants to compare ways of using neighboring features and phase-distortion information. 1)~\generic{} uses local temporal attention over neighboring feature maps. 2)~\geo{} adds feature alignment (Eq.~\eqref{eq:feature_alignment}) and weighted feature averaging. 3)~\fulllpd{} also gives the correction module direct access to MambaTM's latent phase-distortion representation (LPD), which the backbone already uses to produce $h$. The correction module uses LPD to initialize the offsets $f_k$ and can also use LPD features to compute $\Delta h$ (Supplementary Sec.~\ref{sec:supp_lpd_ablation}). \lecat{} adjusts features immediately before decoding in MambaTM, VRT-T, and SimpleUNet3D. Supplementary Sec.~\ref{sec:supp_backbone_configs} gives the backbone-specific configurations. \supponly{Supplementary Table~\ref{tab:implementation_selected} lists the exact insertion sites.}{Supplementary Figs.~\ref{fig:insertion} and~\ref{fig:insertion_hosts} show the exact insertion sites.}

\subsection{Training objective}
For each backbone, the runs with and without \lecat{} share the same restoration loss $\mathcal L_{\mathrm{host}}$. We evaluate reconstruction losses on the final prediction $\hat y$ and the clean target $y$. The Charbonnier loss is $\mathcal L_{\mathrm{char}}(\hat y,y)=\tfrac{1}{N}\sum_{i=1}^{N}\sqrt{(\hat y_i-y_i)^2+\epsilon^2}$, where $i$ indexes the $N$ elements of the video and $\epsilon=10^{-3}$.

MambaTM also uses the perceptual loss $\mathcal L_{\mathrm{LPIPS}}$~\citep{lpips}, a turbulence consistency loss $\mathcal L_{\mathrm{returb}}$, and a Kullback--Leibler (KL) divergence term $\mathcal L_{\mathrm{KL}}$ from its original objective~\citep{mambatm}. The consistency loss uses MambaTM's latent phase-distortion representation $z$ to simulate turbulence on $y$ and enforce consistency with the observed input $x$ and its tilt field. With loss weights $\eta$, $\mu$, and $\kappa$, the MambaTM restoration loss is
\begin{align}
\mathcal L_{\mathrm{host}}(\hat y,y,x,z) ={}&
\mathcal L_{\mathrm{char}}(\hat y,y)
+\eta\,\mathcal L_{\mathrm{LPIPS}}(\hat y,y)\nonumber\\
&+\mu\big(\mathcal L_{\mathrm{returb}}(y,x;z)+\kappa\,\mathcal L_{\mathrm{KL}}(z)\big).
\end{align}
For VRT-T and SimpleUNet3D, $\mathcal L_{\mathrm{host}}$ uses only $\hat y$ and $y$ in a Charbonnier-based loss (Supplementary Sec.~\ref{sec:supp_repro}).

Let $\mathcal R_{\mathrm{corr}}(\Delta h)$ denote the penalties on the feature correction $\Delta h$. For MambaTM, these penalize the size of $\Delta h$ and how much it changes between consecutive frames. For VRT-T and SimpleUNet3D, $\mathcal R_{\mathrm{corr}}(\Delta h)=0$. The total training loss for \lecat{} is
\begin{equation}
\mathcal L_{\mathrm{LECAT}}(\hat y,y,x,z,\Delta h)
=\mathcal L_{\mathrm{host}}(\hat y,y,x,z)+\mathcal R_{\mathrm{corr}}(\Delta h).
\end{equation}
Supplementary Sec.~\ref{sec:supp_backbone_configs} gives the penalty terms and weights.

\section{Experiments}
\definecolor{gainpos}{HTML}{2F6B12}
\definecolor{headline}{HTML}{FBEFD8}
\definecolor{lecatac}{HTML}{B5530A}
\begin{table*}[t]
\caption{\textbf{Per-video gains from \lecat{} over each backbone's baseline} (nine primary comparisons and one exploratory DATUM comparison). Positive gains indicate improvement. LPIPS gain is the baseline score minus the score with \lecat{}. The PSNR win rate is the percentage of test videos with higher PSNR with \lecat{}. $N{=}100/1000/100$ test videos (ATSyn/TSRWGAN/TMT, with $N{=}90$ for VRT-T on ATSyn). Grey \textit{ns} marks Wilcoxon $p{\ge}0.05$. The star ($\bigstar$) and shading mark rows for MambaTM with \geo{}. $^{\ddagger}$DATUM uses one seed and saved outputs, with an incomplete audit of its resumed training run and source (Sec.~\ref{sec:results}).}
\label{tab:primary_gains}
\centering
\setlength{\tabcolsep}{4pt}\renewcommand{\arraystretch}{1.10}\small
\begin{tabular}{l l c c c c c}
\toprule
\textbf{Data} & \textbf{Backbone} & \textbf{PSNR}$_{\text{base}\to\text{+LECAT}}$ & \textbf{$\Delta$PSNR} & \textbf{$\Delta$SSIM} & \textbf{$\Delta$LPIPS} & \textbf{PSNR win rate} \\
\midrule
\multirow{4}{*}{\textbf{ATSyn}}
 & SimpleUNet3D & $27.41\!\to\!27.44$ & \textcolor{gainpos}{$+0.030$} & $+.0010$ & $+.0011$ & 73\% \\
 & VRT-T        & $27.04\!\to\!27.25$ & \textcolor{gainpos}{$+0.202$} & $+.0061$ & $+.0034$ & 94\% \\
 & DATUM$^{\ddagger}$ & $27.12\!\to\!27.13$ & \textcolor{gray}{$+0.010^{\text{ns}}$} & $+.0015$ & $+.0021$ & 53\% \\
\rowcolor{headline} & \textcolor{lecatac}{\textbf{MambaTM\,$\cdot$\,\geo{}\;$\bigstar$}} & $\mathbf{27.60\!\to\!27.96}$ & \textcolor{gainpos}{$\mathbf{+0.366}$} & $\mathbf{+.0139}$ & $\mathbf{+.0195}$ & \textbf{91\%} \\
\midrule
\multirow{3}{*}{\textbf{TSRWGAN}}
 & SimpleUNet3D & $29.30\!\to\!29.47$ & \textcolor{gainpos}{$+0.164$} & $+.0029$ & $+.0007$ & 66\% \\
 & VRT-T        & $30.14\!\to\!30.33$ & \textcolor{gainpos}{$+0.188$} & $+.0013$ & \textcolor{gray}{$+.0003^{\text{ns}}$} & 69\% \\
\rowcolor{headline} & \textcolor{lecatac}{\textbf{MambaTM\,$\cdot$\,\geo{}\;$\bigstar$}} & $\mathbf{28.21\!\to\!28.62}$ & \textcolor{gainpos}{$\mathbf{+0.412}$} & $\mathbf{+.0063}$ & $\mathbf{+.0012}$ & \textbf{74\%} \\
\midrule
\multirow{3}{*}{\textbf{TMT}}
 & SimpleUNet3D & $26.86\!\to\!26.88$ & \textcolor{gray}{$+0.015^{\text{ns}}$} & $+.0025$ & $+.0022$ & 57\% \\
 & VRT-T        & $26.89\!\to\!26.94$ & \textcolor{gainpos}{$+0.048$} & $+.0016$ & $+.0012$ & 77\% \\
\rowcolor{headline} & \textcolor{lecatac}{\textbf{MambaTM\,$\cdot$\,\geo{}\;$\bigstar$}} & $\mathbf{26.56\!\to\!26.68}$ & \textcolor{gainpos}{$\mathbf{+0.121}$} & $\mathbf{+.0021}$ & $\mathbf{+.0065}$ & \textbf{68\%} \\
\bottomrule
\end{tabular}
\end{table*}

\subsection{Datasets}
\textbf{ATSyn}~\citep{datum} is the main controlled benchmark. We train on $400$ clips and report test results for the Weak, Medium, and Strong turbulence regimes ($n{=}38/31/31$ and Overall $N{=}100$, or $30/30/30$ and $N{=}90$ for VRT-T). \textbf{TSRWGAN}~\citep{tsrwgan} is a larger held-out benchmark with $5000$ training clips and $N{=}1000$ test videos. It uses fixed short $15$-frame clips, and its categories do not correspond to ATSyn strength regimes, so we report gains across all test videos together. \textbf{TMT}~\citep{tmt} is an independent held-out benchmark from a different turbulence source. We train on a small $400$-clip subset, comparable to ATSyn, and evaluate on $N{=}100$ test videos with clean references, reporting results by turbulence strength. \textbf{BVI-CLEAR}~\citep{complexcnn} is used only as a small synthetic cross-domain stress test ($N{=}23$ test videos with clean references), with ATSyn-selected checkpoints and no BVI fine-tuning. Its results are in Supplementary Sec.~\ref{sec:supp_bvi_clear}. On TMT, we triple the training set to $1200$ clips for both models to test whether \lecat{}'s gains persist (Supplementary Sec.~\ref{sec:tmt_scaling}).

Training uses $15$--$16$-frame windows with $192$--$256$\,px square crops depending on backbone and dataset. Test sequences are $144$/$15$/$80$ frames long (ATSyn/TSRWGAN/TMT) and are processed in groups of consecutive frames, with per-run settings in Supplementary Sec.~\ref{sec:supp_repro}.

\subsection{Evaluation metrics}
For each backbone, the \emph{baseline} is the same backbone trained separately without \lecat{}. On each test video, we subtract the baseline score from the score with \lecat{} to obtain gains ($\Delta$) in PSNR and SSIM~\citep{ssim}. For LPIPS~\citep{lpips}, we reverse the subtraction so positive gains always indicate improvement. Temporal behavior is evaluated with ground-truth-seeded Kanade--Lucas--Tomasi (KLT) trajectory jitter, using identical Shi--Tomasi feature points~\citep{klt} tracked through each stream. We also measure trajectory deviation from ground-truth tracks, frame-to-frame warping error, dense-flow temporal total variation (\emph{flow-TV}), static-region flicker, and space-time slice total variation. All gains are paired by video and matched by training iteration. We report $95\%$ paired-bootstrap confidence intervals~\citep{bootstrap}, per-video win rate, and Wilcoxon signed-rank tests~\citep{wilcoxon}. Table markers denote $p<10^{-3}$, $p<10^{-2}$, and $p<0.05$, with ``ns'' for not significant.

We evaluate MambaTM, VRT-T, and SimpleUNet3D as representative state-space, transformer, and convolutional backbones, respectively. Supplementary Sec.~\ref{sec:supp_backbone_configs} summarizes their \lecat{} configurations, parameter counts, and training time per step.

\subsection{Training and checkpoint selection}
For each backbone and dataset, we train the backbone alone (the baseline) and the backbone with \lecat{} from scratch. In the second run, we train the backbone and \lecat{} jointly. Both runs use the same training data, random seed, augmentations, batch size, base learning rate, warmup, and number of updates. We exclude iterations at which the baseline's validation performance temporarily collapses, then use only validation scores to select one checkpoint from each run at the same iteration. We evaluate both checkpoints on the test set. Supplementary Sec.~\ref{sec:supp_checkpoint_selection} details the selection rule and predefined sensitivity checkpoints, and Supplementary Sec.~\ref{sec:supp_selected_protocol} summarizes the model configurations and evaluation protocol.

\section{Results}
\label{sec:results}
\looseness=-1
Table~\ref{tab:primary_gains} shows how adding \lecat{} affects restoration quality for each backbone. The nine main comparisons use the same test videos for the backbone trained with \lecat{} and its baseline. The two models in each comparison train on the same $400$--$5000$ clips and are evaluated after the same number of training updates (at most $110{,}000$). Neither model is fine-tuned on individual test videos. Adding \lecat{} increases the number of parameters and the computation required. We also report results at a $77$k sensitivity checkpoint and treat the measured gains separately from their possible causes. \supponly{Supplementary Sec.~\ref{sec:supp_attribution} compares}{Supplementary Secs.~\ref{sec:supp_attribution} and~\ref{sec:supp_lpd_ablation} compare} the performance of the MambaTM variants.

\subsection{Backbone gains and inference cost}
\begin{figure}[t]
\centering
\includegraphics[width=\columnwidth]{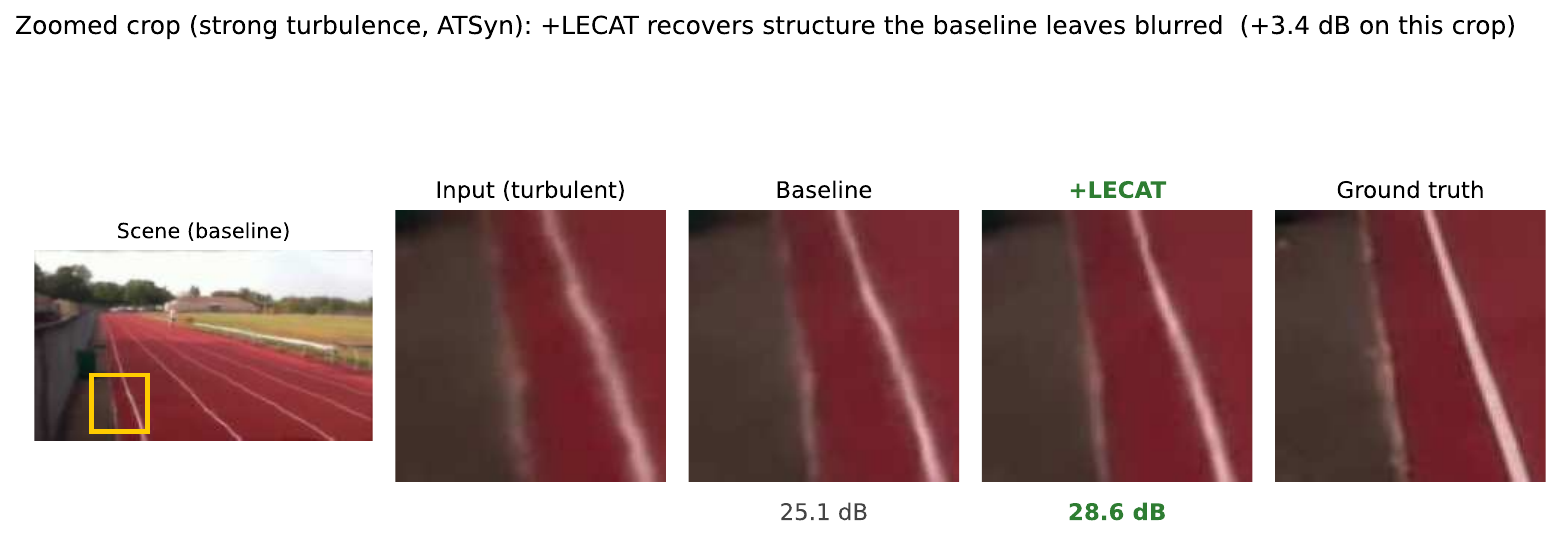}
\caption{\textbf{Visible twin-output difference.} Strong-turbulence ATSyn crop. The jointly trained \lecat{} output shows a straighter edge than its separately trained twin ($25.1\to28.6$\,dB on this crop). The image compares the two trained models and does not isolate the effect of the final applied edit.}
\label{fig:hero}
\end{figure}

The MambaTM-\geo{} rows give the largest paired PSNR gain within Table~\ref{tab:primary_gains} on each dataset. They reach $+0.366$\,dB on ATSyn ($95\%$ confidence interval $[+0.31,+0.42]$, $91\%$ PSNR win rate), $+0.412$\,dB on TSRWGAN ($[+0.34,+0.48]$, $74\%$ PSNR win rate), and $+0.121$\,dB on TMT ($[+0.07,+0.18]$, $68\%$ PSNR win rate), with positive SSIM and LPIPS gains throughout. These gains are measured against each backbone's own baseline and do not show that MambaTM is the strongest system in absolute terms. VRT-T with \lecat{} has higher absolute PSNR on TSRWGAN ($30.33$ versus $28.62$\,dB) and TMT ($26.94$ versus $26.68$\,dB). At $77$k updates, the comparison remains positive at $+0.105$\,dB ($[+0.086,+0.125]$, $92\%$ PSNR win rate)\supponly{}{, including every ATSyn turbulence regime (Supplementary Table~\ref{tab:sensB_wms})}. VRT-T improves on all three datasets. SimpleUNet3D improves on ATSyn and TSRWGAN and reaches PSNR parity on TMT with positive SSIM and LPIPS gains. The two nonsignificant primary metric entries are TSRWGAN VRT-T LPIPS and TMT SimpleUNet3D PSNR. On ATSyn, MambaTM-\geo{} improves Weak, Medium, and Strong by $+0.347/+0.409/+0.348$\,dB, with positive SSIM and LPIPS gains in every regime. Per-regime results for every backbone are in Supplementary Sec.~\ref{sec:supp_atsyn_regime}. On ATSyn, Fig.~\ref{fig:hero} shows a straighter track edge in the output of the model trained with \lecat{} than in the baseline output.

The gains are smaller on TMT, but the results show that \lecat{} can improve restoration on a dataset from a different turbulence source. None of the main TMT comparisons shows a statistically significant drop.

\begin{figure*}[t]
\centering
\includegraphics[width=0.9\textwidth]{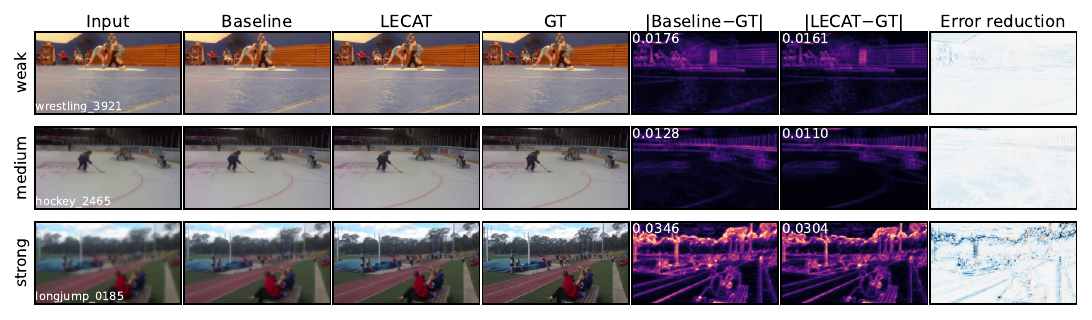}
\caption{\textbf{Restoration errors with and without \lecat{}.} Each row shows an ATSyn crop at a different turbulence level. The two error maps share a scale. Each map's upper-left number gives the crop's mean absolute error relative to the clean reference (GT). In the rightmost column, blue marks pixels where the \lecat{} output is closer to GT than the baseline.}
\label{fig:error_maps}
\end{figure*}

\noindent\textbf{Inference cost and error reduction.}
\lecat{} adds $+19\%$ inference time and $+5\%$ peak memory to its MambaTM backbone (Table~\ref{tab:external}). Figure~\ref{fig:error_maps} shows where the model trained with \lecat{} makes smaller errors than the baseline. On three test videos fixed by rule before any output was inspected, the reduction concentrates on edges and structure boundaries, most strongly under strong turbulence.

\begin{table}[t]
\caption{\textbf{Cost of \lecat{} on ATSyn test} ($N{=}100$, both models trained on ATSyn-400). PSNR, SSIM, and LPIPS use the same checkpoints and evaluation procedure as Table~\ref{tab:primary_gains}. Inference time (s/video) and peak GPU memory (Peak GB) are measured separately on one H100 with a batch size of one.}
\label{tab:external}
\centering\footnotesize
\setlength{\tabcolsep}{3.4pt}
\begin{tabular}{@{}lccccc@{}}
\toprule
\textbf{Model} & \textbf{PSNR} & \textbf{SSIM} & \textbf{LPIPS}$\downarrow$ & \textbf{s/video} & \textbf{Peak GB}\\
\midrule
MambaTM & $27.60$ & $0.826$ & $0.228$ & $1.86$ & $2.1$\\
MambaTM\,$\cdot$\,\geo{} & $27.96$ & $0.840$ & $0.208$ & $2.21$ & $2.2$\\
\bottomrule
\end{tabular}
\end{table}

\noindent\textbf{DATUM (exploratory).}
In an exploratory ATSyn comparison using one training seed, DATUM~\citep{datum} with \lecat{} increased SSIM by $0.0015$ and reduced LPIPS by $0.0021$ relative to the baseline. The PSNR difference was $+0.010$\,dB (95\% CI $[-0.007,+0.028]$, Table~\ref{tab:primary_gains}).

\subsection{Comparison with RMFAT}
RMFAT~\citep{rmfat} restores each frame using the current distorted frame and the previous restored frame. This feedback differs from the groups of consecutive input frames used by our main backbones. We therefore compare RMFAT as a standalone restorer using its original frame-by-frame procedure. We report the results for RMFAT with \lecat{} separately below. Table~\ref{tab:rmfat} reports $\Delta$PSNR, $95\%$ confidence intervals, and PSNR win rates against \textbf{RMFAT original} and \textbf{RMFAT ATSyn-tuned} ($9{,}000$ fine-tuning updates). Each comparison uses the same test videos, clean references, and PSNR calculation for both models. Against RMFAT ATSyn-tuned, VRT-T gains $+0.05$\,dB, with a confidence interval that includes zero. VRT-T with \lecat{} gains $+0.25$\,dB with a $78\%$ PSNR win rate, and MambaTM with \geo{} gains $+0.92$\,dB with a $100\%$ PSNR win rate.
\providecolor{lecatac}{HTML}{B5530A}
\begin{table}[t]
\caption{\textbf{Comparison with RMFAT on ATSyn.} For each model, we report the per-video PSNR difference ($\Delta$PSNR, dB), its 95\% confidence interval, and the PSNR win rate against the original and ATSyn-fine-tuned versions of RMFAT~\citep{rmfat}. All comparisons use the same test videos, clean references, and PSNR calculation ($N{=}100$, $^{\dagger}N{=}90$). Grey marks a confidence interval that includes zero.}
\label{tab:rmfat}
\centering\footnotesize
\setlength{\tabcolsep}{2.5pt}\renewcommand{\arraystretch}{1.10}
\resizebox{\linewidth}{!}{%
\begin{tabular}{@{}l c c c c@{}}
\toprule
 & \multicolumn{2}{c}{RMFAT original} & \multicolumn{2}{c}{RMFAT ATSyn-tuned}\\
\cmidrule(lr){2-3}\cmidrule(l){4-5}
\textbf{Model} & $\Delta$PSNR [CI] & Win & $\Delta$PSNR [CI] & Win\\
\midrule
UNet3D & \g{$+3.14$} [$2.77,3.53$] & 100\% & \g{$+0.37$} [$0.26,0.47$] & 85\%\\
UNet3D$+$\lecat{} & \g{$+3.17$} [$2.79,3.56$] & 100\% & \g{$+0.40$} [$0.30,0.49$] & 86\%\\
\midrule
VRT-T$^{\dagger}$ & \g{$+2.81$} [$2.37,3.26$] & 99\% & \ns{$+0.05$ [$-0.03,0.12$]} & 50\%\\
VRT-T$+$\lecat{}$^{\dagger}$ & \g{$+3.01$} [$2.59,3.46$] & 100\% & \g{$+0.25$} [$0.17,0.33$] & 78\%\\
\midrule
MambaTM & \g{$+3.33$} [$2.94,3.74$] & 100\% & \g{$+0.55$} [$0.47,0.64$] & 93\%\\
\rowcolor{headline}\textcolor{lecatac}{\textbf{MambaTM\,$\cdot$\,\geo{}}} & \g{$\mathbf{+3.69}$} [$\mathbf{3.30,4.10}$] & \textbf{100\%} & \g{$\mathbf{+0.92}$} [$\mathbf{0.81,1.03}$] & \textbf{100\%}\\
\bottomrule
\end{tabular}}
\end{table}

\noindent\textbf{RMFAT with \lecat{}.}
On $19$ development clips, RMFAT fine-tuned with \lecat{} scored $0.008$\,dB higher on average than standalone RMFAT. For the same fine-tuned model, enabling the output correction increased PSNR by $0.0002$\,dB. RMFAT with \lecat{} achieved higher PSNR than standalone RMFAT on $16$ of the $19$ clips.

\subsection{Temporal stability}
\noindent\textbf{Real-world video turbulence.}
We apply MambaTM with \geo{} without fine-tuning to a BVI-CLEAR video of a moving car with about $160$ frames. Compared with the baseline, it improves all the temporal measures that can be computed without a clean reference. Trajectory jitter drops by $32\%$, the variation in optical flow over time drops by $33\%$, and flicker in static regions drops by $38\%$\supponly{}{ (Supplementary Fig.~\ref{fig:real_bvi_main})}. The clip serves as an illustration because a clean reference would be needed to tell whether the steadier output better preserves the car's motion or smooths it out. \supponly{This paper reports this clip as an example of performance on real videos.}{Supplementary Sec.~\ref{sec:supp_real_nogt} reports results across real videos, including a TSRWGAN subset where the results vary by backbone and metric.}

\begin{figure*}[t]
\centering
\includegraphics[width=0.72\textwidth]{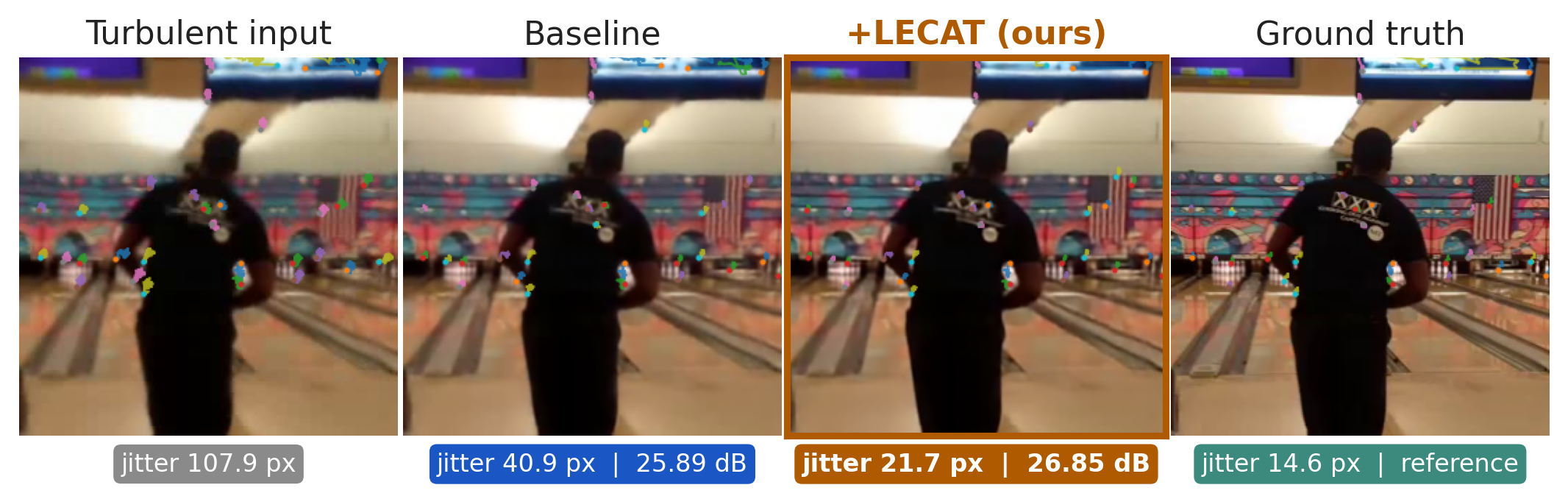}
\caption{\textbf{Point trajectories on an ATSyn clip with medium turbulence.} Each panel tracks the same points selected in the clean reference. With \geo{}, MambaTM reduces jitter from $40.9$ to $21.7$ pixels, closer to the reference ($14.6$ pixels), and raises full-clip PSNR from $25.89$ to $26.85$ dB. The turbulent input has $107.9$ pixels of jitter. Table~\ref{tab:temporal} reports results across clips.}
\label{fig:temporal_qual}
\end{figure*}

\noindent\textbf{Temporal stability on ATSyn.}
We evaluate temporal stability on $80$-frame clips from $45$ ATSyn test videos. Feature points could be tracked in both the \lecat{} and baseline outputs on $41$ clips for MambaTM and $45$ for VRT-T. On those clips, adding \lecat{} reduced trajectory jitter by $16$--$17\%$ and variation in optical flow over time by $20$--$27\%$ across the two backbones (Table~\ref{tab:temporal}). The confidence intervals use only the clips with successful tracking. On the $41$ MambaTM clips, \geo{} reduced the average distance from the feature trajectories in the clean reference from $4.08$ to $3.81$ pixels ($p{<}10^{-5}$) and improved the other measures that use the clean reference. VRT-T with \lecat{} also produced steadier output, although some measures of how appearance changes across space and time moved farther from the clean reference. Each result compares a backbone with its own baseline. Figure~\ref{fig:temporal_qual} illustrates the trajectories on one ATSyn clip.

\begin{table*}[t]
\caption{\textbf{Temporal stability relative to each baseline.} ATSyn uses $80$-frame clips with valid tracks ($41$ for MambaTM, $45$ for VRT-T). GT is the clean reference for Kanade--Lucas--Tomasi (KLT) seed points and GT metrics. $E_{\mathrm{warp}}$ is frame-to-frame warping error. TV is total variation on horizontal ($x$--$t$) or vertical ($y$--$t$) space--time slices or over time for flow. CI is a paired-bootstrap confidence interval. Win rate is the share of improved clips. px denotes pixels, k denotes $1{,}000$ updates, and $^{***}$ denotes $p<10^{-3}$. \textcolor{gainneg}{Red} marks CIs below zero.}
\label{tab:temporal}
\centering
\setlength{\tabcolsep}{5.5pt}
\renewcommand{\arraystretch}{1.0}
\small
\begin{tabular}{l rl rl}
\toprule
 & \multicolumn{2}{c}{\textbf{MambaTM with \geo{}} (83k)} & \multicolumn{2}{c}{\textbf{VRT-T with generic \lecat{}} (30k)} \\
\cmidrule(lr){2-3}\cmidrule(lr){4-5}
Metric (gain, $+$ = better) & Gain & 95\% CI / win rate & Gain & 95\% CI / win rate \\
\midrule
\multicolumn{5}{l}{\textit{Fidelity to GT temporal behavior (primary)}}\\
\quad KLT traj.\ dev.\ vs GT (px) & \bd{+0.271}$^{***}$ & [+.09,+.44] 80\% & \ns{+0.104} & [$-$.10,+.32] 64\% \\
\quad $|E_{\mathrm{warp}}-E_{\mathrm{warp}}^{\mathrm{GT}}|$ ($\times10^{-4}$) & \bd{+0.98}$^{***}$ & [+.56,+1.43] 76\% & \ns{$-$0.15} & [$-$.37,+.09] 29\% \\
\quad $|$x-t TV $-$ GT$|$ ($\times10^{-3}$) & \bd{+0.83}$^{***}$ & [+.28,+1.33] 83\% & \bad{$-$0.42} & [$-$.80,$-$.01] 22\% \\
\quad $|$y-t TV $-$ GT$|$ ($\times10^{-3}$) & \bd{+1.62}$^{***}$ & [+.88,+2.35] 88\% & \bad{$-$0.70} & [$-$1.05,$-$.36] 24\% \\
\multicolumn{5}{l}{\textit{Raw stability (secondary)}}\\
\quad KLT jitter, path excess (px) & \bd{+9.30}$^{***}$ & [+6.2,+12.8] 83\% & \bd{+12.96}$^{***}$ & [+9.6,+16.6] 98\% \\
\quad KLT jitter, high-freq (px) & \bd{+0.103}$^{***}$ & [+.06,+.16] 80\% & \bd{+0.138}$^{***}$ & [+.08,+.19] 91\% \\
\quad Flow temporal TV & \bd{+0.084}$^{***}$ & [+.06,+.11] \textbf{100\%} & \bd{+0.088}$^{***}$ & [+.07,+.11] \textbf{100\%} \\
\quad Static-region flicker ($\times10^{-3}$) & \ns{+0.06} & [$-$.14,+.17] 61\% & \bd{+0.59}$^{***}$ & [+.46,+.73] 98\% \\
\bottomrule
\end{tabular}
\end{table*}

\subsection{Analysis of restoration gains}
\noindent\textbf{Effect of applying the correction at test time.}
Table~\ref{tab:primary_gains} compares MambaTM trained with \geo{} against a separately trained MambaTM baseline. To measure the effect of applying the correction at test time, we keep the \geo{} checkpoint fixed and decode the original features $h$ directly. Compared with the full \geo{} output, this changes PSNR by at most $1.2{\times}10^{-7}$\,dB per video across all $100$ ATSyn test videos (Supplementary Sec.~\ref{sec:mechanism}). At this checkpoint, the original MambaTM architecture trained jointly with \geo{} retains its PSNR gain over the baseline when the correction module is removed at inference.

Across $90$ ATSyn clips, the final outputs of MambaTM trained with \geo{} and its separately trained baseline tended to differ more at pixels where the baseline made larger errors (per-pixel Pearson $r{=}0.48$, $95\%$ interval $[0.47,0.49]$). The correlation measures the size of the output difference, regardless of whether the error increases or decreases (Supplementary Sec.~\ref{sec:mechanism}).

\subsection{Results across checkpoints and datasets}
\begin{table*}[t]
\centering
\caption{\textbf{Transfer without fine-tuning.} Arrows go from training to test datasets. $\Delta$PSNR is the mean difference (\lecat{} minus baseline), in bold if its $95\%$ CI excludes zero. Win is the share of test videos with higher PSNR with \lecat{}. See Supplementary Table~\ref{tab:cross_domain} for full results.}
\label{tab:cross_domain_main}
\setlength{\tabcolsep}{4pt}
\renewcommand{\arraystretch}{1.0}
\small
\begin{tabular}{llrrr}
\toprule
Direction & Model & $\Delta$PSNR (dB) & $95\%$ CI & Win \\
\midrule
ATSyn$\to$TSRWGAN & MambaTM \geo{} & \g{$\mathbf{+0.267}$} & $[+.23,+.30]$ & $63\%$ \\
ATSyn$\to$TSRWGAN & VRT-T & \g{$\mathbf{+0.052}$} & $[+.05,+.06]$ & $71\%$ \\
TSRWGAN$\to$ATSyn & MambaTM \geo{} & \bad{$\mathbf{-0.618}$} & $[-.72,-.52]$ & $1\%$ \\
\bottomrule
\end{tabular}
\end{table*}

\looseness=-1
\noindent\textbf{Results across checkpoints.}
On the ATSyn validation set, VRT-T trained with \lecat{} achieved higher PSNR than its baseline at all $75$ checkpoints evaluated. SimpleUNet3D improved at $29$ of $32$ checkpoints, and MambaTM improved at $21$ of $23$ checkpoints evaluated after $70{,}000$ training updates (Supplementary Sec.~\ref{sec:supp_checkpoint_selection}). At the selected MambaTM checkpoint, the gain was $+0.365$\,dB on validation and $+0.366$\,dB on test. At $77{,}000$ updates, where the baseline scored higher, the test gain was smaller at $+0.105$\,dB (Supplementary Sec.~\ref{sec:supp_sensitivity}). The gains recur across checkpoints within the same training runs, and their size depends on the checkpoint. How much they vary across training seeds remains open.

\noindent\textbf{Results with more training data and on a different dataset.}
On TMT, tripling the training set to $1{,}200$ clips for both models yielded smaller PSNR gains of $+0.02$ to $+0.11$\,dB at checkpoints selected on validation (Supplementary Sec.~\ref{sec:tmt_scaling}). In a separate test, models trained on ATSyn also improved PSNR on TSRWGAN without further training, with a gain of $+0.267$\,dB for MambaTM with \geo{} (Table~\ref{tab:cross_domain_main}). In the reverse direction, MambaTM with \geo{} scored lower than its baseline on ATSyn. Differences in the training examples available in each dataset may help explain this pattern (Supplementary Table~\ref{tab:cross_domain}).

\section{Discussion and Limitations}

\noindent\textbf{Discussion.}
On ATSyn, training with \lecat{} reduced jitter for both MambaTM and VRT-T. Comparing with the clean reference shows what this stability means. MambaTM with \geo{} produced trajectories closer to the clean video, while some of VRT-T's temporal measures moved farther from the reference. The MambaTM bypass experiment also shows a benefit of joint training. At the tested checkpoint, skipping the correction preserved the PSNR gain over the separately trained baseline, allowing MambaTM to retain that gain with its original architecture at inference.

\noindent\textbf{Limitations.}
The practical value of \lecat{} depends on whether its restoration gains justify the added inference cost. On ATSyn, running the full MambaTM model with \geo{} increased inference time by $19\%$ and peak GPU memory by $5\%$ relative to baseline (Table~\ref{tab:external}). For MambaTM, the correction module can be removed at inference without changing PSNR (Sec.~\ref{sec:results}), so this overhead applies only when the module is kept. The gains are less well established for DATUM and RMFAT, making this trade-off harder to assess. The DATUM comparison used a single training seed, and RMFAT with \lecat{} was evaluated on $19$ clips.

\section{Conclusion}
\lecat{} corrects backbone features before decoding and significantly improved PSNR in eight of nine comparisons. MambaTM with \geo{} gained the most over its baseline on each dataset (up to $0.41$ dB), with higher SSIM and lower LPIPS. Gains recurred across most ATSyn checkpoints, were smaller with more TMT data, and transferred from ATSyn to TSRWGAN, although MambaTM lost PSNR in the reverse direction. All three backbones with \lecat{} outscored original and ATSyn-tuned RMFAT on ATSyn. Exploratory tests showed small SSIM and LPIPS gains for DATUM and a small PSNR gain for RMFAT with \lecat{}. On ATSyn, \lecat{} reduced jitter and optical-flow variation for MambaTM and VRT-T. MambaTM more closely matched the motion in clean videos, whereas VRT-T gave mixed results against the clean reference. A real-world clip showed steadier output, and ATSyn examples showed smaller errors around edges. The full MambaTM model increased inference time and peak GPU memory. At the tested checkpoint, MambaTM retained its PSNR gain with the correction module removed at inference, so for MambaTM the gain comes from joint training and needs no extra inference cost.

{
    \small
    \bibliographystyle{ieeenat_fullname}
    \bibliography{main}

\begin{thebibliography}{38}
\providecommand{\natexlab}[1]{#1}
\providecommand{\url}[1]{\texttt{#1}}
\expandafter\ifx\csname urlstyle\endcsname\relax
  \providecommand{\doi}[1]{doi: #1}\else
  \providecommand{\doi}{doi: \begingroup \urlstyle{rm}\Url}\fi

\bibitem[Anantrasirichai(2023)]{complexcnn}
Nantheera Anantrasirichai.
\newblock Atmospheric turbulence removal with complex-valued convolutional neural network.
\newblock \emph{Pattern Recognition Letters}, 171:\penalty0 69--75, 2023.

\bibitem[Cai et~al.(2024)Cai, Chen, Feng, Jiang, Xie, Zhang, Ferm{\"u}ller, Aloimonos, Veeraraghavan, and Metzler]{convrt}
Haoming Cai, Jingxi Chen, Brandon~Y. Feng, Weiyun Jiang, Mingyang Xie, Kevin Zhang, Cornelia Ferm{\"u}ller, Yiannis Aloimonos, Ashok Veeraraghavan, and Christopher~A. Metzler.
\newblock Temporally consistent atmospheric turbulence mitigation with neural representations.
\newblock In \emph{Advances in Neural Information Processing Systems (NeurIPS)}, pages 44554--44574, 2024.

\bibitem[Chan et~al.(2021)Chan, Wang, Yu, Dong, and Loy]{basicvsr}
Kelvin C.~K. Chan, Xintao Wang, Ke Yu, Chao Dong, and Chen~Change Loy.
\newblock {BasicVSR}: The search for essential components in video super-resolution and beyond.
\newblock In \emph{Proceedings of the IEEE/CVF Conference on Computer Vision and Pattern Recognition (CVPR)}, pages 4947--4956, 2021.

\bibitem[Chan et~al.(2022)Chan, Zhou, Xu, and Loy]{basicvsrpp}
Kelvin C.~K. Chan, Shangchen Zhou, Xiangyu Xu, and Chen~Change Loy.
\newblock {BasicVSR++}: Improving video super-resolution with enhanced propagation and alignment.
\newblock In \emph{Proceedings of the IEEE/CVF Conference on Computer Vision and Pattern Recognition (CVPR)}, pages 5972--5981, 2022.

\bibitem[Chan(2022)]{tiltblur}
Stanley~H. Chan.
\newblock Tilt-then-blur or blur-then-tilt? {C}larifying the atmospheric turbulence model.
\newblock \emph{IEEE Signal Processing Letters}, 29:\penalty0 1833--1837, 2022.

\bibitem[Chan and Chimitt(2023)]{turbsurvey}
Stanley~H. Chan and Nicholas Chimitt.
\newblock Computational imaging through atmospheric turbulence.
\newblock \emph{Foundations and Trends in Computer Graphics and Vision}, 15\penalty0 (4):\penalty0 253--508, 2023.

\bibitem[Chimitt et~al.(2019)Chimitt, Mao, Hong, and Chan]{rethinkingatm}
Nicholas Chimitt, Zhiyuan Mao, Guanzhe Hong, and Stanley~H. Chan.
\newblock Rethinking atmospheric turbulence mitigation, 2019.
\newblock arXiv:1905.07498.

\bibitem[Chimitt et~al.(2022)Chimitt, Zhang, Mao, and Chan]{densep2s}
Nicholas Chimitt, Xingguang Zhang, Zhiyuan Mao, and Stanley~H. Chan.
\newblock Real-time dense field phase-to-space simulation of imaging through atmospheric turbulence.
\newblock \emph{IEEE Transactions on Computational Imaging}, 8:\penalty0 1159--1169, 2022.

\bibitem[Du et~al.(2026)Du, Lu, Cai, Tang, Yu, and Liu]{gsturb}
Hanliang Du, Zhangji Lu, Zewei Cai, Qijian Tang, Qifeng Yu, and Xiaoli Liu.
\newblock {GSTurb}: Gaussian splatting for atmospheric turbulence mitigation, 2026.
\newblock arXiv:2602.22800.

\bibitem[Efron and Tibshirani(1993)]{bootstrap}
Bradley Efron and Robert~J. Tibshirani.
\newblock \emph{An Introduction to the Bootstrap}.
\newblock Chapman \& Hall/CRC, 1993.

\bibitem[Gu and Dao(2024)]{mamba}
Albert Gu and Tri Dao.
\newblock Mamba: Linear-time sequence modeling with selective state spaces.
\newblock In \emph{Proceedings of the Conference on Language Modeling (COLM)}, 2024.
\newblock arXiv:2312.00752.

\bibitem[Houlsby et~al.(2019)Houlsby, Giurgiu, Jastrzebski, Morrone, de~Laroussilhe, Gesmundo, Attariyan, and Gelly]{adapters}
Neil Houlsby, Andrei Giurgiu, Stanislaw Jastrzebski, Bruna Morrone, Quentin de Laroussilhe, Andrea Gesmundo, Mona Attariyan, and Sylvain Gelly.
\newblock Parameter-efficient transfer learning for {NLP}.
\newblock In \emph{Proceedings of the 36th International Conference on Machine Learning (ICML)}, pages 2790--2799. PMLR, 2019.

\bibitem[Huang et~al.(2022)Huang, Li, Li, Liu, and Lu]{ncfl}
Cong Huang, Jiahao Li, Bin Li, Dong Liu, and Yan Lu.
\newblock Neural compression-based feature learning for video restoration.
\newblock In \emph{Proceedings of the IEEE/CVF Conference on Computer Vision and Pattern Recognition (CVPR)}, pages 5872--5881, 2022.

\bibitem[Jiang et~al.(2023)Jiang, Boominathan, and Veeraraghavan]{nert}
Weiyun Jiang, Vivek Boominathan, and Ashok Veeraraghavan.
\newblock {NeRT}: Implicit neural representations for unsupervised atmospheric turbulence mitigation.
\newblock In \emph{Proceedings of the IEEE/CVF Conference on Computer Vision and Pattern Recognition Workshops (CVPRW)}, pages 4236--4243, 2023.

\bibitem[Jin et~al.(2021)Jin, Chen, Lu, Chen, Wang, Liu, Guo, and Bai]{tsrwgan}
Darui Jin, Ying Chen, Yi Lu, Junzhang Chen, Peng Wang, Zichao Liu, Sheng Guo, and Xiangzhi Bai.
\newblock Neutralizing the impact of atmospheric turbulence on complex scene imaging via deep learning.
\newblock \emph{Nature Machine Intelligence}, 3\penalty0 (10):\penalty0 876--884, 2021.

\bibitem[Lao et~al.(2024)Lao, Wang, Wong, and Soatto]{diffeoreg}
Dong Lao, Congli Wang, Alex Wong, and Stefano Soatto.
\newblock Diffeomorphic template registration for atmospheric turbulence mitigation.
\newblock In \emph{Proceedings of the IEEE/CVF Conference on Computer Vision and Pattern Recognition (CVPR)}, pages 25107--25116, 2024.

\bibitem[Liang et~al.(2022)Liang, Fan, Xiang, Ranjan, Ilg, Green, Cao, Zhang, Timofte, and Van~Gool]{rvrt}
Jingyun Liang, Yuchen Fan, Xiaoyu Xiang, Rakesh Ranjan, Eddy Ilg, Simon Green, Jiezhang Cao, Kai Zhang, Radu Timofte, and Luc Van~Gool.
\newblock Recurrent video restoration transformer with guided deformable attention.
\newblock In \emph{Advances in Neural Information Processing Systems (NeurIPS)}, pages 378--393, 2022.

\bibitem[Liang et~al.(2024)Liang, Cao, Fan, Zhang, Ranjan, Li, Timofte, and Van~Gool]{vrt}
Jingyun Liang, Jiezhang Cao, Yuchen Fan, Kai Zhang, Rakesh Ranjan, Yawei Li, Radu Timofte, and Luc Van~Gool.
\newblock {VRT}: A video restoration transformer.
\newblock \emph{IEEE Transactions on Image Processing}, 33:\penalty0 2171--2182, 2024.

\bibitem[Liu and Anantrasirichai(2026)]{rmfat}
Zhiming Liu and Nantheera Anantrasirichai.
\newblock {RMFAT}: Recurrent multi-scale feature atmospheric turbulence mitigator.
\newblock In \emph{Proceedings of the AAAI Conference on Artificial Intelligence}, pages 7476--7484, 2026.

\bibitem[Liu et~al.(2026)Liu, Zou, and Anantrasirichai]{rematf}
Zhiming Liu, Zhicheng Zou, and Nantheera Anantrasirichai.
\newblock {ReMATF}: Recurrent motion-adaptive multi-scale turbulence mitigation for dynamic scenes, 2026.
\newblock arXiv:2605.21440.

\bibitem[Mao et~al.(2021)Mao, Chimitt, and Chan]{p2s}
Zhiyuan Mao, Nicholas Chimitt, and Stanley~H. Chan.
\newblock Accelerating atmospheric turbulence simulation via learned phase-to-space transform.
\newblock In \emph{Proceedings of the IEEE/CVF International Conference on Computer Vision (ICCV)}, pages 14759--14768, 2021.

\bibitem[Mao et~al.(2022)Mao, Jaiswal, Wang, and Chan]{turbnet}
Zhiyuan Mao, Ajay Jaiswal, Zhangyang Wang, and Stanley~H. Chan.
\newblock Single frame atmospheric turbulence mitigation: A benchmark study and a new physics-inspired transformer model.
\newblock In \emph{Proceedings of the European Conference on Computer Vision (ECCV)}, pages 430--446. Springer, 2022.

\bibitem[Nair et~al.(2023)Nair, Mei, and Patel]{atddpm}
Nithin~Gopalakrishnan Nair, Kangfu Mei, and Vishal~M. Patel.
\newblock {AT-DDPM}: Restoring faces degraded by atmospheric turbulence using denoising diffusion probabilistic models.
\newblock In \emph{Proceedings of the IEEE/CVF Winter Conference on Applications of Computer Vision (WACV)}, pages 3434--3443, 2023.

\bibitem[Perez et~al.(2018)Perez, Strub, de~Vries, Dumoulin, and Courville]{film}
Ethan Perez, Florian Strub, Harm de Vries, Vincent Dumoulin, and Aaron Courville.
\newblock {FiLM}: Visual reasoning with a general conditioning layer.
\newblock In \emph{Proceedings of the AAAI Conference on Artificial Intelligence}, pages 3942--3951, 2018.

\bibitem[Rebuffi et~al.(2017)Rebuffi, Bilen, and Vedaldi]{resadapt}
Sylvestre-Alvise Rebuffi, Hakan Bilen, and Andrea Vedaldi.
\newblock Learning multiple visual domains with residual adapters.
\newblock In \emph{Advances in Neural Information Processing Systems (NeurIPS)}, pages 506--516, 2017.

\bibitem[Saha et~al.(2024)Saha, Qin, Li, Ye, and Jayasuriya]{turbsegres}
Ripon~Kumar Saha, Dehao Qin, Nianyi Li, Jinwei Ye, and Suren Jayasuriya.
\newblock {Turb-Seg-Res}: A segment-then-restore pipeline for dynamic videos with atmospheric turbulence.
\newblock In \emph{Proceedings of the IEEE/CVF Conference on Computer Vision and Pattern Recognition (CVPR)}, pages 25286--25296, 2024.

\bibitem[Shi and Tomasi(1994)]{klt}
Jianbo Shi and Carlo Tomasi.
\newblock Good features to track.
\newblock In \emph{Proceedings of the IEEE Conference on Computer Vision and Pattern Recognition (CVPR)}, pages 593--600, 1994.

\bibitem[Wang et~al.(2021)Wang, Shelhamer, Liu, Olshausen, and Darrell]{tent}
Dequan Wang, Evan Shelhamer, Shaoteng Liu, Bruno Olshausen, and Trevor Darrell.
\newblock Tent: Fully test-time adaptation by entropy minimization.
\newblock In \emph{International Conference on Learning Representations (ICLR)}, 2021.

\bibitem[Wang et~al.(2019)Wang, Chan, Yu, Dong, and Loy]{edvr}
Xintao Wang, Kelvin C.~K. Chan, Ke Yu, Chao Dong, and Chen~Change Loy.
\newblock {EDVR}: Video restoration with enhanced deformable convolutional networks.
\newblock In \emph{Proceedings of the IEEE/CVF Conference on Computer Vision and Pattern Recognition Workshops (CVPRW)}, pages 1954--1963, 2019.

\bibitem[Wang et~al.(2004)Wang, Bovik, Sheikh, and Simoncelli]{ssim}
Zhou Wang, Alan~C. Bovik, Hamid~R. Sheikh, and Eero~P. Simoncelli.
\newblock Image quality assessment: From error visibility to structural similarity.
\newblock \emph{IEEE Transactions on Image Processing}, 13\penalty0 (4):\penalty0 600--612, 2004.

\bibitem[Wilcoxon(1945)]{wilcoxon}
Frank Wilcoxon.
\newblock Individual comparisons by ranking methods.
\newblock \emph{Biometrics Bulletin}, 1\penalty0 (6):\penalty0 80--83, 1945.

\bibitem[Wu et~al.(2025)Wu, Ye, Zhou, Chen, Liu, Zheng, Liu, and Fu]{pmr}
Tao Wu, Jingyuan Ye, Cheng Zhou, Wenlong Chen, Zheng Liu, Huiming Zheng, Wei Liu, and Ying Fu.
\newblock {PMR}: Physical model-driven multi-stage restoration of turbulent dynamic videos.
\newblock In \emph{Proceedings of the European Conference on Artificial Intelligence (ECAI)}, pages 2402--2409. IOS Press, 2025.

\bibitem[Zhang et~al.(2018)Zhang, Isola, Efros, Shechtman, and Wang]{lpips}
Richard Zhang, Phillip Isola, Alexei~A. Efros, Eli Shechtman, and Oliver Wang.
\newblock The unreasonable effectiveness of deep features as a perceptual metric.
\newblock In \emph{Proceedings of the IEEE/CVF Conference on Computer Vision and Pattern Recognition (CVPR)}, pages 586--595, 2018.

\bibitem[Zhang et~al.(2024{\natexlab{a}})Zhang, Chimitt, Chi, Mao, and Chan]{datum}
Xingguang Zhang, Nicholas Chimitt, Yiheng Chi, Zhiyuan Mao, and Stanley~H. Chan.
\newblock Spatio-temporal turbulence mitigation: A translational perspective.
\newblock In \emph{Proceedings of the IEEE/CVF Conference on Computer Vision and Pattern Recognition (CVPR)}, pages 2889--2899, 2024{\natexlab{a}}.

\bibitem[Zhang et~al.(2024{\natexlab{b}})Zhang, Mao, Chimitt, and Chan]{tmt}
Xingguang Zhang, Zhiyuan Mao, Nicholas Chimitt, and Stanley~H. Chan.
\newblock Imaging through the atmosphere using turbulence mitigation transformer.
\newblock \emph{IEEE Transactions on Computational Imaging}, 10:\penalty0 115--128, 2024{\natexlab{b}}.

\bibitem[Zhang et~al.(2025)Zhang, Chimitt, Wang, Yuan, and Chan]{mambatm}
Xingguang Zhang, Nicholas Chimitt, Xijun Wang, Yu Yuan, and Stanley~H. Chan.
\newblock Learning phase distortion with selective state space models for video turbulence mitigation.
\newblock In \emph{Proceedings of the IEEE/CVF Conference on Computer Vision and Pattern Recognition (CVPR)}, pages 2127--2138, 2025.

\bibitem[Zhang et~al.(2026)Zhang, Ding, Duan, Liu, Chen, Chang, and Yan]{ehetm}
Xiaoran Zhang, Jian Ding, Yuxing Duan, Haoyue Liu, Gang Chen, Yi Chang, and Luxin Yan.
\newblock High-quality and efficient turbulence mitigation with events.
\newblock In \emph{Proceedings of the IEEE/CVF Conference on Computer Vision and Pattern Recognition (CVPR)}, pages 29514--29525, 2026.

\bibitem[Zou and Anantrasirichai(2024)]{deturb}
Zhicheng Zou and Nantheera Anantrasirichai.
\newblock {DeTurb}: Atmospheric turbulence mitigation with deformable {3D} convolutions and {3D} {Swin} transformers.
\newblock In \emph{Proceedings of the Asian Conference on Computer Vision (ACCV)}, pages 20--37. Springer, 2024.

\end{thebibliography}
}

\clearpage
\onecolumn
\raggedbottom
\widowpenalty=10000\clubpenalty=10000
\setcounter{section}{0}
\setcounter{table}{0}
\setcounter{figure}{0}
\renewcommand{\thesection}{S\arabic{section}}
\renewcommand{\thesubsection}{\thesection.\arabic{subsection}}
\renewcommand{\thetable}{S\arabic{table}}
\renewcommand{\thefigure}{S\arabic{figure}}
\makeatletter\setlength{\@fptop}{0pt}\setlength{\@fpsep}{14pt plus 1fil}\setlength{\@fpbot}{0pt plus 1fil}\makeatother
\renewcommand{\floatpagefraction}{0.3}
\suppressfloats[t]
\begin{center}
  {\Large\textbf{\thetitle}}\\[0.5em]
  {\large Supplementary Material}
\end{center}
\vspace{1em}

\noindent This supplementary material provides per-regime breakdowns, cross-domain and BVI-CLEAR transfer, component and output-gate ablations, variant comparisons, and sensitivity operating points. It also gives per-backbone implementation details, qualitative temporal analysis, compute/parameter overheads, real no-ground-truth transfer observations, detailed architecture and insertion-point diagrams, the frozen checkpoint-selection protocol, a data-scaling robustness check, the mechanism analysis, extended related work, and a self-contained reproducibility specification (architectures, configurations, and protocols). Sections S18 and S19 carry the ablation and attribution analyses and the selected implementation and evaluation details. The nine original backbone--dataset twin pairs (MambaTM, VRT-T, and SimpleUNet3D on ATSyn~\cite{datum}, TSRWGAN~\cite{tsrwgan}, and TMT~\cite{tmt}) are the primary evaluation. The RMFAT~\cite{rmfat} rows compare absolute systems, and the DATUM~\cite{datum} row is exploratory because it uses a single training seed and a run that was resumed once. Relevant sections are referenced from the main paper, and supplement sections, tables, and figures are numbered S1, S2, \ldots

\section{Per-backbone ATSyn results by turbulence regime}
\label{sec:supp_atsyn_regime}
\begin{figure}[!htbp]
\centering
\includegraphics[width=\textwidth]{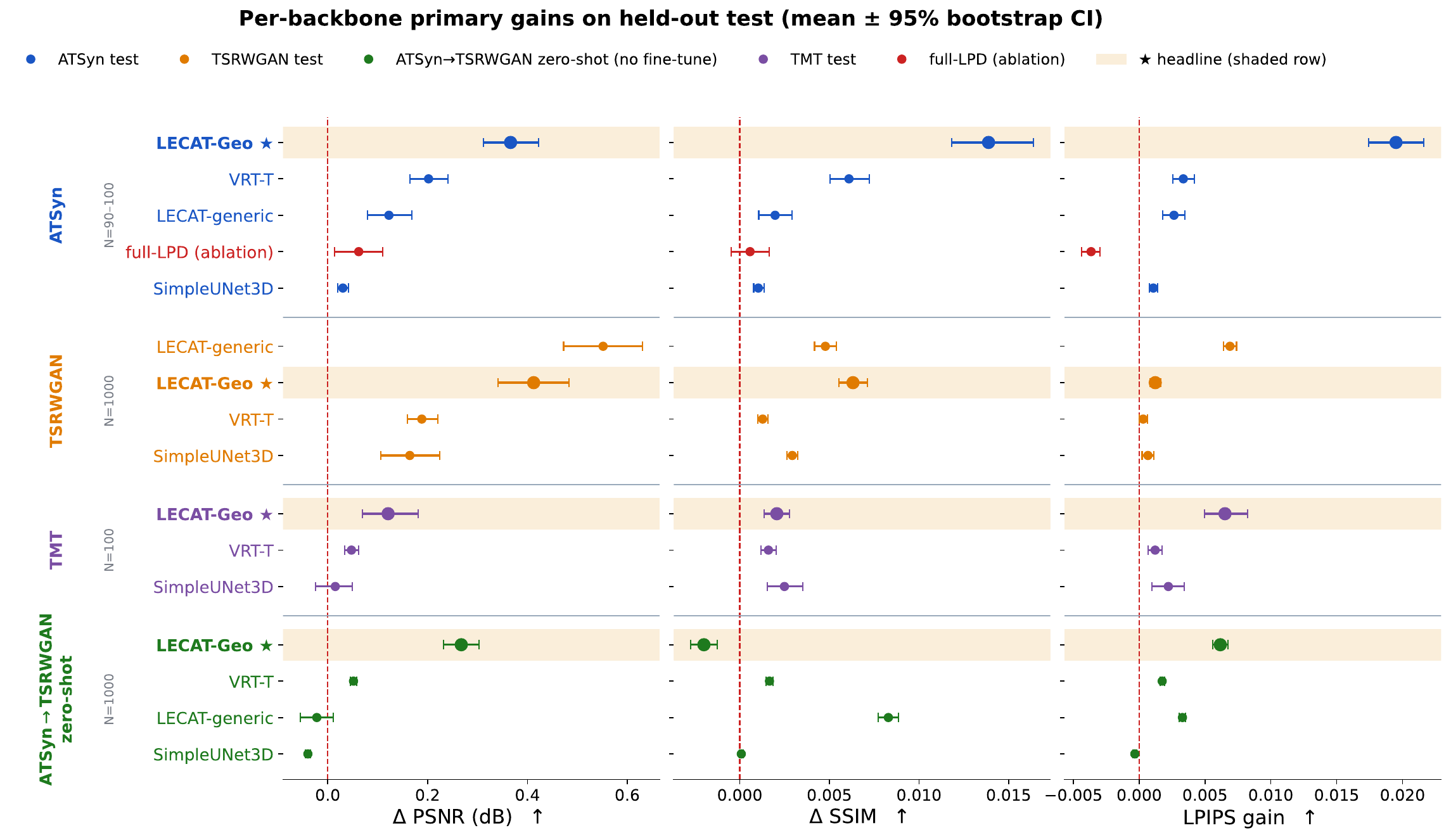}
\caption{\textbf{Forest-plot overview of the primary paired gains.} Per-dataset, per-backbone paired $\Delta$PSNR with $95\%$ bootstrap confidence intervals, including the ATSyn$\to$TSRWGAN zero-shot transfer rows. All within-domain primary intervals exclude zero except the TMT SimpleUNet3D parity case.}
\label{fig:supp_forest}
\end{figure}

This section expands Table~\ref{tab:primary_gains} by reporting ATSyn Weak/Medium/Strong results for each backbone at the primary validation-selected checkpoint. The paired gains remain positive across regimes, with the largest improvements on the geometry-aware MambaTM-\geo{} row. These results support the main claim that the correction is not driven by a single turbulence level. Figure~\ref{fig:supp_forest} first summarizes all primary paired $\Delta$PSNR effects and the zero-shot transfer rows as a forest plot with $95\%$ bootstrap confidence intervals, and Table~\ref{tab:atsyn_wms_backbones} then reports the full per-regime grid.

\begin{table*}[t]
\centering
\caption{\textbf{ATSyn by turbulence regime} (primary checkpoints, baseline$\to$\lecat{} and paired gain). Regimes have $n{=}38/31/31$ videos (VRT-T $30/30/30$). One-sided Wilcoxon markers denote $^{***}p{<}10^{-3}$, $^{**}p{<}10^{-2}$, and $^{*}p{<}0.05$.}
\label{tab:atsyn_wms_backbones}
\setlength{\tabcolsep}{5pt}
\renewcommand{\arraystretch}{1.2}
\footnotesize
\resizebox{\ifdim\width>\linewidth \linewidth\else\width\fi}{!}{%
\begin{tabular}{ll r@{$\,\to\,$}l l r@{$\,\to\,$}l l r@{$\,\to\,$}l l}
\toprule
Backbone & Level & \multicolumn{2}{c}{PSNR $\uparrow$} & gain & \multicolumn{2}{c}{SSIM $\uparrow$} & gain & \multicolumn{2}{c}{LPIPS $\downarrow$} & gain \\
\midrule
\multirow{4}{*}{SimpleUNet3D (26k)}
 & weak    & 28.37 & 28.41 & \g{+0.041}$^{***}$ & .853 & .854 & \g{+.0010}$^{***}$ & .234 & .234 & \g{+.0007}$^{**}$ \\
 & medium  & 27.57 & 27.61 & \g{+0.041}$^{***}$ & .834 & .835 & \g{+.0016}$^{***}$ & .228 & .227 & \g{+.0012}$^{***}$ \\
 & strong  & 26.08 & 26.09 & \ns{+0.007$^{\text{ns}}$} & .784 & .784 & \g{+.0006}$^{**}$ & .292 & .290 & \g{+.0014}$^{***}$ \\
 & \textbf{overall} & 27.41 & 27.44 & \g{+0.030}$^{***}$ & .825 & .826 & \g{+.0010}$^{***}$ & .250 & .249 & \g{+.0011}$^{***}$ \\
\midrule
\multirow{4}{*}{VRT-T (30k)}
 & weak    & 28.26 & 28.40 & \g{+0.146}$^{***}$ & .842 & .846 & \g{+.0039}$^{***}$ & .242 & .239 & \g{+.0029}$^{***}$ \\
 & medium  & 27.43 & 27.59 & \g{+0.165}$^{***}$ & .830 & .835 & \g{+.0056}$^{***}$ & .223 & .220 & \g{+.0029}$^{***}$ \\
 & strong  & 25.45 & 25.75 & \g{+0.296}$^{***}$ & .762 & .771 & \g{+.0088}$^{***}$ & .295 & .291 & \g{+.0043}$^{***}$ \\
 & \textbf{overall} & 27.04 & 27.25 & \g{+0.202}$^{***}$ & .811 & .817 & \g{+.0061}$^{***}$ & .253 & .250 & \g{+.0034}$^{***}$ \\
\midrule
\rowcolor{headline}
 & weak    & 28.62 & \textbf{28.97} & \bd{+0.347}$^{***}$ & .853 & \textbf{.865} & \bd{+.0124}$^{***}$ & .216 & \textbf{.198} & \bd{+.0182}$^{***}$ \\
\rowcolor{headline}
 & medium  & 27.72 & \textbf{28.13} & \bd{+0.409}$^{***}$ & .833 & \textbf{.848} & \bd{+.0152}$^{***}$ & .208 & \textbf{.190} & \bd{+.0181}$^{***}$ \\
\rowcolor{headline}
 & strong  & 26.22 & \textbf{26.56} & \bd{+0.348}$^{***}$ & .785 & \textbf{.800} & \bd{+.0144}$^{***}$ & .262 & \textbf{.240} & \bd{+.0224}$^{***}$ \\
\rowcolor{headline}
\multirow{-4}{*}{MambaTM \geo{} (83k)\,$\star$} & \textbf{overall} & 27.60 & \textbf{27.96} & \bd{+0.366}$^{***}$ & .826 & \textbf{.840} & \bd{+.0139}$^{***}$ & .228 & \textbf{.208} & \bd{+.0195}$^{***}$ \\
\bottomrule
\end{tabular}}
\end{table*}

\section{Cross-domain transfer between ATSyn and TSRWGAN}
\label{sec:supp_cross_domain}
This section evaluates source-domain-selected (ATSyn) checkpoints on the other transfer dataset (TSRWGAN) without fine-tuning. ATSyn-trained correctors transfer positively to TSRWGAN for the main \geo{} and VRT-T rows, while the reverse direction is weaker. We report both directions for completeness and interpret the asymmetry as source-distribution coverage rather than as a separate training-budget effect. Table~\ref{tab:cross_domain} lists both directions with paired statistics.

\begin{table}[ht]
\centering
\caption{\textbf{Cross-domain transfer between ATSyn and TSRWGAN (no fine-tuning), primary checkpoints.}
Source-domain-selected primary checkpoints are evaluated on the other dataset against the matched-iteration twin baseline evaluated identically, and positive is better for all metrics (LPIPS gain $=$ baseline $-$ corrected). \textbf{Bold} entries have a 95\% paired bootstrap CI that excludes zero (\textcolor{gainpos}{green} improvement, \textcolor{gainneg}{red} regression), and gray~ns entries have a CI that crosses zero. Transfer is direction-dependent. ATSyn-trained \geo{} and VRT-T ($\star$, discussed in the main text) transfer positively to TSRWGAN in PSNR, while the reverse direction (TSRWGAN$\to$ATSyn) regresses for the MambaTM correctors. Source-domain coverage is one possible explanation, since ATSyn spans an explicitly graded weak/medium/strong range that the TSRWGAN training distribution lacks, but other domain-shift effects cannot be excluded. We use ATSyn as the transfer \emph{source} and report TSRWGAN$\to$ATSyn for completeness.}
\label{tab:cross_domain}
\setlength{\tabcolsep}{5pt}
\renewcommand{\arraystretch}{1.2}
\small
\resizebox{\ifdim\width>\linewidth \linewidth\else\width\fi}{!}{%
\begin{tabular}{llr rlr rl rl}
\toprule
Direction & Model / variant & Iter & $\Delta$PSNR & 95\% CI & Win & $\Delta$SSIM & 95\% CI & LPIPS gain & 95\% CI \\
\midrule
\multirow{4}{*}{\shortstack[l]{ATSyn$\to$TSRWGAN\\\scriptsize $N{=}1000$}}
 & SimpleUNet3D & 26k & \bad{$-$0.040} & [$-$.045,$-$.035] & 32\% & \ns{+.0001} & [$-$.0000,+.0002] & \bad{$-$.0003} & [$-$.0005,$-$.0002] \\
 & VRT-T\,$\star$ & 30k & \g{\textbf{+0.052}} & [+.045,+.058] & 71\% & \g{\textbf{+.0017}} & [+.0015,+.0019] & \g{\textbf{+.0017}} & [+.0016,+.0019] \\
 & MambaTM generic & 36k & \ns{$-$0.022} & [$-$.055,+.011] & 51\% & \g{\textbf{+.0083}} & [+.0077,+.0088] & \g{\textbf{+.0033}} & [+.0031,+.0035] \\
\rowcolor{headline}
 & MambaTM \geo{}\,$\star$ & 83k & \g{\textbf{+0.267}} & [+.232,+.303] & 63\% & \bad{$-$.0020} & [$-$.0027,$-$.0013] & \g{\textbf{+.0062}} & [+.0056,+.0067] \\
\midrule
\multirow{4}{*}{\shortstack[l]{TSRWGAN$\to$ATSyn\\\scriptsize $N{=}100$}}
 & SimpleUNet3D & 44k & \ns{$-$0.016} & [$-$.075,+.032] & 58\% & \g{\textbf{+.0016}} & [+.0010,+.0023] & \ns{$-$.0007} & [$-$.0015,+.0001] \\
 & VRT-T & 90k & \ns{+0.000} & [$-$.033,+.038] & 43\% & \ns{+.0005} & [$-$.0002,+.0012] & \g{\textbf{+.0016}} & [+.0008,+.0025] \\
 & MambaTM generic & 35k & \bad{$-$0.404} & [$-$.553,$-$.278] & 8\% & \bad{$-$.0044} & [$-$.0056,$-$.0033] & \ns{+.0003} & [$-$.0012,+.0021] \\
 & MambaTM \geo{} & 37k & \bad{$-$0.618} & [$-$.724,$-$.520] & 1\% & \bad{$-$.0098} & [$-$.0115,$-$.0082] & \bad{$-$.0013} & [$-$.0025,$-$.0001] \\
\bottomrule
\end{tabular}}
\end{table}

\section{Cross-domain transfer on BVI-CLEAR}
\label{sec:supp_bvi_clear}
BVI-CLEAR is a small synthetic paired stress test and is not used for checkpoint selection or fine-tuning. We therefore treat it as supplementary transfer evidence only. The table reports paired gains against the matched baseline under the same ATSyn-selected checkpoints. Results are given in Table~\ref{tab:supp_bvi_clear_transfer}.

\begin{table}[ht]
\centering
\caption{\textbf{Cross-domain transfer on BVI-CLEAR (synthetic paired subset, $N{=}23$), ATSyn-selected checkpoints, no BVI fine-tuning.}
Paired video-level gains over the matched backbone baseline, and positive is better for all metrics (LPIPS gain $=$ baseline $-$ LECAT).
Bold marks a 95\% bootstrap CI that excludes zero, and \textcolor{gainpos}{green}/\textcolor{gainneg}{red} mark significant improvement/regression. $p$ is the one-sided paired test.
BVI-CLEAR is a small stress test, reported as supplementary transfer evidence only, not a primary benchmark.}
\label{tab:supp_bvi_clear_transfer}
\small
\setlength{\tabcolsep}{5pt}
\renewcommand{\arraystretch}{1.2}
\resizebox{\ifdim\width>\linewidth \linewidth\else\width\fi}{!}{%
\begin{tabular}{ll r l r r r l r l l}
\toprule
Backbone / variant & Ckpt & $\Delta$PSNR & 95\% CI & Win & $p$ & $\Delta$SSIM & 95\% CI & $\Delta$LPIPS gain & 95\% CI & Transfer \\
\midrule
VRT-T + LECAT & 30k & \g{\textbf{+0.0879}} & \textbf{[+.045,+.134]} & 78.3\% & $3.2{\times}10^{-4}$ & \g{\textbf{+.00241}} & \textbf{[+.0013,+.0038]} & \g{\textbf{+.00149}} & \textbf{[+.0011,+.0020]} & clean \\
VRT-T + LECAT & 69k & \bad{$-$0.0447} & [$-$.076,$-$.015] & 26.1\% & 0.995 & \bad{$-$.00077} & [$-$.0015,$-$.0000] & \g{\textbf{+.00087}} & \textbf{[+.0002,+.0016]} & LPIPS-only \\
MambaTM-Geo/noLPD & 83k & +0.0908 & [$-$.065,+.250] & 56.5\% & 0.180 & +.00120 & [$-$.0026,+.0047] & \g{\textbf{+.00397}} & \textbf{[+.0020,+.0063]} & perceptual \\
MambaTM-Geo/noLPD & 77k & \ns{$-$0.0390} & [$-$.116,+.028] & 52.2\% & 0.589 & \ns{+.00079} & [$-$.0015,+.0026] & \g{\textbf{+.00450}} & \textbf{[+.0035,+.0055]} & LPIPS-only \\
SimpleUNet3D + LECAT & 26k & \ns{$-$0.0149} & [$-$.039,+.009] & 39.1\% & 0.889 & \ns{$-$.00021} & [$-$.0007,+.0003] & \ns{+.00014} & [$-$.0008,+.0011] & inconclusive \\
SimpleUNet3D + LECAT & 58k & \g{\textbf{+0.0334}} & \textbf{[+.014,+.053]} & 73.9\% & 0.002 & \ns{+.00025} & [$-$.0002,+.0007] & \ns{+.00017} & [$-$.0004,+.0008] & PSNR-only \\
\bottomrule
\end{tabular}}
\end{table}

\section{LPD variants and an early ungated-variant diagnostic}
\label{sec:supp_lpd_ablation}
This section ranks the saved MambaTM correction-branch variants on ATSyn. The geometry-aware \geo{} variant, without additional LPD-derived conditioning in its correction branch, has the largest paired gains across ATSyn regimes, while the variant with an explicit LPD prior in the correction branch has smaller PSNR/SSIM gains and an LPIPS regression. The variants differ in capacity and selected checkpoint, so this ranking does not isolate the value of any component, and it applies only to the MambaTM backbone. A secondary early diagnostic of an ungated variant is also reported. Table~\ref{tab:mambatm_wms_ablation} reports per-regime gains, Table~\ref{tab:mambatm_wms_ablation_abs} the absolute operating points, and Table~\ref{tab:outgate_ablation} the ungated-variant diagnostic.

\providecommand{\g}[1]{\textcolor{gainpos}{#1}}
\providecommand{\bd}[1]{\textcolor{gainpos}{\textbf{#1}}}
\providecommand{\bad}[1]{\textcolor{gainneg}{#1}}
\providecommand{\ns}[1]{\textcolor{gray}{#1}}
\begin{table}[ht]
\centering
\setlength{\tabcolsep}{5pt}
\renewcommand{\arraystretch}{1.2}
\small
\caption{\textbf{ATSyn weak/medium/strong ablation across MambaTM LECAT variants.} Gains are reported at each variant's primary checkpoint (out\_film 36k, warp+canon 83k, full-LPD 99k), and positive is better for all three metrics. The geometry-aware \emph{warp+canon, no LPD} ($\star$, shaded) is best in every cell. Adding the explicit LPD prior (full LECAT) erases most PSNR/SSIM gains, non-significant at medium and strong turbulence, and \textcolor{gainneg}{regresses LPIPS at every strength}. One-sided Wilcoxon signed-rank markers for improvement are $^{***}p<10^{-3}$, $^{**}p<10^{-2}$, $^{*}p<0.05$, and ns (not significant), and $^{\ddagger}$ marks a significant \emph{regression} (two-sided $p<10^{-3}$).}
\label{tab:mambatm_wms_ablation}
\resizebox{\ifdim\width>\linewidth \linewidth\else\width\fi}{!}{%
\begin{tabular}{l rrrr}
\toprule
Variant & Weak & Medium & Strong & Overall \\
 & {\footnotesize n=38} & {\footnotesize n=31} & {\footnotesize n=31} & {\footnotesize n=100} \\
\midrule
\multicolumn{5}{l}{\textit{PSNR $\uparrow$ \;\; gain (dB)}}\\
\quad out\_film (corrector-only) & \g{+0.159}$^{***}$ & \g{+0.112}$^{**}$ & \g{+0.088}$^{**}$ & \g{+0.123}$^{***}$ \\
\rowcolor{headline}
\quad warp+canon, no LPD\,$\star$ & \bd{+0.347}$^{***}$ & \bd{+0.409}$^{***}$ & \bd{+0.348}$^{***}$ & \bd{+0.366}$^{***}$ \\
\quad full LPD (full LECAT) & \g{+0.118}$^{**}$ & \ns{+0.017$^{\text{ns}}$} & \ns{+0.038$^{\text{ns}}$} & \g{+0.062}$^{**}$ \\
\addlinespace[2pt]
\multicolumn{5}{l}{\textit{SSIM $\uparrow$ \;\; gain}}\\
\quad out\_film (corrector-only) & \g{+.0022}$^{**}$ & \g{+.0027}$^{***}$ & \ns{+.0009$^{\text{ns}}$} & \g{+.0020}$^{***}$ \\
\rowcolor{headline}
\quad warp+canon, no LPD\,$\star$ & \bd{+.0124}$^{***}$ & \bd{+.0152}$^{***}$ & \bd{+.0144}$^{***}$ & \bd{+.0139}$^{***}$ \\
\quad full LPD (full LECAT) & \g{+.0014}$^{*}$ & \bad{$-$.0004$^{\text{ns}}$} & \ns{+.0005$^{\text{ns}}$} & \ns{+.0006$^{\text{ns}}$} \\
\addlinespace[2pt]
\multicolumn{5}{l}{\textit{LPIPS $\downarrow$ \;\; gain (baseline $-$ LECAT)}}\\
\quad out\_film (corrector-only) & \g{+.0023}$^{***}$ & \g{+.0034}$^{***}$ & \g{+.0023}$^{**}$ & \g{+.0026}$^{***}$ \\
\rowcolor{headline}
\quad warp+canon, no LPD\,$\star$ & \bd{+.0182}$^{***}$ & \bd{+.0181}$^{***}$ & \bd{+.0224}$^{***}$ & \bd{+.0195}$^{***}$ \\
\quad full LPD (full LECAT) & \bad{$-$.0034$^{\ddagger}$} & \bad{$-$.0036$^{\ddagger}$} & \bad{$-$.0040$^{\ddagger}$} & \bad{$-$.0037$^{\ddagger}$} \\
\bottomrule
\end{tabular}}
\end{table}

\noindent Absolute baseline$\,\rightarrow\,$corrected operating points for the same ablation follow. Because variants are matched-iteration but selected at different iterations, absolute values are not directly comparable across rows and the paired gain is the relevant comparison.
\begin{table}[ht]
\centering
\setlength{\tabcolsep}{5pt}
\renewcommand{\arraystretch}{1.2}
\small
\caption{\textbf{ATSyn weak/medium/strong ablation across MambaTM LECAT variants (absolute values).} Each cell shows baseline\,$\rightarrow$\,+LECAT with the paired gain, and positive gain is better for all three metrics (LPIPS gain $=$ baseline $-$ LECAT). The geometry-aware \emph{warp+canon, no LPD} ($\star$) improves every cell. Adding the explicit LPD prior (full LECAT) leaves PSNR/SSIM essentially flat (ns at medium/strong) and \textcolor{gainneg}{regresses LPIPS at every strength}. Baselines are matched-iter and differ across variants (out\_film 36k, warp+canon 83k, full-LPD 99k). Absolute +LECAT values are therefore not directly comparable across rows, and the paired gain is the relevant comparison. One-sided Wilcoxon markers for improvement are $^{***}p<10^{-3}$, $^{**}p<10^{-2}$, $^{*}p<0.05$, and ns, and $\ddagger$ marks a significant \emph{regression} (two-sided $p<10^{-3}$).}
\label{tab:mambatm_wms_ablation_abs}
\resizebox{\ifdim\width>\linewidth \linewidth\else\width\fi}{!}{%
\begin{tabular}{l cccc}
\toprule
Variant (base\,$\rightarrow$\,+LECAT) & Weak & Medium & Strong & Overall \\
\midrule
\multicolumn{5}{l}{\textit{PSNR $\uparrow$ (dB)}}\\
\quad out\_film    & 28.44$\to$28.60 \textcolor{gainpos}{\tiny+0.16***} & 27.58$\to$27.69 \textcolor{gainpos}{\tiny+0.11**} & 26.14$\to$26.23 \textcolor{gainpos}{\tiny+0.09**} & 27.46$\to$27.58 \textcolor{gainpos}{\tiny+0.12***} \\
\rowcolor{headline}
\quad warp+canon\,$\star$ & 28.62$\to$\textbf{28.97} \textcolor{gainpos}{\tiny+0.35***} & 27.72$\to$\textbf{28.13} \textcolor{gainpos}{\tiny+0.41***} & 26.22$\to$\textbf{26.56} \textcolor{gainpos}{\tiny+0.35***} & 27.60$\to$\textbf{27.96} \textcolor{gainpos}{\tiny+0.37***} \\
\quad full LPD     & 28.78$\to$28.90 \textcolor{gainpos}{\tiny+0.12**} & 27.93$\to$27.95 {\tiny+0.02\,ns} & 26.43$\to$26.47 {\tiny+0.04\,ns} & 27.79$\to$27.85 \textcolor{gainpos}{\tiny+0.06**} \\
\addlinespace[1pt]
\multicolumn{5}{l}{\textit{SSIM $\uparrow$}}\\
\quad out\_film    & .854$\to$.856 \textcolor{gainpos}{\tiny+.0022**} & .834$\to$.837 \textcolor{gainpos}{\tiny+.0027***} & .788$\to$.788 {\tiny+.0009\,ns} & .827$\to$.829 \textcolor{gainpos}{\tiny+.0020***} \\
\rowcolor{headline}
\quad warp+canon\,$\star$ & .853$\to$\textbf{.865} \textcolor{gainpos}{\tiny+.0124***} & .833$\to$\textbf{.848} \textcolor{gainpos}{\tiny+.0152***} & .785$\to$\textbf{.800} \textcolor{gainpos}{\tiny+.0144***} & .826$\to$\textbf{.840} \textcolor{gainpos}{\tiny+.0139***} \\
\quad full LPD     & .860$\to$.861 \textcolor{gainpos}{\tiny+.0014*} & .843$\to$\textcolor{gainneg}{.842} \textcolor{gainneg}{\tiny$-$.0004\,ns} & .795$\to$.796 {\tiny+.0005\,ns} & .834$\to$.835 {\tiny+.0006\,ns} \\
\addlinespace[1pt]
\multicolumn{5}{l}{\textit{LPIPS $\downarrow$}}\\
\quad out\_film    & .214$\to$.212 \textcolor{gainpos}{\tiny+.0023***} & .210$\to$.207 \textcolor{gainpos}{\tiny+.0034***} & .261$\to$.258 \textcolor{gainpos}{\tiny+.0023**} & .227$\to$.225 \textcolor{gainpos}{\tiny+.0026***} \\
\rowcolor{headline}
\quad warp+canon\,$\star$ & .216$\to$\textbf{.198} \textcolor{gainpos}{\tiny+.0182***} & .208$\to$\textbf{.190} \textcolor{gainpos}{\tiny+.0181***} & .262$\to$\textbf{.240} \textcolor{gainpos}{\tiny+.0224***} & .228$\to$\textbf{.208} \textcolor{gainpos}{\tiny+.0195***} \\
\quad full LPD     & .200$\to$\textcolor{gainneg}{.203} \textcolor{gainneg}{\tiny$-$.0034\,$\ddagger$} & .193$\to$\textcolor{gainneg}{.197} \textcolor{gainneg}{\tiny$-$.0036\,$\ddagger$} & .242$\to$\textcolor{gainneg}{.246} \textcolor{gainneg}{\tiny$-$.0040\,$\ddagger$} & .211$\to$\textcolor{gainneg}{.215} \textcolor{gainneg}{\tiny$-$.0037\,$\ddagger$} \\
\bottomrule
\end{tabular}}
\end{table}

\noindent\emph{Early ungated-variant diagnostic.} In an early TSRWGAN evaluation we also ran an \emph{ungated} variant
(residual head always written, no convex output gate $\lambda$) against its bare baseline. It keeps SSIM/LPIPS gains positive, while its $\Delta$PSNR
is $+0.06$\,dB overall with a CI crossing zero and $-0.13$\,dB under strong turbulence. No gated variant was evaluated in the same setup,
so this result motivates a controlled gate comparison but does not establish that removing the gate caused the strong-regime result or that the gate suppresses it. We report it only as a self-contained diagnostic
(Table~\ref{tab:outgate_ablation}, early evaluation setup, baseline $\sim$25.3\,dB) and do not merge it into
the main TSRWGAN tables.
\begin{table}[ht]\centering\footnotesize\setlength{\tabcolsep}{5pt}
\caption{\textbf{Early ungated-variant diagnostic (TSRWGAN test270, $N{=}1000$), the corrector \emph{without} the
convex output gate.} Paired gains of the ungated residual head over its matched-iteration MambaTM
baseline (iter 68k). \textcolor{gainpos}{green}/\textcolor{gainneg}{red} mark significant
improvement/regression. The ungated variant keeps SSIM and LPIPS gains positive. Its overall $\Delta$PSNR is $+0.06$\,dB (95\% CI crosses zero) and becomes \emph{negative}
under strong turbulence ($-0.13$\,dB). No gated variant was run in this setup, so the result motivates a controlled
gate comparison but does not show that gate removal caused it. (Early evaluation setup, baseline
$\sim$25.3\,dB, reported as a paired diagnostic, not directly comparable to the absolute values of
Table~\ref{tab:supp_tsrwgan_variants}.)}
\label{tab:outgate_ablation}
\resizebox{\ifdim\width>\linewidth \linewidth\else\width\fi}{!}{%
\begin{tabular}{l r r r}
\toprule
Regime ($N$) & $\Delta$PSNR (dB) & $\Delta$SSIM & LPIPS gain \\
\midrule
weak ($250$)    & \g{$+0.233$}  & \g{$+.0141$} & \g{$+.0079$} \\
medium ($250$)  & \g{$+0.258$}  & \g{$+.0168$} & \g{$+.0107$} \\
strong ($500$)  & \bad{$-0.128$} & \bad{$-.0017$} & \g{$+.0118$} \\
\midrule
\textbf{overall ($1000$)} & \ns{$+0.059$} & \g{$+.0069$} & \g{$+.0106$} \\
\bottomrule\end{tabular}}
\end{table}

\section{TSRWGAN MambaTM variant comparison}
\label{sec:supp_tsrwgan_variants}
This section compares MambaTM correction variants on TSRWGAN at their own validation-selected primary checkpoints. The generic variant gives the larger PSNR/LPIPS gains on TSRWGAN, while \geo{} has the larger SSIM gain there and the larger gains on ATSyn. The ranking is dataset-dependent, so no single variant is best on both datasets. Table~\ref{tab:supp_tsrwgan_variants} gives the comparison.

\begin{table}[ht]
\centering
\caption{\textbf{TSRWGAN ($N{=}1000$): MambaTM correction-branch variants at their own validation-selected primary checkpoints.}
Paired gains over the matched-iteration baseline, where positive is better (LPIPS gain $=$ baseline $-$ corrected), with 95\% bootstrap CIs and win $=$ per-video win rate.
The generic variant attains the larger PSNR and LPIPS gains on TSRWGAN, while \geo{} has the larger SSIM gain here and the larger gains in every ATSyn cell (Table~\ref{tab:mambatm_wms_ablation}). Variant ranking is dataset-dependent. \fulllpd{} has no TSRWGAN run. All cells $^{***}$ (Wilcoxon one-sided $p{<}10^{-3}$).}
\label{tab:supp_tsrwgan_variants}
\setlength{\tabcolsep}{5pt}
\renewcommand{\arraystretch}{1.2}
\small
\resizebox{\ifdim\width>\linewidth \linewidth\else\width\fi}{!}{%
\begin{tabular}{l c r@{$\,\to\,$}l l c l l l}
\toprule
Variant & Iter & \multicolumn{2}{c}{PSNR} & $\Delta$PSNR (95\% CI) & win & $\Delta$SSIM (95\% CI) & LPIPS gain (95\% CI) & win \\
\midrule
\generic{} (no warp/canon, no LPD) & 35k & 28.11 & 28.66 & \g{+0.552}$^{***}$ {\scriptsize[+.47,+.63]} & 80\% & \g{+.0048}$^{***}$ {\scriptsize[.0042,.0054]} & \g{+.0069}$^{***}$ {\scriptsize[.0064,.0074]} & 88\% \\
\rowcolor{headline}
\geo{} (warp+canon, no LPD)\,$\star$ & 37k & 28.21 & 28.62 & \g{+0.412}$^{***}$ {\scriptsize[+.34,+.48]} & 74\% & \g{+.0063}$^{***}$ {\scriptsize[.0055,.0071]} & \g{+.0012}$^{***}$ {\scriptsize[.0008,.0016]} & 58\% \\
\fulllpd{} & \multicolumn{8}{c}{\textit{no TSRWGAN run (LPD ablation evaluated on ATSyn only, Table~\ref{tab:mambatm_wms_ablation})}} \\
\bottomrule
\end{tabular}}
\end{table}

\section{Sensitivity checkpoints at strong operating points}
\sloppy
\label{sec:supp_sensitivity}
This section tests whether the correction only helps weak baselines or easy checkpoints. Sensitivity-A uses a dataset-specific PSNR-stress operating point. ATSyn and TMT use their explicit Medium/Strong turbulence-strength regimes, while TSRWGAN uses the predefined physical-condition category supplied by the dataset as its stress subset. Sensitivity-B evaluates high-baseline operating points where each backbone is already near its strongest validation performance. These tables are secondary to the primary checkpoints and show how the gains depend on the operating point. Table~\ref{tab:sensA} reports the PSNR-stress checkpoints and Table~\ref{tab:sensB_wms} the high-baseline operating points.

These two tables evaluate the corrector at \emph{operating} checkpoints rather than the balanced primary, to test whether the method helps only at weak baselines or weak checkpoints. Sensitivity-A (Table~\ref{tab:sensA}) takes each backbone's dataset-specific PSNR-stress checkpoint, and Sensitivity-B (Table~\ref{tab:sensB_wms}) takes the \emph{high-baseline} operating point, where every backbone is already near its strongest.
\begin{table}[ht]
\centering
\caption{\textbf{Sensitivity-A: dataset-specific PSNR-stress checkpoints across backbones (ATSyn, TSRWGAN, and TMT).} ATSyn and TMT use their explicit Medium/Strong turbulence regimes, while TSRWGAN uses the predefined physical-condition category supplied by the dataset as its stress subset and is not treated as a Weak/Medium/Strong breakdown.
PSNR/SSIM/LPIPS are shown as raw baseline$\rightarrow$+LECAT so the gain has context, and only PSNR carries a paired $\Delta$ with 95\% bootstrap CI and per-video win rate (LPIPS lower is better).
Checkpoints are UNet3D 53k, VRT-T 28k, out\_film 100k, warp+canon 88k, and full-LPD 87k on ATSyn, UNet3D 61k, VRT-T 61k, and warp+canon 69k on TSRWGAN, and UNet3D 45k, VRT-T 56k, and warp+canon 69k on TMT (400-clip). $N{=}100$ (ATSyn and TMT, VRT-T 90) and $1000$ (TSRWGAN).
out\_film and full-LPD have no TSRWGAN/TMTbox Sens-A. $\star$ marks the main model, \textcolor{gainneg}{red} marks a regression, and Wilcoxon markers are $^{***}p{<}10^{-3}$, $^{**}p{<}10^{-2}$, $^{*}p{<}0.05$, and ns.}
\label{tab:sensA}
\setlength{\tabcolsep}{5pt}
\renewcommand{\arraystretch}{1.2}
\small
\resizebox{\ifdim\width>\linewidth \linewidth\else\width\fi}{!}{%
\begin{tabular}{ll r@{$\,\to\,$}l r@{\;}l r r@{$\,\to\,$}l r@{$\,\to\,$}l}
\toprule
Data & Backbone / variant & \multicolumn{2}{c}{PSNR} & \multicolumn{2}{c}{$\Delta$PSNR (95\% CI)} & Win & \multicolumn{2}{c}{SSIM} & \multicolumn{2}{c}{LPIPS} \\
\midrule
\multirow{5}{*}{ATSyn}
 & SimpleUNet3D            & 27.595 & \textbf{27.644} & \g{+0.049}$^{***}$ & {\scriptsize[.039,.059]} & 89\% & .8323 & .8329 & .2485 & .2485 \\
 & VRT-T                   & 27.062 & \textbf{27.251} & \g{+0.188}$^{***}$ & {\scriptsize[.153,.227]} & 94\% & .8129 & .8161 & .2513 & .2487 \\
 & MambaTM out\_film       & 27.812 & \textbf{27.881} & \g{+0.070}$^{***}$ & {\scriptsize[.035,.107]} & 63\% & .8351 & .8354 & .2139 & \bad{.2141} \\
\rowcolor{headline}
 & MambaTM warp+canon, no LPD\,$\star$ & 27.655 & \textbf{28.014} & \g{\textbf{+0.359}}$^{***}$ & {\scriptsize[.309,.414]} & \textbf{96\%} & .8317 & .8403 & .2202 & .2075 \\
 & MambaTM full LPD        & 27.721 & \textbf{27.741} & \ns{+0.021$^{\text{ns}}$} & {\scriptsize[$-$.018,.059]} & 60\% & .8331 & \bad{.8317} & .2180 & \bad{.2192} \\
\midrule
\multirow{3}{*}{TSRWGAN}
 & SimpleUNet3D            & 29.734 & \textbf{29.872} & \g{+0.138}$^{***}$ & {\scriptsize[.102,.174]} & 58\% & .8731 & .8732 & .1940 & .1938 \\
 & VRT-T                   & 29.548 & \textbf{29.681} & \g{+0.133}$^{***}$ & {\scriptsize[.093,.178]} & 59\% & .8692 & .8696 & .1998 & \bad{.2002} \\
\rowcolor{headline}
 & MambaTM warp+canon, no LPD\,$\star$ & 29.918 & \textbf{30.163} & \g{\textbf{+0.246}}$^{***}$ & {\scriptsize[.211,.280]} & \textbf{72\%} & .8747 & .8773 & .1847 & .1829 \\
\midrule
\multirow{3}{*}{\shortstack[l]{TMT\\\scriptsize 400-clip}}
 & SimpleUNet3D & 26.832 & \textbf{26.861} & \g{+0.028}$^{***}$ & {\scriptsize[+.019,+.038]} & 78\% & .8000 & .8005 & .2766 & .2762 \\
 & VRT-T & 26.712 & \textbf{26.815} & \g{+0.104}$^{***}$ & {\scriptsize[+.084,+.125]} & 89\% & .7990 & .7999 & .2768 & .2728 \\
\rowcolor{headline}
 & MambaTM warp+canon, no LPD\,$\star$ & 26.940 & \textbf{26.996} & \g{\textbf{+0.057}}$^{***}$ & {\scriptsize[+.026,+.091]} & 67\% & .8024 & .8035 & .2478 & .2425 \\
\bottomrule
\end{tabular}}
\end{table}

\begin{table}[ht]
\centering
\caption{\textbf{Sensitivity-B: high-baseline operating checkpoints, split by turbulence strength, on the small-data ATSyn benchmark and the third-dataset \textbf{TMT} benchmark.} Per-backbone high-baseline checkpoints are UNet3D 58k, VRT-T 69k, out\_film 65k, warp+canon 77k, and full-LPD 78k on ATSyn, and UNet3D 94k, VRT-T 93k, and warp+canon 101k on TMT ($N{=}100$ videos, VRT-T 90). PSNR/SSIM/LPIPS shown as raw baseline$\rightarrow$+LECAT, and only PSNR carries a paired $\Delta$ with 95\% CI and per-video win rate (LPIPS lower is better). For each turbulence level (within a dataset), \underline{\textbf{bold-underlined}} marks the strongest \emph{baseline} across backbones and \textbf{bold}$^{**}$ the strongest \emph{+LECAT} output when it also exceeds every backbone baseline at that level. On both datasets the geometry-aware model ($\star$) has the highest +LECAT PSNR at every level and exceeds the strongest uncorrected baseline. $\star$ marks the main model, \textcolor{gainneg}{red} marks a regression, and Wilcoxon markers are $^{***}p{<}10^{-3}$, $^{**}p{<}10^{-2}$, $^{*}p{<}0.05$, and ns.}
\label{tab:sensB_wms}
\setlength{\tabcolsep}{5pt}\renewcommand{\arraystretch}{1.2}\small
\resizebox{\ifdim\width>\linewidth \linewidth\else\width\fi}{!}{%
\begin{tabular}{lll r@{$\,\to\,$}l r@{\;}l r r@{$\,\to\,$}l r@{$\,\to\,$}l}
\toprule
Data & Backbone & Level & \multicolumn{2}{c}{PSNR} & \multicolumn{2}{c}{$\Delta$PSNR (95\% CI)} & Win & \multicolumn{2}{c}{SSIM} & \multicolumn{2}{c}{LPIPS} \\
\midrule
\multirow{20}{*}{\rotatebox{90}{\textbf{ATSyn}\;(small data)}}
 & \multirow{4}{*}{SimpleUNet3D} & weak & 28.605 & 28.647 & \g{+0.043}$^{***}$ & {\scriptsize[0.026,0.059]} & 84\% & 0.859 & 0.860 & 0.232 & 0.232 \\
 & & medium & 27.776 & 27.822 & \g{+0.045}$^{***}$ & {\scriptsize[0.029,0.063]} & 90\% & 0.842 & 0.843 & 0.225 & 0.225 \\
 & & strong & 26.282 & 26.312 & \g{+0.030}$^{***}$ & {\scriptsize[0.017,0.042]} & 87\% & 0.792 & 0.792 & 0.288 & 0.287 \\
 & & \textbf{overall} & 27.628 & 27.667 & \g{+0.039}$^{***}$ & {\scriptsize[0.031,0.048]} & 87\% & 0.833 & 0.834 & 0.247 & 0.247 \\
\cmidrule(l){2-12}
 & \multirow{4}{*}{VRT-T} & weak & 28.613 & 28.672 & \g{+0.059}$^{**}$ & {\scriptsize[0.024,0.100]} & 70\% & 0.854 & 0.855 & 0.235 & 0.235 \\
 & & medium & 27.775 & 27.868 & \g{+0.093}$^{***}$ & {\scriptsize[0.050,0.137]} & 77\% & 0.844 & 0.846 & 0.218 & \bad{0.218} \\
 & & strong & 25.936 & 26.070 & \g{+0.134}$^{***}$ & {\scriptsize[0.089,0.180]} & 90\% & 0.781 & 0.784 & 0.290 & 0.290 \\
 & & \textbf{overall} & 27.441 & 27.537 & \g{+0.095}$^{***}$ & {\scriptsize[0.070,0.121]} & 79\% & 0.826 & 0.829 & 0.248 & \bad{0.248} \\
\cmidrule(l){2-12}
 & \multirow{4}{*}{MambaTM out\_film} & weak & 28.880 & 28.903 & \ns{+0.023$^{\text{ns}}$} & {\scriptsize[-0.003,0.050]} & 58\% & 0.862 & 0.862 & 0.202 & \bad{0.202} \\
 & & medium & 27.972 & 27.990 & \ns{+0.019$^{\text{ns}}$} & {\scriptsize[-0.018,0.065]} & 48\% & 0.843 & \bad{0.842} & 0.197 & 0.197 \\
 & & strong & 26.486 & 26.482 & \bad{-0.004$^{\text{ns}}$} & {\scriptsize[-0.044,0.030]} & 61\% & 0.796 & \bad{0.796} & 0.246 & \bad{0.246} \\
 & & \textbf{overall} & 27.856 & 27.869 & \ns{+0.013$^{\text{ns}}$} & {\scriptsize[-0.007,0.034]} & 56\% & 0.836 & \bad{0.835} & 0.214 & \bad{0.214} \\
\cmidrule(l){2-12}
\rowcolor{headline}\cellcolor{white} & & weak & \underline{\textbf{28.923}} & \textbf{29.027}$^{**}$ & \g{+0.105}$^{***}$ & {\scriptsize[0.071,0.138]} & 89\% & 0.862 & 0.864 & 0.202 & 0.199 \\
\rowcolor{headline}\cellcolor{white} & & medium & \underline{\textbf{28.013}} & \textbf{28.133}$^{**}$ & \g{+0.120}$^{***}$ & {\scriptsize[0.090,0.155]} & 100\% & 0.844 & 0.847 & 0.196 & 0.191 \\
\rowcolor{headline}\cellcolor{white} & & strong & 26.506 & \textbf{26.595}$^{**}$ & \g{+0.089}$^{***}$ & {\scriptsize[0.055,0.126]} & 87\% & 0.797 & 0.800 & 0.246 & 0.240 \\
\rowcolor{headline}\cellcolor{white} & \multirow{-4}{*}{MambaTM warp+canon, no LPD\,$\star$} & \textbf{overall} & \underline{\textbf{27.891}} & \textbf{27.996}$^{**}$ & \g{+0.105}$^{***}$ & {\scriptsize[0.086,0.125]} & 92\% & 0.836 & 0.839 & 0.214 & 0.209 \\
\cmidrule(l){2-12}
 & \multirow{4}{*}{MambaTM full LPD} & weak & 28.915 & 28.928 & \ns{+0.012$^{\text{ns}}$} & {\scriptsize[-0.004,0.030]} & 50\% & 0.863 & 0.863 & 0.202 & 0.202 \\
 & & medium & 28.012 & 28.009 & \bad{-0.003$^{\text{ns}}$} & {\scriptsize[-0.019,0.013]} & 52\% & 0.844 & \bad{0.843} & 0.196 & 0.196 \\
 & & strong & \underline{\textbf{26.514}} & 26.499 & \bad{-0.015$^{\text{ns}}$} & {\scriptsize[-0.033,0.002]} & 39\% & 0.797 & \bad{0.797} & 0.246 & \bad{0.246} \\
 & & \textbf{overall} & 27.891 & 27.890 & \bad{-0.001$^{\text{ns}}$} & {\scriptsize[-0.011,0.009]} & 47\% & 0.837 & \bad{0.836} & 0.214 & 0.214 \\
\midrule
\multirow{12}{*}{\rotatebox{90}{\textbf{TMT}\;(third dataset)}}
 & \multirow{4}{*}{SimpleUNet3D} & weak & 29.642 & 29.670 & \g{+0.028}$^{**}$ & {\scriptsize[+.002,+.052]} & 74\% & .8713 & .8715 & .2472 & .2468 \\
 & & medium & 26.324 & 26.349 & \g{+0.025}$^{*}$ & {\scriptsize[+.010,+.042]} & 70\% & .7952 & .7955 & .2713 & \bad{.2719} \\
 & & strong & 24.891 & 24.927 & \g{+0.036}$^{***}$ & {\scriptsize[+.023,+.049]} & 91\% & .7413 & .7421 & .3072 & \bad{.3080} \\
 & & \textbf{overall} & 26.979 & 27.009 & \g{+0.030}$^{***}$ & {\scriptsize[+.019,+.040]} & 78\% & .8033 & .8037 & .2750 & \bad{.2753} \\
\cmidrule(l){2-12}
 & \multirow{4}{*}{VRT-T} & weak & 29.566 & 29.651 & \g{+0.085}$^{***}$ & {\scriptsize[+.043,+.141]} & 82\% & .8698 & .8706 & .2436 & .2430 \\
 & & medium & 26.315 & 26.352 & \g{+0.037}$^{***}$ & {\scriptsize[+.007,+.065]} & 82\% & .7941 & .7956 & .2728 & .2717 \\
 & & strong & 24.910 & 24.945 & \g{+0.035}$^{***}$ & {\scriptsize[+.017,+.053]} & 82\% & .7417 & .7428 & .3071 & .3058 \\
 & & \textbf{overall} & 26.957 & 27.009 & \g{+0.053}$^{***}$ & {\scriptsize[+.033,+.075]} & 82\% & .8026 & .8037 & .2742 & .2732 \\
\cmidrule(l){2-12}
\rowcolor{headline}\cellcolor{white} & & weak & \underline{\textbf{29.749}} & \textbf{29.778}$^{**}$ & \ns{+0.029$^{\text{ns}}$} & {\scriptsize[-.001,+.057]} & 68\% & .8717 & .8717 & .2111 & .2101 \\
\rowcolor{headline}\cellcolor{white} & & medium & \underline{\textbf{26.465}} & \textbf{26.517}$^{**}$ & \g{+0.052}$^{***}$ & {\scriptsize[+.036,+.066]} & 88\% & .7964 & .7974 & .2387 & .2372 \\
\rowcolor{headline}\cellcolor{white} & & strong & \underline{\textbf{25.071}} & \textbf{25.123}$^{**}$ & \g{+0.051}$^{***}$ & {\scriptsize[+.026,+.075]} & 88\% & .7442 & .7447 & .2737 & .2733 \\
\rowcolor{headline}\cellcolor{white} & \multirow{-4}{*}{MambaTM warp+canon, no LPD\,$\star$} & \textbf{overall} & \underline{\textbf{27.122}} & \textbf{27.166}$^{**}$ & \g{+0.044}$^{***}$ & {\scriptsize[+.030,+.057]} & 81\% & .8048 & .8053 & .2409 & .2399 \\
\bottomrule\end{tabular}}\end{table}

\paragraph{High-baseline operating points (Table~\ref{tab:sensB_wms}).}
At these checkpoints the geometry-aware \geo{} MambaTM model attains the highest corrected PSNR at every turbulence level on both datasets (ATSyn weak/medium/strong/overall and TMT weak/medium/strong/overall), and its corrected output exceeds every uncorrected backbone baseline at every level, including the strongest competing baselines from SimpleUNet3D, VRT-T, and the MambaTM out\_film and full-LPD variants (e.g.\ ATSyn strong $26.595{>}26.514$, TMT strong $25.123{>}25.071$). These absolute comparisons span backbones with different capacities and selected checkpoints. The paired gain is largest in medium and strong turbulence (ATSyn $+0.120/+0.089$\,dB with $92\%$ overall win, TMT $+0.052/+0.051$\,dB), and the weak-TMT gain is small and not individually significant. SimpleUNet3D and VRT-T also improve consistently in PSNR on both datasets (ATSyn $+0.039$/$+0.095$\,dB overall, TMT $+0.030$/$+0.053$\,dB), so the paired improvement is not specific to MambaTM.
The effect is \emph{architecture-sensitive}. The MambaTM out-film and full-LPD variants show insignificant or slightly negative changes at several high-baseline operating points. We therefore do not claim that every corrector variant improves at every operating point. Among the configurations evaluated here, the geometry-aligned branch without additional LPD-derived conditioning gave the most consistent high-baseline gains, which does not by itself isolate a geometric cause.

\section{Backbone implementation details and per-backbone corrector configurations}
\label{sec:supp_backbone_configs}
This section gives the implementation details needed to reproduce the three backbone instantiations. It explains the reduced VRT-T preset, the convolutional SimpleUNet3D backbone, and the MambaTM \geo{} configuration, including insertion site, temporal radius, latent dimension, residual scale, and gate bias. These details are kept in the supplement because the main paper reports within-backbone paired gains rather than cross-backbone architecture comparisons. The corresponding insertion-site diagrams are in Supplementary Sec.~\ref{sec:supp_architecture} (Figs.~\ref{fig:insertion} and~\ref{fig:insertion_hosts}), and the resulting parameter counts in Table~\ref{tab:param_overhead}.

\begin{table*}[t]
\caption{\textbf{LECAT configurations and overhead on ATSyn.} The baseline is the same backbone trained separately without \lecat{}. Training time per step is reported as a percentage increase over the baseline (Table~\ref{tab:compute_overhead}).}
\label{tab:configs}
\centering\footnotesize
\setlength{\tabcolsep}{5pt}
\begin{tabular}{@{}llccc@{}}
\toprule
\textbf{Backbone} & \textbf{\lecat{} configuration} & \textbf{Params (M)} & \textbf{$\Delta$Params} & \textbf{Time per step}\\
\midrule
MambaTM & \geo{} with warp $+$ canon.\ $+$ FiLM, $d{=}96$, $r{=}3$ & $7.239\!\to\!7.453$ & $+2.95\%$ & $+15.0\%$\\
VRT-T & generic $+$ FiLM, $d{=}96$, $r{=}3$ & $1.907\!\to\!2.035$ & $+6.69\%$ & $+16.9\%$\\
SimpleUNet3D & warp $+$ canon.\ $+$ FiLM, $d{=}96$, $r{=}3$ & $6.985\!\to\!7.349$ & $+5.20\%$ & $+73.1\%$\\
\bottomrule
\end{tabular}
\end{table*}

\noindent\textbf{Why ``VRT-T''.} We write \emph{VRT-T} (``VRT-Tiny'') for our \emph{tiny}
reimplementation of the VRT transformer restoration backbone \citep{vrt}. It preserves VRT's
structural skeleton and spatial/temporal attention factorization but at a small preset
($\approx$1.9\,M parameters), with the heavier alignment machinery removed (detailed below). The
suffix ``-T'' signals this reduced-capacity preset and distinguishes it from the full published VRT.
It is \emph{not} a separate published model. The tiny preset is what makes the dense matched-checkpoint
twin-run sweeps tractable on a small training set and moderate iteration budget.

\noindent\textbf{VRT-T backbone.} Our transformer backbone is a simplified-but-faithful
VRT \citep{vrt}. We keep the structural skeleton (shallow per-frame feature
extraction $\to$ hierarchical reduction to $1/4$ resolution $\to$ a body of
factorized spatiotemporal transformer blocks $\to$ reconstruction head with
residual output) and VRT's spatial/temporal attention factorization with the full
$4\times$ FFN ratio. We omit the multi-window TMSA cascade, parallel warping, and
flow/deformable alignment, and reduce capacity to a tiny preset
(embed dims $24/48/128$, body depth $5$, $4$ heads, $\approx$1.9\,M parameters),
which permits dense matched-checkpoint sweeps. Because the backbone contains no
flow-based alignment, the corrector's temporal attention adds a mechanism
the backbone lacks rather than duplicating one. The corrector inserts
at the post-norm body output (the $1/4$-resolution pre-reconstruction latent), and
$\hat y_{\mathrm{base}}$ and $\hat y_{\mathrm{corr}}$ share the identical
reconstruction head.

\noindent\textbf{Per-backbone corrector configurations.} The corrector \emph{module}
(temporal window $K{=}2r{+}1$, latent gate, convex output gate) is shared code
across backbones, while the enabled components differ per backbone.
MambaTM \geo{} uses warp $+$ canonicalization $+$ strength FiLM
(dim $96$, $r{=}3$, $\alpha_{\mathrm{init}}{=}0.15$, max latent offset $\rho{=}2.0$, gate bias $-1.25$). VRT-T uses the generic branch with strength FiLM and
\emph{no} warp/canonicalization (dim $96$, $r{=}3$, $\alpha_{\mathrm{init}}{=}0.2$,
gate bias $-0.5$), as its transformer body is not flow-aligned.
SimpleUNet3D uses the geometry-aware branch (warp $+$ canonicalization $+$ strength FiLM as in \geo{}, dim $96$, $r{=}3$,
$\alpha_{\mathrm{init}}{=}0.25$, gate bias $-0.25$), applied at its lower-resolution bottleneck. The complete per-backbone and per-run configurations are specified in Supplementary Sec.~\ref{sec:supp_repro} and Table~\ref{tab:supp_repro_train}.

\paragraph{Correction-path regularizers ($\mathcal R_{\mathrm{corr}}$).}
The main-paper objective adds $\mathcal R_{\mathrm{corr}}$, a small set of auxiliary stabilizers on the correction pathway. In the launch configurations, the default active terms are a squared-magnitude penalty on the latent edit $\lVert\Delta h\rVert_2^2$ and an $\ell_1$ penalty on its frame-to-frame temporal variation $\lVert\Delta h_t-\Delta h_{t-1}\rVert_1$ (both with weight $10^{-4}$). Optional terms, enabled per variant where noted, include offset magnitude $\lVert f\rVert_1$, first-order offset smoothness $\mathrm{TV}_{xy}(f)$, a canonical-anchor consistency penalty $\lVert h-h_c\rVert_2^2$, and $\ell_1$ sparsity on the output-gate map. These terms are intended to stabilize early training.

\section{Qualitative temporal analysis}
\label{sec:supp_temporal_qual}
\begin{figure}[t]
\centering
\includegraphics[width=0.98\textwidth]{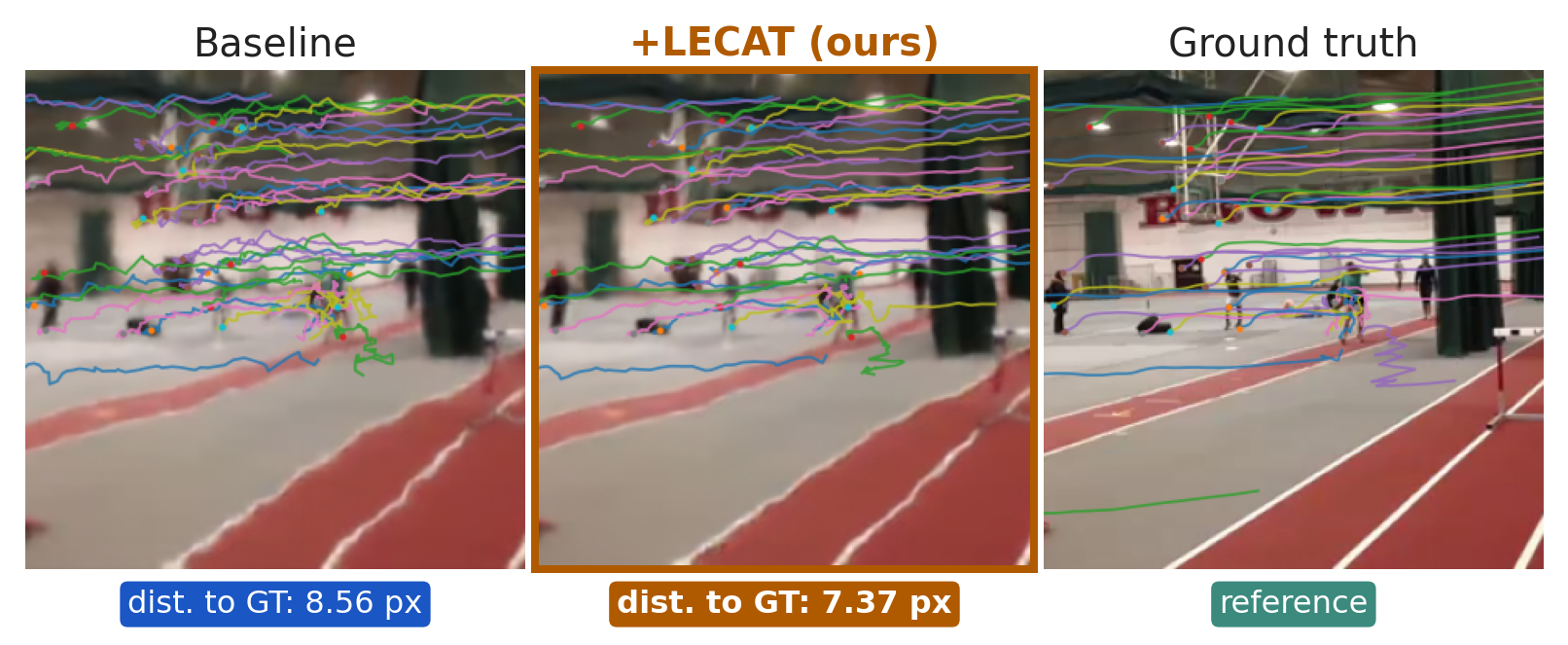}
\caption{\textbf{Trajectory fidelity to ground truth (strong-turbulence ATSyn test sequence, MambaTM backbone).} KLT trajectories tracked from identical seed points in every stream. Badges give the \emph{mean distance to the GT tracks}, that is, the Euclidean distance between each seeded point's trajectory in the restored stream and its trajectory in the ground-truth video, averaged over time and over all trails (the primary fidelity metric of Table~\ref{tab:temporal}). The \lecat{} output is both smoother and \emph{closer} to the ground-truth trajectories than the twin baseline.}
\label{fig:trajdev}
\end{figure}

\begin{figure}[t]
\centering
\includegraphics[width=0.9\textwidth]{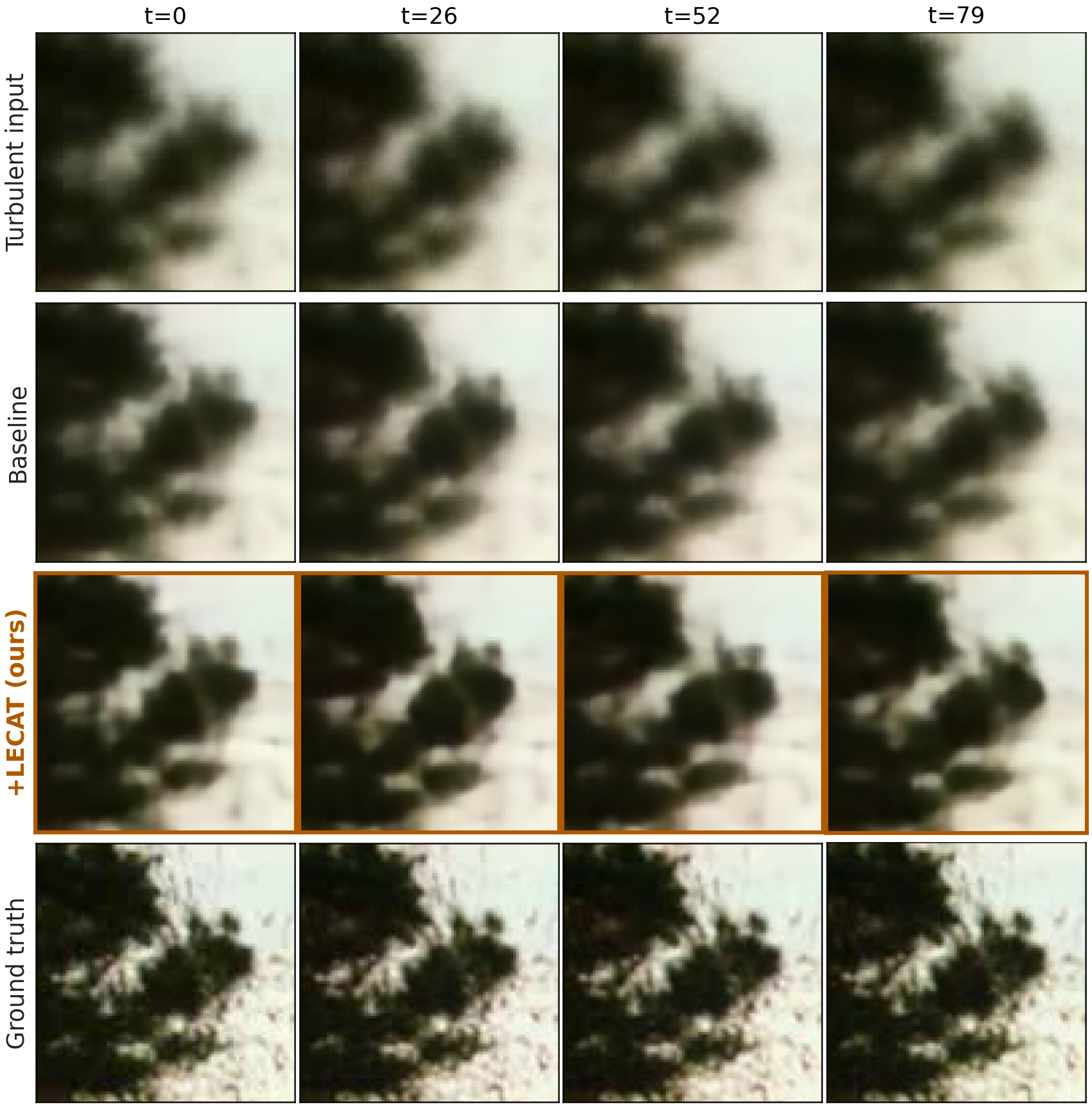}
\caption{\textbf{Zoomed crop over time (weak-turbulence ATSyn test sequence, MambaTM backbone).} Rows show the turbulent input, twin baseline, \lecat{} output, and GT, and columns show frames across the 80-frame clip. The \lecat{} output retains foliage texture that the twin baseline over-smooths, consistently across time and visibly closer to GT.}
\label{fig:zoom_strip}
\end{figure}

\begin{figure}[t]
\centering
\includegraphics[width=0.98\textwidth]{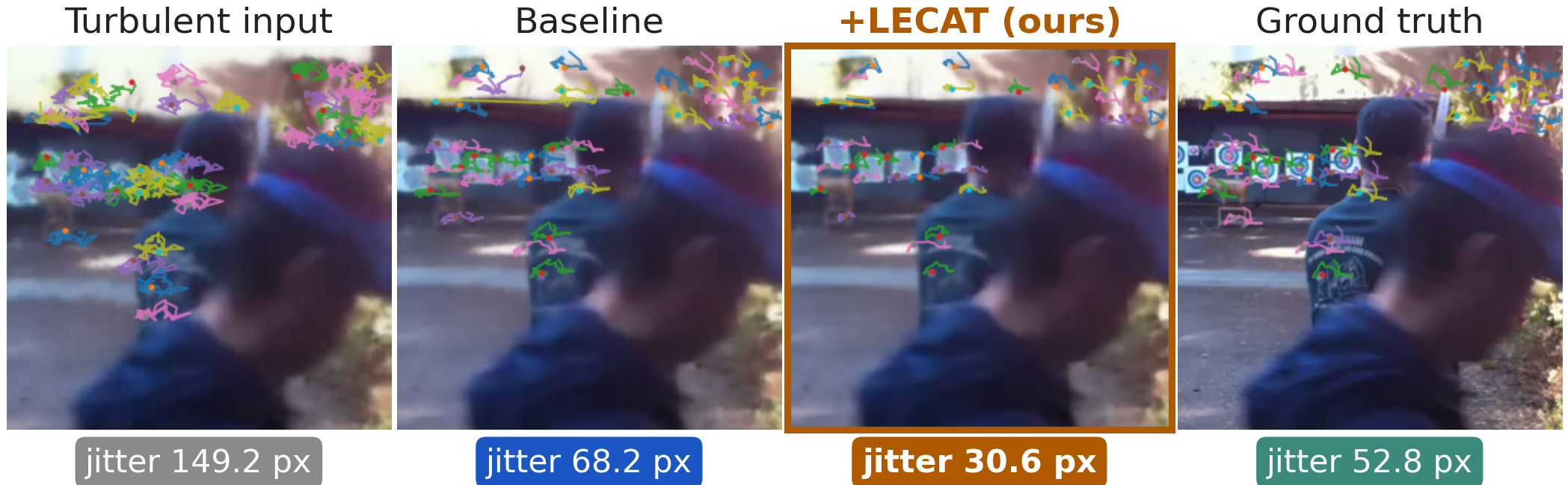}
\caption{\textbf{KLT trajectories, strong-turbulence ATSyn test sequence (MambaTM backbone).} Input $149$~px $\to$ baseline $68$~px $\to$ \lecat{} $31$~px, against $53$~px for GT. The \lecat{} jitter score undershoots GT on this clip (mild over-stabilization), while per-trail deviation from the GT tracks still improves ($+0.56$~px).}
\label{fig:klt_medium}
\end{figure}

\begin{figure}[t]
\centering
\includegraphics[width=0.98\textwidth]{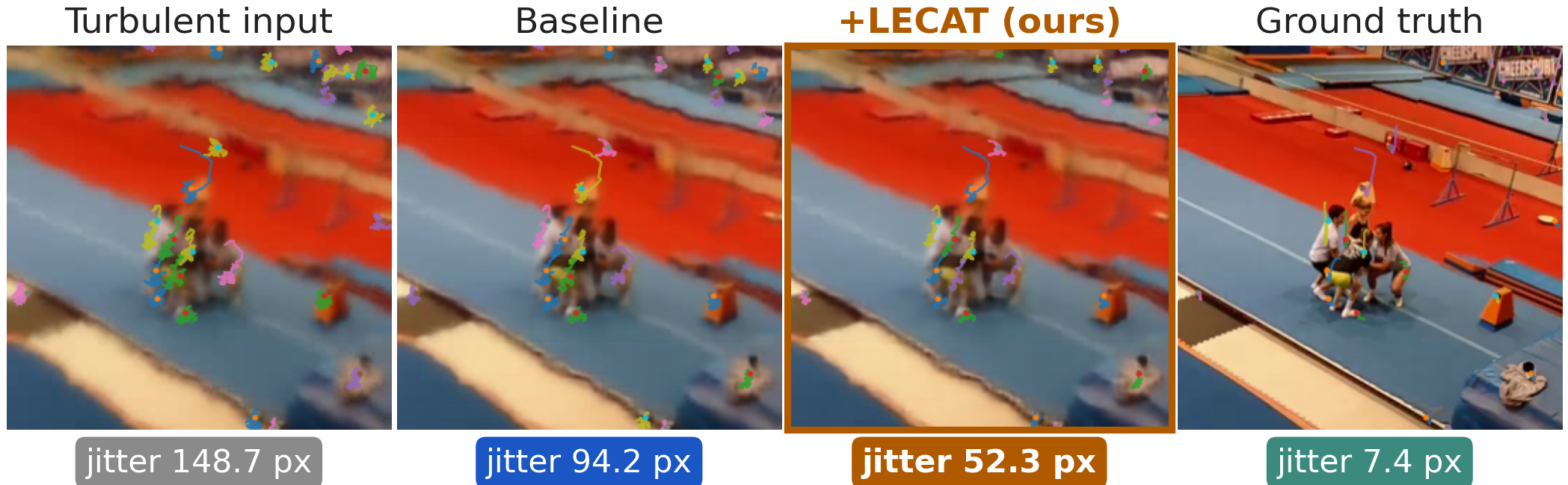}
\caption{\textbf{VRT-T temporal qualitative (strong-turbulence ATSyn test sequence).} GT-seeded KLT feature trajectories, input ($149$~px jitter score) $\to$ twin VRT-T baseline ($94$~px) $\to$ \lecat{} ($52$~px), against $7$~px for ground truth.}
\label{fig:vrt_temporal_qual}
\end{figure}

\begin{figure}[t]
\centering
\includegraphics[width=0.62\textwidth]{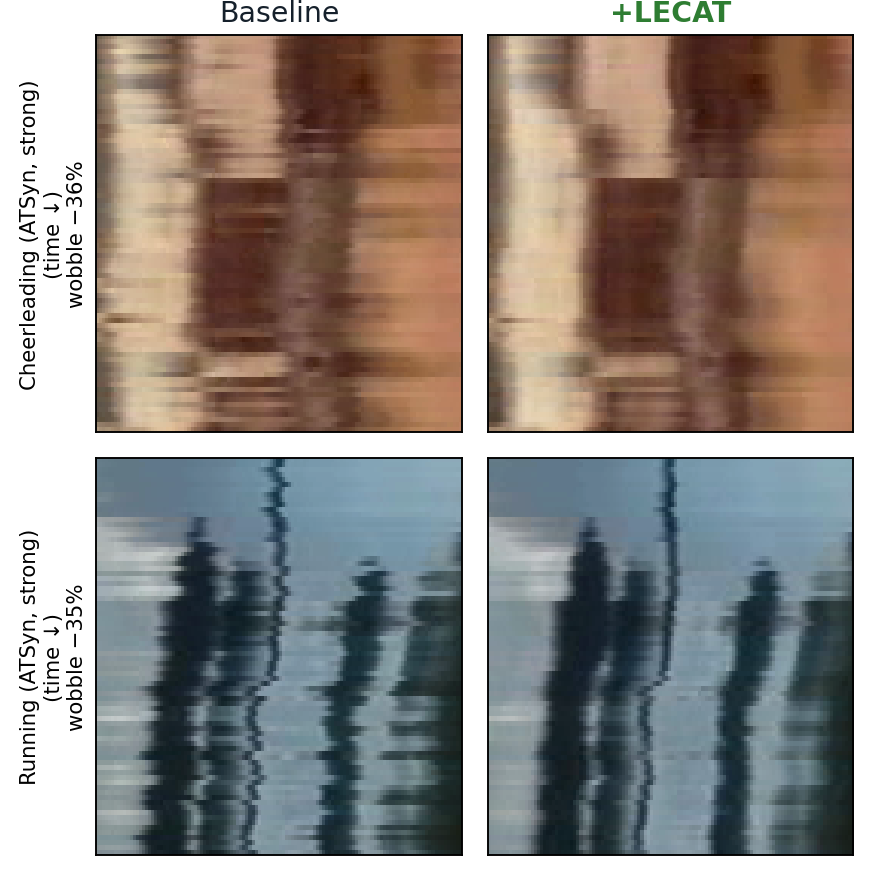}
\caption{\textbf{VRT-T Y-t slices through a vertical edge (ATSyn test, zoomed).} Rows${=}$time. The twin baseline's vertical-edge bands wave under turbulence, and the \lecat{} output straightens them (per-edge temporal wobble reduced by $35$--$36\%$), consistent with the $100\%$ per-video flow-TV win rate in Table~\ref{tab:temporal}.}
\label{fig:vrt_temporal_xt}
\end{figure}

\begin{figure}[t]
\centering
\includegraphics[width=0.62\textwidth]{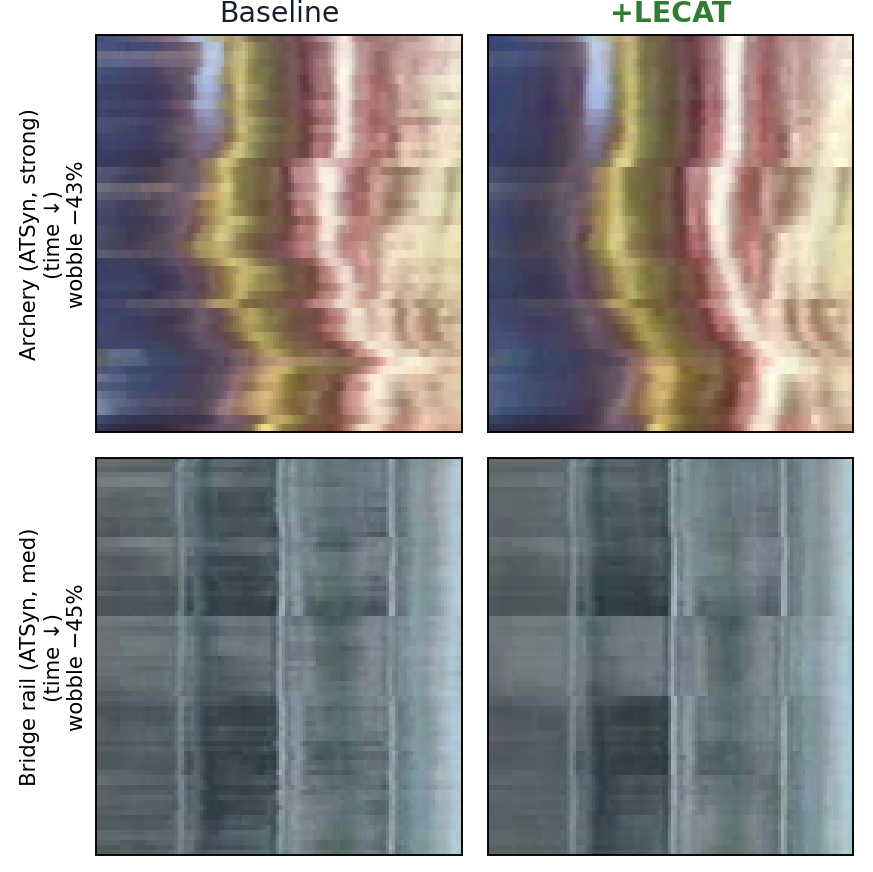}
\caption{\textbf{Y-t slices through a vertical edge (ATSyn test, MambaTM \geo{} backbone, zoomed).} Each panel traces one image row over time (rows${=}$time, downward). A static vertical edge is a band that turbulence makes \emph{wavy} and a temporally stable result keeps \emph{straight}. On both clips the twin baseline shows pronounced S-curve waviness that the \lecat{} output straightens (per-edge temporal wobble reduced by $43$--$45\%$). Best viewed zoomed.}
\label{fig:temporal_xt}
\end{figure}

This section provides qualitative temporal examples for Table~\ref{tab:temporal}, namely trajectory-fidelity panels, zoomed crops over time, and Y-t slices. These examples are illustrative. The quantitative temporal claim in the main paper rests on ground-truth-seeded Kanade--Lucas--Tomasi (KLT) and flow-based metrics on held-out ATSyn clips. Figures~\ref{fig:trajdev}--\ref{fig:temporal_xt} show trajectory fidelity, zoomed crops, strong-regime and VRT-T trajectories, and Y-t slices.

\noindent\textbf{Detail restoration over time (MambaTM \geo{}).} Figure~\ref{fig:zoom_strip} traces a fixed zoomed crop across an 80-frame weak-turbulence clip. The jointly trained \lecat{} output retains foliage texture that the separately trained twin leaves blurred. This holds across time, and the output is visibly closer to ground truth (GT), the spatial counterpart of the LPIPS gains in Table~\ref{tab:primary_gains}.

\noindent\textbf{Trajectories under strong turbulence (MambaTM \geo{}).} Figure~\ref{fig:klt_medium} complements the medium-regime panel in the main paper with a strong-turbulence sequence, where jitter falls from the input ($149$~px) through the twin baseline ($68$~px) to the \lecat{} output ($31$~px). On this clip the \lecat{} jitter score falls \emph{below} the GT value ($53$~px), an instance of the mild over-stabilization discussed in the main text, yet the per-trail deviation from the GT trajectories still decreases ($+0.56$~px gain). The trails are therefore closer to the true tracks even where their smoothness overshoots.

\noindent\textbf{Trajectory fidelity to GT (MambaTM \geo{}).} Figure~\ref{fig:trajdev} visualizes the paper's primary temporal-fidelity metric on the sequence with the largest gain. With identical GT-seeded points, the \lecat{} output's trajectories deviate less from the ground-truth tracks ($7.37$~px) than the twin's ($8.56$~px) while also being visibly smoother. The smoother trajectories are therefore also closer to GT.

\noindent\textbf{VRT-T.} The temporal gains of Table~\ref{tab:temporal} are visible for the transformer backbone as well. Figure~\ref{fig:vrt_temporal_qual} shows GT-seeded KLT trajectories on a strong-turbulence test sequence, where trail jitter falls from $149$~px (turbulent input) to $94$~px (twin VRT-T baseline) to $52$~px with \lecat{}, moving toward the ground-truth value of $7$~px. Figure~\ref{fig:vrt_temporal_xt} shows the corresponding Y-t slices, where edge bands straighten relative to the baseline, consistent with the $100\%$ per-video flow-TV win rate. However, the fidelity rows of Table~\ref{tab:temporal} record that this generic (no-warp) corrector partially over-smooths slice statistics relative to GT.

\section{Measured compute and parameter overhead}
\label{sec:supp_compute}
This section reports the measured per-step overhead and parameter increase introduced by the correction pathway. The main MambaTM-\geo{} corrector adds about 0.21M parameters, while the measured wall-clock overhead is backbone- and pipeline-dependent. We report the SimpleUNet3D ATSyn timing anomaly as measured rather than treating it as intrinsic algorithmic cost. Table~\ref{tab:compute_overhead} reports step-time overhead and Table~\ref{tab:param_overhead} parameter overhead by variant.

\begin{table}[ht]
\centering
\setlength{\tabcolsep}{5pt}
\renewcommand{\arraystretch}{1.2}
\small
\caption{\textbf{Measured training-step overhead of the correction pathway.} Tail-median seconds per 100 iterations from the twin runs' training logs, on identical hardware per pair. The overhead is $9$--$17\%$ for the MambaTM and VRT-T backbones. The SimpleUNet3D ATSyn run is an outlier ($+73\%$) relative to its own TSRWGAN run ($+9\%$), and we report it as measured. Its cause was not identified, and the same corrector on the same SimpleUNet3D backbone adds $+9\%$ on TSRWGAN with a \emph{parameter} overhead of $+5.2\%$ (Table~\ref{tab:param_overhead}). Wall-clock totals are omitted because the twin runs trained to different final iteration counts.}
\label{tab:compute_overhead}
\begin{tabular}{ll rrr}
\toprule
Dataset & Backbone & Base s/100\,it & +Corr s/100\,it & Overhead \\
\midrule
ATSyn  & MambaTM & 41.40 & 47.61 & $+15.0\%$ \\
TSRWGAN & MambaTM & 35.47 & 38.82 & $+9.4\%$ \\
ATSyn  & VRT-T   & 15.64 & 18.29 & $+16.9\%$ \\
TSRWGAN & VRT-T   & 27.64 & 31.39 & $+13.6\%$ \\
ATSyn  & SimpleUNet3D & 14.07 & 24.35 & $+73.1\%$ \\
TSRWGAN & SimpleUNet3D & 18.78 & 20.51 & $+9.2\%$ \\
\bottomrule
\end{tabular}
\end{table}

\begin{table}[ht]
\centering
\setlength{\tabcolsep}{5pt}
\renewcommand{\arraystretch}{1.2}
\small
\caption{\textbf{Parameter overhead of the correction pathway, by backbone and corrector configuration} (counted from the trained checkpoints). Parameter count is determined by architecture, not by dataset, and per-backbone configurations are in S7. The main \geo{} corrector adds $0.213$\,M parameters, $+2.95\%$ of its MambaTM backbone, and overhead is below $7\%$ for every backbone--variant combination.}
\label{tab:param_overhead}
\begin{tabular}{ll rrrr}
\toprule
Backbone & Corrector variant & Base (M) & +Corr (M) & Extra (M) & Overhead \\
\midrule
MambaTM & \geo{} (warp+canon, no LPD) & 7.239 & 7.453 & 0.213 & $+2.95\%$ \\
MambaTM & \generic{} (no warp, FiLM) & 7.239 & 7.315 & 0.076 & $+1.05\%$ \\
VRT-T   & generic, strength FiLM (d96) & 1.907 & 2.035 & 0.128 & $+6.69\%$ \\
SimpleUNet3D & geometry-aware (warp+canon, FiLM, d96, $r{=}3$) & 6.985 & 7.349 & 0.363 & $+5.20\%$ \\
\bottomrule
\end{tabular}
\end{table}

\section{Selection and reporting notes}
\label{sec:supp_selection_notes}
This section collects the reporting conventions used throughout the tables, namely paired twin-run comparison, validation-only checkpoint selection, TSRWGAN Overall-only reporting, and BVI-CLEAR as transfer evidence only. The formal checkpoint-selection rule is given in Supplementary Sec.~\ref{sec:supp_checkpoint_selection}. These conventions govern Tables~\ref{tab:atsyn_wms_backbones}--\ref{tab:tmtbox_trajectory}.

Baseline and corrector models are trained as twin runs from scratch with identical seed and data ordering and, except for the ATSyn MambaTM learning-rate horizon (Supplementary Sec.~\ref{sec:supp_repro_twin}), the same schedule. The corrector run is optimized end-to-end. Checkpoint selection is performed only on the validation split using a fixed, matched-iteration rule with an artifact filter against baseline-collapse iterations. Sensitivity checkpoints characterize operating regimes and are not the main-model claim. TSRWGAN is reported Overall-only because its categories do not map to ATSyn strength regimes. BVI-CLEAR uses ATSyn-selected checkpoints with no fine-tuning and is reported as transfer evidence only.

\section{Real no-GT transfer and no-reference temporal statistics}
\label{sec:supp_real_nogt}
\begin{figure}[t]
\centering
\includegraphics[width=\textwidth]{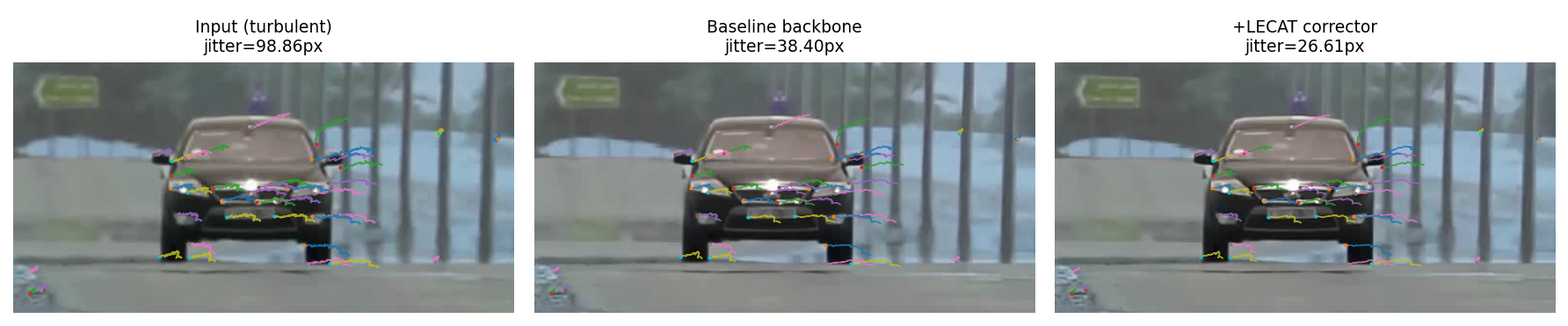}
\caption{\textbf{Real moving-car capture (BVI-CLEAR, $\sim$160 frames, no GT, MambaTM \geo{} backbone).}
KLT feature trajectories with \emph{identical} seed points tracked through each stream. Trajectory jitter falls from the turbulent input ($98.9$~px) through the twin baseline
($38.4$~px) to the \lecat{} output ($26.6$~px), a $31\%$ reduction over the baseline.
Per-clip no-reference metrics are in Table~\ref{tab:real_bvi_temporal}, and the full real population is in
Table~\ref{tab:real_temporal}. This single-sequence transfer example has no ground truth and
is illustrative, not a population claim.}
\label{fig:real_bvi}
\end{figure}

\begin{figure}[t]
\centering
\includegraphics[width=0.86\textwidth]{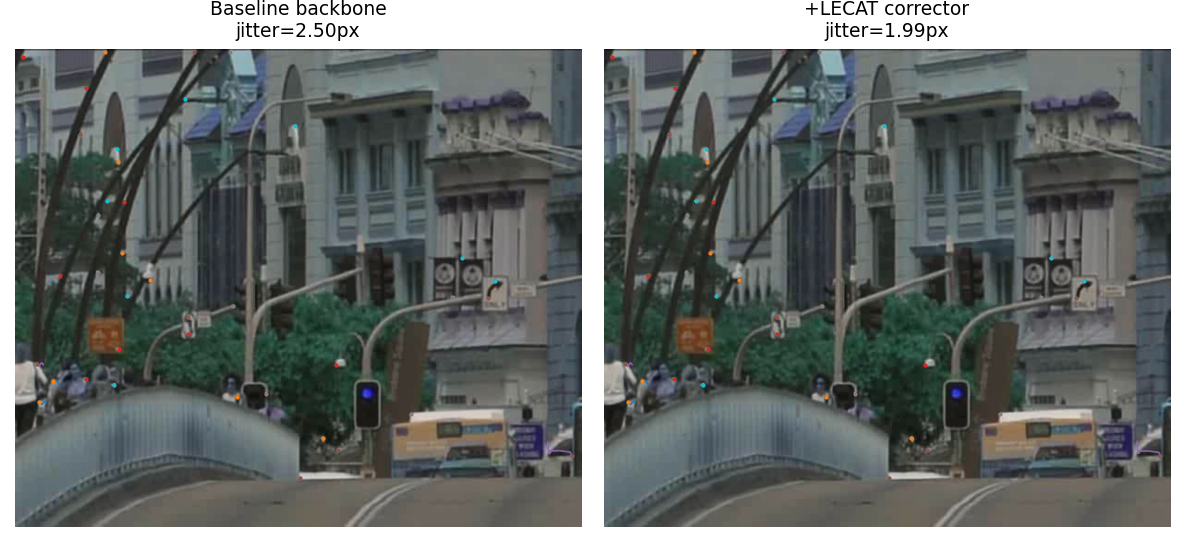}\\[2pt]
\includegraphics[width=0.40\textwidth]{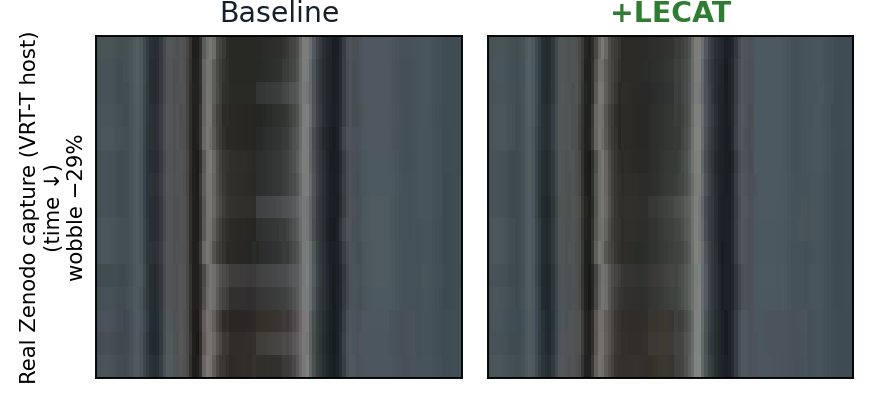}
\caption{\textbf{Real, no-GT transfer (TSRWGAN real capture, VRT-T backbone).} The same correctors, applied to \emph{real} clips with no fine-tuning and no ground truth. \emph{Top:} KLT feature trajectories through the twin baseline vs.\ the \lecat{} output, where per-clip trajectory jitter drops $2.50{\to}1.99$~px. \emph{Bottom:} a zoomed Y-t slice through a vertical edge, where the baseline's edge band wobbles over time and the \lecat{} output is straighter ($-29\%$ per-edge wobble). On this clip the \lecat{} output has $23\%$ lower flow temporal-TV and $9\%$ lower static flicker, and over the full real population (Supplementary Sec.~\ref{sec:supp_real_nogt}, Table~\ref{tab:real_temporal}) the VRT-T flow-TV and flicker reductions are significant. There is no GT, so this is transfer evidence, not a fidelity claim.}
\label{fig:real_vrt}
\end{figure}

This section applies trained correctors to real captured clips with no fine-tuning and no ground truth. Because PSNR, SSIM, and LPIPS are not meaningful without ground truth, we report only no-reference temporal statistics and qualitative examples. We treat these results as transfer observations and do not use them for primary validation. The clips are a TSRWGAN real subset of short clips and a long BVI-CLEAR moving-car sequence. Table~\ref{tab:real_bvi_temporal} and Table~\ref{tab:real_temporal} give the no-reference statistics, and Figures~\ref{fig:real_bvi} and~\ref{fig:real_vrt} show the qualitative panels.

\noindent\textbf{Real BVI-CLEAR moving car.} Our most complete real clip is a
$\sim$160-frame BVI-CLEAR moving-car capture run through the MambaTM \geo{} backbone. Every
no-reference temporal statistic is lower for the \lecat{} output than for its twin (Table~\ref{tab:real_bvi_temporal}), with
the largest drops in trajectory jitter ($-32\%$), flow temporal-TV ($-33\%$),
and static flicker ($-38\%$). Figure~\ref{fig:real_bvi} shows the KLT trajectories.

\begin{table}[ht]\centering\footnotesize\setlength{\tabcolsep}{5pt}
\caption{\textbf{Real BVI-CLEAR moving car: per-clip no-reference temporal metrics (single $\sim$160-frame sequence, no GT, MambaTM \geo{} backbone).} Baseline backbone vs.\ \lecat{} output, where lower is more stable and reduction $=$ relative drop. Every no-reference temporal statistic is lower, with the largest drops in trajectory jitter ($-32\%$), flow temporal variation ($-33\%$), and static flicker ($-38\%$). With $N{=}1$ clip, this is a single-sequence transfer observation, not a population claim (cf.\ Table~\ref{tab:real_temporal}). KLT trails here are seeded from the reference frame, whereas the panel in Fig.~\ref{fig:real_bvi} uses input-frame seeds, so absolute px differ by $\sim$1 while the $\sim$$32\%$ reduction agrees.}
\label{tab:real_bvi_temporal}
\resizebox{\ifdim\width>\linewidth \linewidth\else\width\fi}{!}{%
\begin{tabular}{l r@{$\,\to\,$}l r}
\toprule
No-reference temporal metric & \multicolumn{2}{c}{Baseline\,$\to$\,+\textsc{Lecat}} & reduction \\
\midrule
KLT jitter, path-excess (px)   & 39.43 & 26.82 & \g{$-32.0\%$} \\
KLT jitter, high-freq (px)     & 0.319 & 0.255 & \g{$-20.2\%$} \\
Flow temporal-TV               & 0.1748 & 0.1180 & \g{$-32.5\%$} \\
Static flicker                 & 0.00344 & 0.00214 & \g{$-37.9\%$} \\
$E_{\mathrm{warp}}$ (flow)     & 0.000363 & 0.000298 & \g{$-17.7\%$} \\
x-t slice TV                   & 0.01471 & 0.01385 & \g{$-5.9\%$} \\
y-t slice TV                   & 0.01953 & 0.01941 & \ns{$-0.6\%$} \\
KLT drift, endpoint (px)       & 24.40 & 24.03 & \ns{$-1.5\%$} \\
\bottomrule\end{tabular}}
\end{table}

\begin{figure}[t]
\centering
\includegraphics[width=0.9\textwidth]{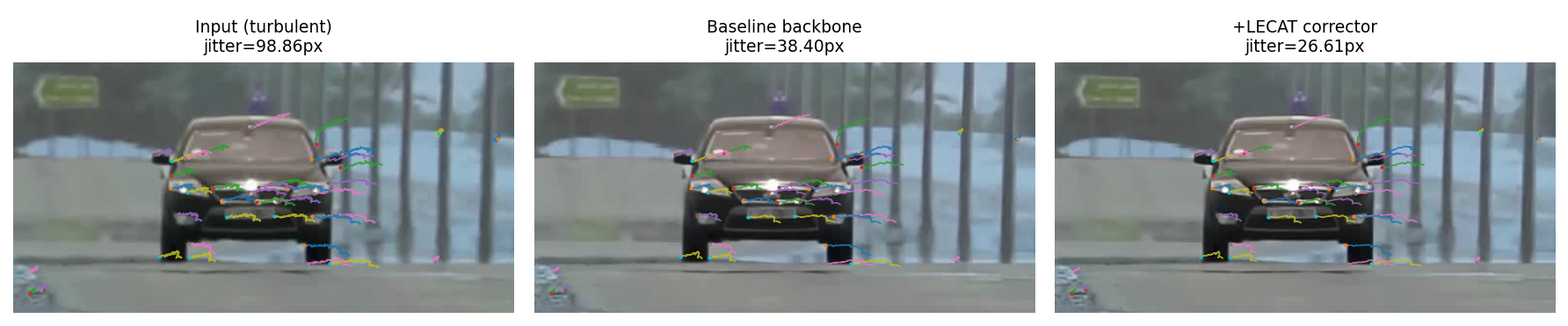}
\caption{\textbf{Real turbulence, no ground truth.} KLT tracks from identical seed points on a real BVI-CLEAR capture (MambaTM backbone, no fine-tuning), with jitter $98.9$ (input) $\to$ $38.4$ (twin) $\to$ $26.6$\,px (\lecat{}).}
\label{fig:real_bvi_main}
\end{figure}

The real TSRWGAN VRT-T qualitative panel is Fig.~\ref{fig:real_vrt}, and the
population statistics across all real clips are in Table~\ref{tab:real_temporal} below.

\begin{table}[ht]\centering\footnotesize\setlength{\tabcolsep}{5pt}
\caption{\textbf{Real-data temporal stability (TSRWGAN real clips, no ground truth, supplementary transfer observation).} Paired no-reference metrics across $\sim$110 real clips per backbone. Each cell is \%-reduction / per-clip win-rate (positive = lower for the \lecat{} output), \textcolor{gainpos}{green}/\textcolor{gainneg}{red} mark a 95\% bootstrap CI that excludes zero in the positive/negative direction, and gray marks n.s. The VRT-T and SimpleUNet3D correctors significantly reduce flow temporal-TV and static flicker on the large majority of real clips, and their KLT-jitter point estimates are also lower (wins 63--79\%), though their CIs include zero. Without ground truth these metrics cannot fully separate stabilization from over-smoothing, so we report them as qualitative transfer evidence. The quantitative temporal validation remains the GT-referenced ATSyn analysis. The geometry-aware MambaTM model is not included in this table. On these real clips its no-reference jitter and flow-TV are higher than its twin's, as discussed in the text.}
\label{tab:real_temporal}
\resizebox{\ifdim\width>\linewidth \linewidth\else\width\fi}{!}{%
\begin{tabular}{l cc}
\toprule
Temporal metric (\%red / win\%) & VRT-T & SimpleUNet3D \\
 & $N{=}109$ & $N{=}112$ \\
\midrule
KLT jitter (path)   & \ns{+0.7\%/68\%} & \ns{+1.2\%/63\%} \\
KLT jitter (HF)     & \ns{+1.6\%/79\%} & \ns{-0.1\%/46\%} \\
flow temporal-TV    & \g{+3.1\%/80\%}  & \g{+1.9\%/89\%} \\
static flicker      & \g{+1.9\%/73\%}  & \g{+2.0\%/76\%} \\
x-t slice TV        & \g{+1.1\%/72\%}  & \g{+1.1\%/88\%} \\
y-t slice TV        & \ns{+0.3\%/55\%} & \g{+1.3\%/81\%} \\
\bottomrule\end{tabular}}
\end{table}

\noindent\textbf{Reading Table~\ref{tab:real_temporal}.} The result is metric- and
backbone-dependent. The VRT-T and SimpleUNet3D correctors significantly reduce flow temporal-TV,
flicker, and slice-TV on a majority of real clips (Fig.~\ref{fig:real_vrt}), and their KLT-jitter point
estimates are also lower, though not significantly. The geometry-aware MambaTM model is not included in this table.
On these real clips its no-reference flow and trajectory
jitter are higher than its twin's even where perceived sharpness appears better, while on the BVI-CLEAR sequence
(Fig.~\ref{fig:real_bvi}) every statistic is lower. This illustrates the core caveat that \emph{without GT
these no-reference statistics cannot separate stabilization from over-smoothing}, because lower jitter
can simply mean a blurrier output. Our quantitative temporal claim is therefore made only on ATSyn
(Supplementary Sec.~\ref{sec:supp_temporal_qual}), where ground truth shows which temporal statistics move \emph{toward} the
reference. We include the real-data results as qualitative transfer evidence.

\section{Detailed architecture and corrector insertion points}
\label{sec:supp_architecture}
\begin{figure}[t]
\centering
\includegraphics[width=\textwidth]{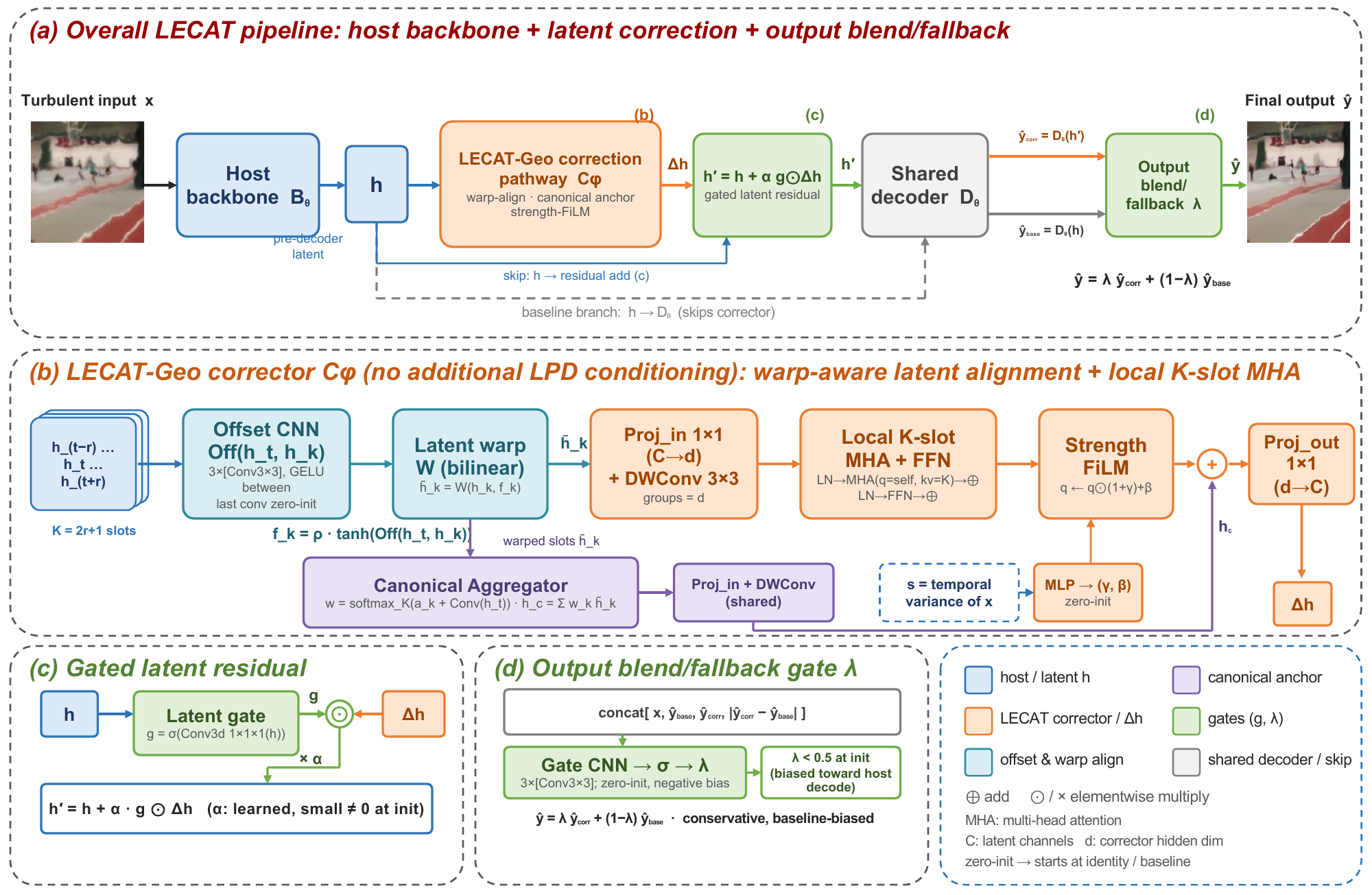}
\caption{\textbf{Detailed \lecat{} architecture.} \textbf{(a)} Overall pipeline. The backbone produces the pre-decoder latent $h$, the corrector $C_\phi$ (orange) emits a residual edit $\Delta h$, both streams share the same backbone decoder, and an output gate $\lambda$ blends the two decodes. \textbf{(b)} The corrector. An offset head (last conv zero-initialized) predicts a bounded flow $f_k{=}\rho\tanh(\mathrm{Off}(h_0,h_k))$, neighboring slots are bilinearly warped toward the reference, local $K$-slot multi-head attention and an FFN refine the reference slot, strength FiLM modulates the refinement features, and the canonical anchor $h_c{=}\sum_k w_k\tilde h_k$ with $w{=}\mathrm{softmax}_k(a_k{+}b_k(\text{self slot}))$ is injected before projecting to $\Delta h$. \textbf{(c)} The gated latent residual $h'{=}h{+}\alpha\,g\odot\Delta h$ with $g{=}\sigma(\mathrm{Conv}(h))$. \textbf{(d)} The convex output blend, whose last conv is zero-initialized with a negative bias ($-0.25$ to $-1.25$ across backbones and $-1.25$ for the main MambaTM runs), so the blend starts biased toward the uncorrected decode ($\lambda{\approx}0.22$--$0.44$ at initialization). The whole model trains end-to-end.}
\label{fig:blocks}
\end{figure}

\begin{figure}[t]
\centering
\includegraphics[width=\columnwidth]{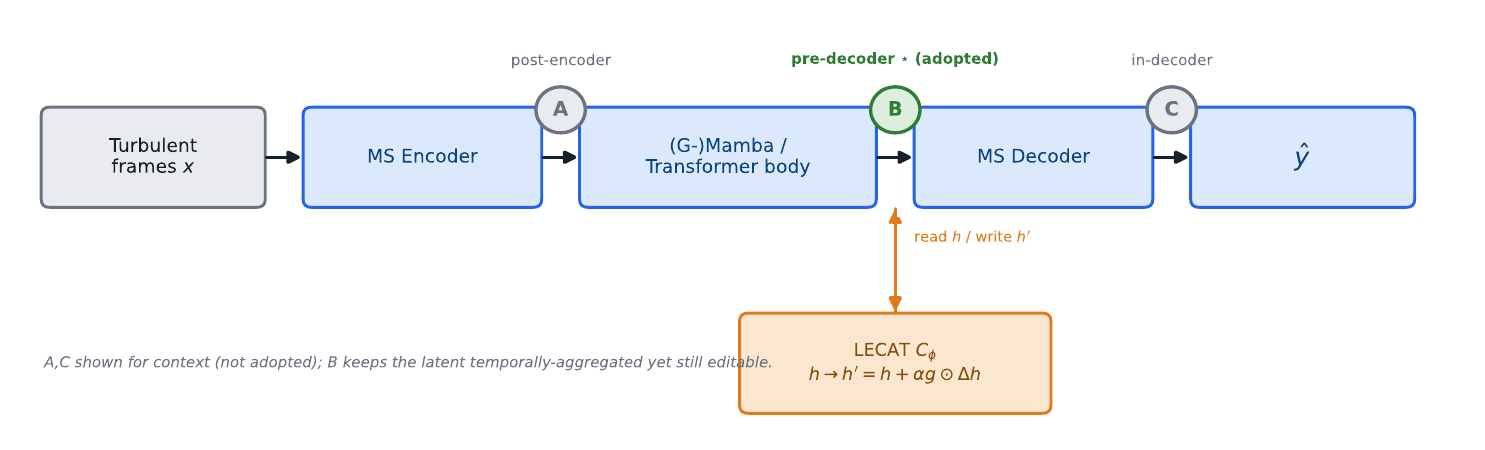}
\caption{\textbf{Corrector insertion points on a TMT/MambaTM-style backbone.} Three candidate latent
sites are \textbf{A} post-encoder, \textbf{B} pre-decoder body output ($\star$, adopted), \textbf{C}
in-decoder. \lecat{} reads $h$ and writes $h'{=}h{+}\alpha g\odot\Delta h$ at the chosen site. We adopt
\textbf{B} for every backbone because its latent is temporally aggregated yet still editable. A and C
are drawn for context and are not used.}
\label{fig:insertion}
\end{figure}

\begin{figure}[t]
\centering
\includegraphics[width=\columnwidth]{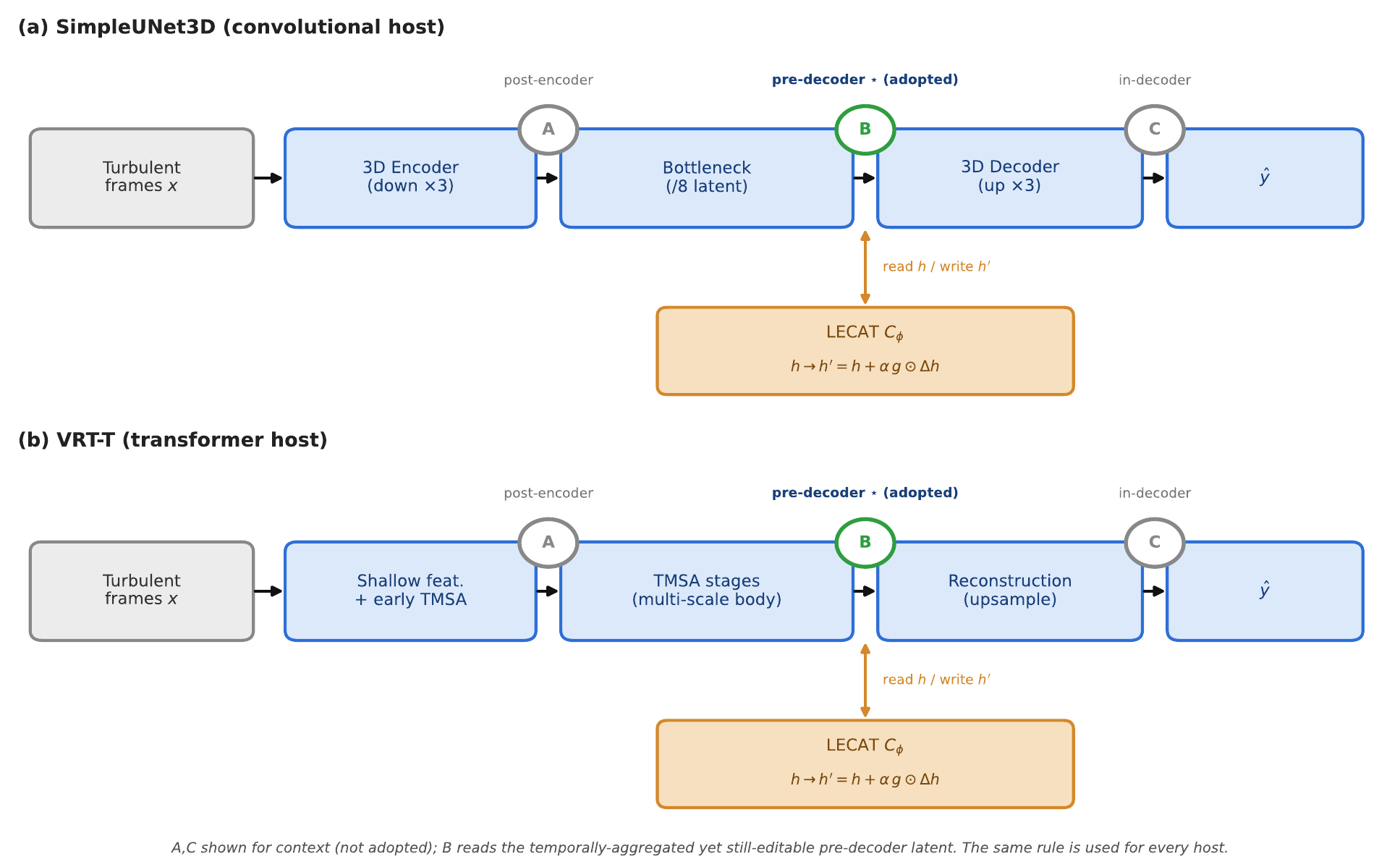}
\caption{\textbf{The same A/B/C insertion rule on the other two backbones.} \emph{(a)} SimpleUNet3D
(convolutional), where the pre-decoder site $\textbf{B}$ is the bottleneck/up-path latent. \emph{(b)} VRT-T
(transformer), where $\textbf{B}$ is the post-body, pre-reconstruction latent ($1/4$ resolution, and the schematic's body block follows the general VRT design, while our reduced VRT-T preset runs its attention body at this single scale). In both
cases the corrector reads $h$ and writes $h'{=}h{+}\alpha g\odot\Delta h$ at $\textbf{B}$, while A (post-encoder)
and C (in-decoder) are shown for context only. Only the thin read/write adapter differs between backbones.}
\label{fig:insertion_hosts}
\end{figure}

This section expands the compact Method description with full block diagrams and insertion-site diagrams. The adopted site is the post-aggregation, pre-decoder latent for every backbone. Early post-encoder and late in-decoder alternatives are shown for context but are not used in the reported experiments. Figure~\ref{fig:blocks} details the correction pathway, and Figures~\ref{fig:insertion} and~\ref{fig:insertion_hosts} show the A/B/C insertion sites.

Figure~\ref{fig:blocks} reproduces the full architecture for standalone reading. Panel (a) is the
overall pipeline, (b) the corrector $C_\phi$ (offset head $\to$ latent warp $\to$ local $K$-slot
attention${}+{}$FFN $\to$ strength FiLM $\to$ canonical-anchor injection $\to\Delta h$), (c) the gated
latent residual, and (d) the convex output blend/fallback gate.

\noindent\textbf{Where the corrector attaches (insertion points A/B/C).} \lecat{} is defined by
\emph{where} in the backbone it reads and writes a latent, not by the backbone itself. Any single tensor that
(i) carries temporally-aggregated content and (ii) is still upstream of the reconstruction head is a
candidate site. For a TMT/MambaTM-style backbone we consider three candidate sites
(Figure~\ref{fig:insertion}) and adopt the same rule for every backbone.
\begin{itemize}
\item \textbf{A (post-encoder, early).} Read $h$ right after the multi-scale encoder, before the
deep temporal body. This is the cheapest site, but its latent has not yet aggregated long-range temporal evidence.
It was not trained or evaluated here.
\item \textbf{B (pre-decoder body output, adopted, $\star$).} Read the post-body, pre-reconstruction
latent $h$ (for VRT-T, the post-norm body output at $1/4$ resolution). The backbone has finished its
spatiotemporal aggregation but the result is still editable. The corrector targets the \emph{residual}
structured error at this site, and the shared decoder maps both $h$ and $h'$ to pixels. This is the site used
for all three backbones.
\item \textbf{C (in-decoder, late).} Read a mid-decoder feature after partial upsampling. The
representation is closer to pixels (higher-dimensional and less temporally compact), so a correction
there would act more like pixel-space editing. It was not trained or evaluated here.
\end{itemize}
The pre-decoder choice (B) keeps the corrector lightweight ($\approx$0.21\,M added parameters) and
backbone-agnostic. Only a thin read/write adapter changes between MambaTM, VRT-T, and SimpleUNet3D, while
the corrector module, gating, and twin-run training protocol are identical (Supplementary Sec.~\ref{sec:supp_backbone_configs}).
Figure~\ref{fig:insertion_hosts} shows the same A/B/C layout instantiated on the convolutional
(SimpleUNet3D) and transformer (VRT-T) backbones, showing the same rule on both
architecture families.

\section{Frozen checkpoint-selection protocol}
\label{sec:supp_checkpoint_selection}
This section gives the complete frozen validation-selection protocol. Test data are never used for checkpoint selection. Each corrector checkpoint is compared only with the matched baseline checkpoint at the same iteration, and an artifact filter removes transient baseline collapses before ranking. The same primary rule is used across datasets. Sensitivity-A uses dataset-native stress subsets, namely Medium/Strong turbulence for datasets with an explicit strength axis, and the source-provided physical-condition category for TSRWGAN. This rule produced every primary and sensitivity checkpoint in Tables~\ref{tab:atsyn_wms_backbones}, \ref{tab:sensA}, and~\ref{tab:sensB_wms}, and the scaling run of Supplementary Sec.~\ref{sec:tmt_scaling}. The baseline twin is the backbone trained with the correction pathway disabled (\texttt{use\_corrector} off, zero added parameters), and reported gains compare the two runs' checkpoints at the same iteration.

All checkpoints are chosen on the \emph{validation} split only.
Gains are converted to positive-is-better form, $\text{PSNR}_{\Delta}{=}\text{corr}{-}\text{base}$,
$\text{SSIM}_{\Delta}{=}\text{corr}{-}\text{base}$, and $\text{LPIPS}_{\Delta}{=}\text{base}{-}\text{corr}$.
Two integrity rules are enforced first. (1) Under the \textbf{matched-iteration} rule, a corrector checkpoint is only
ever compared against the baseline checkpoint at the \emph{same} training iteration. (2) Under the
\textbf{artifact filter}, iterations where the baseline PSNR collapses unusually far below its local
trend (more than $0.15$\,dB under the rolling median) are discarded, so a transient baseline dip cannot
produce an apparent corrector gain. From the surviving iterations we select exactly three
checkpoints per model.
\begin{itemize}
\item \textbf{Primary (balanced).} Rank the surviving checkpoints by descending overall PSNR, SSIM, and LPIPS gain separately and take the Borda minimum (smallest rank-sum), subject to all three overall gains $>0$. For datasets with an explicit Weak/Medium/Strong axis, also require positive PSNR gain in all three regimes. Ties are broken by larger overall PSNR gain. This is the reported main-model checkpoint.
\item \textbf{Sensitivity-A (dataset-specific PSNR stress).} For ATSyn and TMT, select $\arg\max\tfrac12(\Delta\mathrm{PSNR}_{\mathrm{med}}{+}\Delta\mathrm{PSNR}_{\mathrm{str}})$, subject to all-regime PSNR gain $>0$ and all-regime LPIPS gain $\geq-0.001$. For TSRWGAN, apply the corresponding PSNR-stress selection on the predefined dataset-provided physical-condition subset, subject to positive overall PSNR gain and overall LPIPS gain $\geq-0.001$. The TSRWGAN category is not interpreted as Weak, Medium, or Strong turbulence. This is a stress operating point, not a ``best balanced'' claim.
\item \textbf{Sensitivity-B (high-baseline).} Within the top decile of baseline overall PSNR
($\tau_{90}$), $\arg\max$ overall PSNR gain with gain $>0$. Tests whether the corrector still helps when
the baseline is already strong.
\end{itemize}
\noindent\textbf{Dataset-specific Sensitivity-A.} ATSyn and TMT provide explicit Weak/Medium/Strong turbulence-strength labels, and for these datasets Sensitivity-A uses the Medium/Strong PSNR-stress criterion above. TSRWGAN does not provide a comparable ordinal strength axis. Its Sensitivity-A evaluation instead uses the physical-condition category supplied by the dataset as a predefined stress subset. This category is not interpreted as Weak, Medium, or Strong turbulence, and the primary TSRWGAN results remain reported Overall-only. The matched-iteration, artifact-filter, and validation-only requirements are unchanged across datasets.

The rule is otherwise \emph{frozen} across all backbones and datasets and was applied identically to the
large-data scaling run (Supplementary Sec.~\ref{sec:tmt_scaling}). Reporting the sensitivity rows alongside the primary checkpoint shows
how the gains depend on the operating point.

\begin{figure}[p]
\centering
\includegraphics[width=0.8\textwidth]{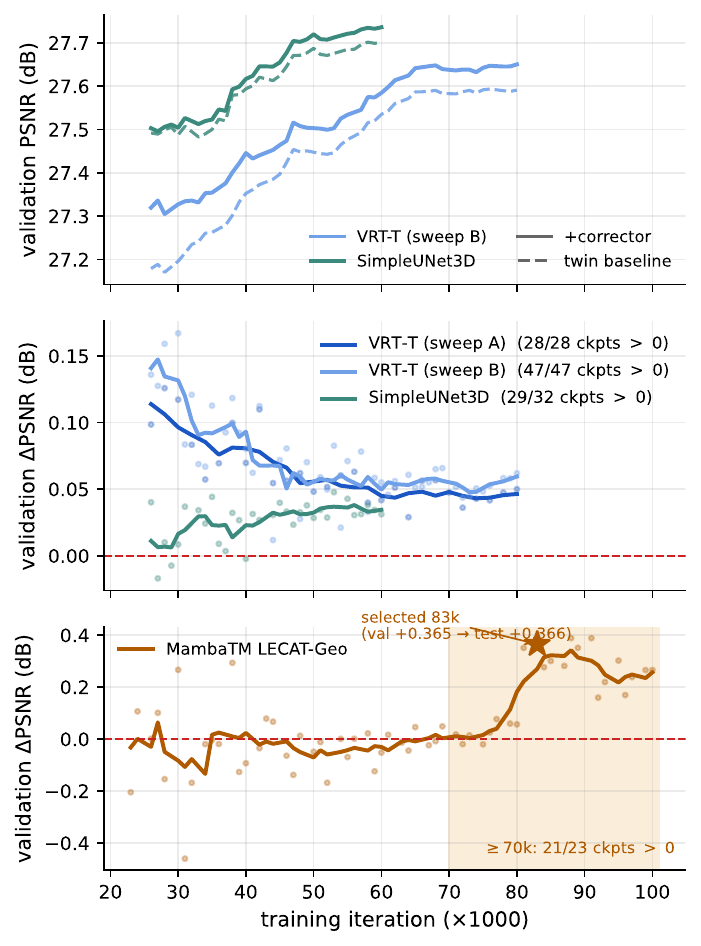}
\caption{\textbf{Validation sweeps behind the selection rule (ATSyn).} \emph{Top:} absolute validation PSNR of the corrector run (solid) vs.\ its twin baseline (dashed). \emph{Middle:} paired $\Delta$PSNR per checkpoint (faint markers) with 5-checkpoint rolling means, positive at 75/75 VRT-T and 29/32 SimpleUNet3D checkpoints. \emph{Bottom:} the MambaTM advantage consolidates late (21/23 checkpoints beyond 70k positive), and $\star$ marks the validation-selected primary, which carries to test unchanged ($+0.365\to+0.366$\,dB).}
\label{fig:val_sweeps_supp}
\end{figure}

\subsection{Validation--test ground-truth overlap and fixed-checkpoint sensitivity}\label{sec:supp_overlap}
Four ATSyn validation videos share ground-truth content with four test videos, although their distorted inputs differ. Because validation was used to select checkpoints, Table~\ref{tab:supp_overlap} recomputes the paired gains of the \emph{same} checkpoints without these test videos. The gains change by at most $0.005$\,dB.
\begin{table}[h]
\centering\small
\caption{Fixed-checkpoint sensitivity to the four validation--test ground-truth overlaps (ATSyn, PSNR gain in dB, LECAT $-$ twin, 95\% paired bootstrap CI, 10{,}000 resamples). VRT-T's $90$-video test set contains three of the four overlapping videos.}
\label{tab:supp_overlap}
\begin{tabular}{lcccc}
\toprule
Backbone (checkpoint) & $N$ & $\Delta$PSNR (all) & $N$ & $\Delta$PSNR (overlaps removed) \\
\midrule
MambaTM-\geo{} (83k) & 100 & $+0.366$ [$+0.312$, $+0.423$] & 96 & $+0.361$ [$+0.308$, $+0.415$] \\
VRT-T (30k) & 90 & $+0.202$ [$+0.165$, $+0.241$] & 87 & $+0.204$ [$+0.166$, $+0.243$] \\
SimpleUNet3D (26k) & 100 & $+0.030$ [$+0.020$, $+0.041$] & 96 & $+0.028$ [$+0.018$, $+0.039$] \\
\bottomrule
\end{tabular}
\end{table}

\section{Data-scaling check on TMTbox-1200 ($3\times$ training data)}
\label{sec:tmt_scaling}
This section reports one TMTbox-1200 MambaTM twin pair at three validation-selected matched iterations, with test support of 300, 210, and 210 videos. The held-out PSNR differences are smaller than the main small-data result but positive at these checkpoints, while at the last checkpoint the SSIM difference is not detected and the LPIPS gain is slightly negative. Positive gains at the selected checkpoints do not guarantee no harm and do not establish an equivalence margin, a monotonic trend with data scale, or equal total compute. They also do not support a strong-gain claim. Table~\ref{tab:tmtbox_trajectory} reports the validation-selected checkpoints and test results.

We trained the \geo{} corrector and its twin MambaTM baseline on TMTbox-1200 (a larger subset of the
TMT dataset~\citep{tmt}, $\sim$$1/3$ of the full data, three times the main training set) and evaluated,
under the \emph{same} frozen protocol, on a standalone held-out test (Table~\ref{tab:tmtbox_trajectory}).

\noindent At matched iteration the \lecat{} run retains a \emph{small}
PSNR margin on held-out test at the validation-selected checkpoints ($+0.02$ to $+0.11$\,dB at
27k/67k/108k, 95\% CIs exclude zero, win $64$--$73\%$), while at 108k the SSIM difference is not detected and the LPIPS gain is within $\pm0.0004$
(a $0.2\%$ relative change). The
margin is roughly $4{\times}$ smaller than the main small-data gain ($+0.366$\,dB, $1.3\%$ relative vs.\
$\sim$$0.3\%$ here), and across the full validation sweep the per-checkpoint advantage is small and
consolidates only late in training. We therefore do not claim a strong gain at this scale. The larger paired gains in this paper come from
the smaller-data settings, and this check does not establish how the gain varies with data scale in general.

\begin{table*}[t]\centering\small\setlength{\tabcolsep}{5pt}\renewcommand{\arraystretch}{1.2}
\caption{\textbf{TMTbox-1200 ($3\times$ data), matched-iteration held-out gains at the validation-selected checkpoints (overall).} Baseline PSNR rises as the backbone saturates ($26.66\to27.00$). At matched iteration the corrector retains a \emph{small} PSNR margin ($+0.082/+0.111/+0.018$\,dB, 95\% CIs exclude zero, win $64$--$73\%$) while at $108$k the SSIM difference is not detected and LPIPS is within $\pm0.0004$, a $0.2\%$ relative change. Per-video win rate shown after each gain. Reported conservatively, the margin is $\sim$$4\times$ smaller than the main small-data gain ($+0.366$\,dB) and consolidates only late in the validation sweep. The result is a small PSNR margin at the selected matched-iteration checkpoints, and these rows do not establish no-harm across training seeds or checkpoints.}
\label{tab:tmtbox_trajectory}
\begin{tabular}{l c c c c}
\toprule
Iter ($N$) & base PSNR & $\Delta$PSNR (95\% CI) / win & $\Delta$SSIM / win & LPIPS gain / win \\
\midrule
27k ($300$)  & 26.66 & \g{$+0.082$}$^{***}$\,{\footnotesize[.057,.108]} / 64\% & \g{$+.0028$}$^{***}$ / 73\% & \g{$+.0020$}$^{***}$ / 67\% \\
67k ($210$)  & 26.77 & \g{$\mathbf{+0.111}$}$^{***}$\,{\footnotesize[.080,.145]} / 73\% & \g{$+.0015$}$^{***}$ / 60\% & \g{$+.0009$}$^{***}$ / 58\% \\
108k ($210$) & 27.00 & \g{$+0.018$}$^{***}$\,{\footnotesize[.010,.026]} / 70\% & \ns{$+.0001$\,(ns)} / 60\% & \ns{$-.0004$} / 36\% \\
\bottomrule\end{tabular}
\end{table*}

\noindent\emph{On checkpoint selection.} The reported checkpoints are chosen by the \emph{same} frozen
validation rule used for every other model (Supplementary Sec.~\ref{sec:supp_checkpoint_selection}), with no test access. The validation gain of the primary (27k) checkpoint carries to test
unchanged ($+0.083\to+0.082$\,dB). The pair is matched in iteration and selected by the frozen validation rule, but the corrector uses more
training compute. This is one operating-point comparison, not an equal-compute control.

\section{Mechanism analysis and metric definitions}
\label{sec:mechanism}
This section defines the output-association statistics and a separate direct inference-edit diagnostic. The analysis compares outputs of independently trained baseline and correction-equipped checkpoints, $B$ and $Y$, respectively. Their difference can associate with baseline error without identifying the internal edit $Y-U$. Table~\ref{tab:mechanism_compact} summarizes output associations between the two runs on matched sources. Within the \lecat{} model, $U$ denotes the uncorrected decode and $C$ the corrected decode. They enter the final output only through the blend $Y=U+\lambda(C-U)$, and $C$ is not the separately saved final output $Y$.

\subsection{Mechanism-metric definitions}
\label{sec:supp_mechanism_defs}
The fidelity, temporal-stability, and statistical metrics are defined in the main text (Evaluation metrics). Here we define the \emph{mechanism} quantities used in this section. Let $y$ be the ground truth, $B$ the separate backbone-only output, and $Y$ the final \lecat{} output. Then $\delta{=}Y-B$ is the \emph{pairwise output change} and $e{=}y-B$ the GT-residual direction.

\noindent\textbf{Spatial} (Table~\ref{tab:mechanism_compact}). The per-pixel error map is $E_b{=}\mathrm{mean}_c|B{-}y|$ and the pairwise-difference magnitude is $D{=}\mathrm{mean}_c|\delta|$.
\begin{itemize}
\item \emph{Error-targeting} $r{=}$ Pearson$(E_b,D)$ is a spatial magnitude association.
\item \emph{MAE / L2 reduction} $=$ percent drop of the $\ell_1$/$\ell_2$ residual to $y$ from $B$ to $Y$.
\item \emph{Directional cosine} $=\cos(\delta, e)$ gives the pairwise-change direction relative to GT, and \emph{cosine/random-}$\sigma=\cos\cdot\sqrt{d}$ expresses it in units of the random-edit standard deviation $1/\sqrt{d}$ in $d$-dimensional pixel space.
\item \emph{Projection} $\beta=\delta\!\cdot\!e/\|e\|^2$ is the GT-aligned step size.
\item \emph{Squared-magnitude top-$k\times$} $=$ fraction of $\|\delta\|^2$ in the top-$k\%$ error pixels divided by $k\%$, a concentration measure relative to uniform.
\item \emph{Positive-direction energy fraction} $=$ fraction of squared pairwise-output difference at pixels with positive dot product toward GT. It does not test actual squared-error reduction.
\end{itemize}

\noindent\textbf{Temporal.} With $\Delta_t X{=}X_t{-}X_{t-1}$, \emph{temporal targeting} $r_t{=}$ Pearson of the baseline temporal-error map $|\Delta_tB{-}\Delta_t y|$ with the pairwise-difference change map $|\Delta_t\delta|$, and \emph{ctrl} is the same after a random pixel shuffle (expected $\approx 0$). Per-clip mechanism aggregates use a two-sided sign test for significance.

\subsection{Between-run output associations}
We compare separately saved baseline and corrected outputs on $90$ ATSyn clips (weak/medium/strong $30/30/30$, $80$ frames each). These associations do not directly test the internal applied edit. They show spatial correlation $r{=}0.48$ ($[0.47,0.49]$, positive in $90/90$ clips), top-decile squared-difference concentration $4.8\times$, MAE reduction $4.5\%$ ($[3.7,5.4]$, $85/90$), directional cosine $+0.17$ ($89/90$), projection $\beta{=}0.05$ ($89/90$), and positive-direction squared-difference fraction $66\%$. The reported L2 reduction is $+0.6\%$ ($p{=}0.60$). It cannot be explained as restored texture without a separate test. The isotropic random-vector comparison does not preserve image edges or spatial dependence and is not a mechanism-specific null.

\paragraph{Temporal association.}
The reported frame-difference association is $r_t{=}0.50$ ($90/90$ clips), with shuffled correlation $0.00$. The reported dense temporal L2 residual worsens (reduction $-3.7\%$). Spatial shuffling removes correspondence but does not establish a geometric cause or motion fidelity. GT-relative trajectory error and coverage measure a different endpoint. We do not infer that restored high-frequency detail explains the temporal L2 change or that the model stabilizes geometry from these associations alone.

\paragraph{Direct inference-edit diagnostic.}
Write $d=Y-U$, where $U$ is the correction-equipped model's own uncorrected decode. For squared error, the exact pointwise gain is $-2\langle U-y,d\rangle-\|d\|^2$, so positive direction alone omits the edit-size penalty. The total MSE difference telescopes into $[\operatorname{MSE}(B,y)-\operatorname{MSE}(U,y)]+[\operatorname{MSE}(U,y)-\operatorname{MSE}(Y,y)]$. The first term is a between-checkpoint difference, not an identified co-adaptation effect.

On the selected ATSyn MambaTM checkpoint, re-scoring all $100$ test videos with $Y$ forced to $U$ reproduces the original final scores and changes per-video PSNR by at most $1.2\times10^{-7}$\,dB (mean GT-MSE difference about $6\times10^{-12}$). This is a scored-output diagnostic across the recorded test videos, not a pixelwise identity proof or a matched-budget training intervention.

\begin{table}[ht]
\centering
\setlength{\tabcolsep}{5pt}
\renewcommand{\arraystretch}{1.25}
\small
\caption{\textbf{Between-run output statistics over $90$ ATSyn clips (\geo{} @83k).} Each cell is a per-clip mean, and definitions are in Sec.~\ref{sec:supp_mechanism_defs}. These between-run values are not the internal applied edit $Y-U$. Positive directional cosine or top-decile concentration alone does not establish squared-error benefit. Spatial L2 reduction is small. The dense temporal residual and sparse trajectory metrics are different endpoints, with no established common causal explanation.}
\label{tab:mechanism_compact}
\begin{tabular}{l rrrrr r rr}
\toprule
 & \multicolumn{6}{c}{\textbf{spatial}} & \multicolumn{2}{c}{\textbf{temporal}} \\
\cmidrule(lr){2-7}\cmidrule(lr){8-9}
Regime & $r$ & MAE$\downarrow$\% & $\cos$ & $\beta$ & L2$\downarrow$\% & top10$\times$ & $r_{t}$ & ctrl \\
\midrule
Overall ($n{=}90$) & $+0.482$ & $+4.51$ & $+0.169$ & $+0.054$ & $+0.58$ & $4.77$ & $+0.503$ & $0.00$ \\
\midrule
Weak ($n{=}30$)   & $+0.487$ & $+3.96$ & $+0.192$ & $+0.062$ & $+0.67$ & $4.85$ & $+0.507$ & $0.00$ \\
Medium ($n{=}30$) & $+0.488$ & $+4.88$ & $+0.175$ & $+0.059$ & $+0.91$ & $4.84$ & $+0.502$ & $0.00$ \\
Strong ($n{=}30$) & $+0.471$ & $+4.69$ & $+0.140$ & $+0.042$ & $+0.16$ & $4.64$ & $+0.500$ & $0.00$ \\
\bottomrule
\end{tabular}
\end{table}

\subsection{Learned edit scale and applied edit}
\label{sec:supp_alpha}
The latent update is $h'=h+\alpha\,g\odot\Delta h$ with a learned scalar $\alpha$. Table~\ref{tab:alpha_traj} reports $\alpha$ read from the saved checkpoints throughout training. In all three MambaTM-\geo{} runs, $\alpha$ decays from its initial $0.15$ to $|\alpha|\lesssim4\times10^{-4}$ within $10$--$15$k updates and then fluctuates around zero at the scale of single optimizer steps. In VRT-T and SimpleUNet3D it grows overall, from $0.20$ to $0.25$ and from $0.25$ to $0.29$, respectively. Consistently, re-running the ATSyn MambaTM-\geo{} checkpoint on all $100$ test videos with the output blend forced to the uncorrected decode leaves the scored metrics unchanged. The final output $Y$ and the internal uncorrected decode $U$ differ by at most $1.2\times10^{-7}$\,dB per-video PSNR (mean difference in ground-truth MSE $6\times10^{-12}$, mean SSIM difference $4\times10^{-10}$, and mean LPIPS difference $3\times10^{-8}$), with the original per-video scores reproduced on all $100$ videos. The B/Y associations above describe outputs of two independently trained runs, not the internal candidate or the deployed MambaTM edit, and the paired gain is a property of the jointly trained checkpoint at this operating point. For VRT-T and SimpleUNet3D, a nonzero $\alpha$ is necessary but not sufficient for an active deployed edit, and their $Y-U$ magnitude is not measured here.

\begin{table}[h]
\centering\small
\caption{\textbf{Learned latent edit scale $\alpha$ during training} (read from saved checkpoints, with SimpleUNet3D trained for $60$k updates).}
\label{tab:alpha_traj}
\begin{tabular}{@{}lccccccc@{}}
\toprule
Run & 1k & 5k & 10k & 15k & 30k & 60k & 80k\\
\midrule
MambaTM-\geo{} ATSyn & $0.152$ & $0.081$ & $0.028$ & ${-}1{\times}10^{-4}$ & ${-}5{\times}10^{-5}$ & $9{\times}10^{-5}$ & $9{\times}10^{-5}$\\
MambaTM-\geo{} TSRWGAN & $0.151$ & $0.093$ & $0.008$ & $4{\times}10^{-4}$ & $3{\times}10^{-4}$ & $8{\times}10^{-5}$ & ${-}5{\times}10^{-5}$\\
MambaTM-\geo{} TMT & $0.152$ & $0.076$ & $0.001$ & ${-}3{\times}10^{-4}$ & $2{\times}10^{-4}$ & $2{\times}10^{-7}$ & $3{\times}10^{-5}$\\
VRT-T ATSyn & $0.202$ & $0.215$ & $0.234$ & $0.237$ & $0.244$ & $0.247$ & $0.248$\\
SimpleUNet3D ATSyn & $0.251$ & $0.254$ & $0.283$ & $0.282$ & $0.285$ & $0.286$ & --\\
\bottomrule
\end{tabular}
\end{table}

\section{Extended Related Work}
\label{sec:supp_related}
\noindent This section expands the condensed Related Work of the main paper.

\noindent\textbf{Atmospheric turbulence restoration.}
Classical atmospheric-turbulence mitigation pipelines typically combine registration or optical-flow alignment, lucky-region/frame selection, reference generation, and blind deconvolution, often guided by image-formation priors~\citep{rethinkingatm,turbsurvey}. Phase-aware work shows that turbulence is not only blur, since geometric and phase distortions are central to image formation~\citep{complexcnn}, consistent with the tilt-then-blur model~\citep{tiltblur}. Recent state-space turbulence backbones use learned phase-distortion cues~\citep{mambatm}, while dense phase-to-space (P2S) simulators provide paired supervision for learned restoration~\citep{densep2s}. These methods strengthen the main restoration model. \lecat{} targets a different regime, the structured residual left in the backbone's pre-decoder latent after spatiotemporal aggregation and before decoding.

\noindent\textbf{Temporal consistency and neural video representations.}
ConVRT-style neural video representations model turbulent temporal instability through a structured content and deformation decomposition. A regularized temporal deformation field improves frame-to-frame consistency~\citep{convrt}. \lecat{} uses this residual-structure idea in a different setting. Rather than fitting a per-video representation or applying test-time adaptation~\citep{tent,convrt}, \lecat{} inserts a trained feed-forward correction pathway into the backbone's own pre-decoder latent. We therefore treat ConVRT-style methods and test-time adaptation as complementary context rather than matched-budget feed-forward baselines.

\noindent\textbf{Further turbulence-restoration methods.}
Beyond the backbones we adopt, recent turbulence work spans diffusion-based face restoration~\citep{atddpm}, implicit neural representations for unsupervised mitigation~\citep{nert}, deformable 3D convolution and Swin-based designs~\citep{deturb}, and segment-then-restore pipelines for dynamic scenes~\citep{turbsegres}. Learned phase-to-space simulators generate paired training data~\citep{p2s,densep2s}, and turbulence restoration has also been studied with single-frame transformers~\citep{turbnet}. Recent approaches include recurrent models~\citep{rematf}, multi-stage restoration~\citep{pmr}, diffeomorphic registration~\citep{diffeoreg}, and Gaussian splatting~\citep{gsturb}. Event-based methods use a different sensing modality to restore video~\citep{ehetm}. These strengthen or specialize the main restoration model and are complementary to residual correction at the backbone latent.

\noindent\textbf{Video restoration backbones.}
Selective state-space models provide long-range sequence modeling at linear-time complexity and have been specialized to turbulence through LPD cues~\citep{mamba,mambatm}. Transformer restoration models capture long-range temporal dependencies~\citep{tmt,vrt}. Convolutional spatiotemporal networks remain useful data-limited backbones. More broadly, video restoration has established temporal propagation, feature alignment, and recurrent local-window processing as core principles~\citep{edvr,basicvsr,basicvsrpp,rvrt}. \lecat{} does not redesign these backbones. It reuses their aggregated pre-decoder latent as the intervention point and adds a residual-error correction pathway on top.

\noindent\textbf{Adapters, residual correction, and reliability gates.}
Parameter-efficient adapters and residual adapters add small trainable modules for transfer or domain adaptation~\citep{adapters,resadapt}. \lecat{} also uses residual correction but differs in setting and objective. It is trained jointly with the backbone under a matched twin-run protocol, operates on a temporal restoration latent, conditions on degradation strength through FiLM~\citep{film}, and uses an output blend/fallback gate toward the uncorrected decode. A frozen-backbone adapter setting is possible, but outside the main scope of this paper.

\noindent\textbf{Phase and degradation representations.}
Explicit degradation representations such as learned latent phase distortion can guide turbulence restoration~\citep{mambatm}. Our observation concerns only the correction branch. Adding an explicit LPD prior or LPD fusion stream there did not improve the selected ATSyn \geo{} configuration, and the ATSyn variant ranks favor \geo{} at their separately selected checkpoints and capacities. These ranks are not uniform. On TSRWGAN the PSNR and LPIPS rankings reverse, and the internal applied edit of the selected MambaTM checkpoint is near null. A geometry-specific causal advantage therefore remains open.

\section{Architectures, configurations, and protocols for reproduction}
\label{sec:supp_repro}

\noindent This section specifies the architectures, hyperparameters, and protocols of the original nine backbone$\times$dataset twin pairs reported in the paper. The RMFAT native-inference comparison and the exploratory DATUM study have separate recipes summarized in the main Results. The DATUM \lecat{} run was resumed at $10$k updates, so that comparison is reported as exploratory.

\subsection{Corrector module specification}
\label{sec:supp_repro_corrector}
The correction pathway is one shared implementation instantiated per backbone. All convolutions below are 2D over each temporal slot unless stated otherwise, $C$ denotes the backbone latent channel count at the insertion site, and $d{=}96$ is the corrector hidden width used for every backbone.

\begingroup\sloppy
\noindent\textbf{Offset CNN (warp-aware alignment).} Input is the channel-concatenated pair $(h_0,h_k)\in\mathbb{R}^{2C}$, and the head is $\mathrm{Conv}3{\times}3(2C{\to}32)$ $\to$ $\mathrm{GELU}$ $\to$ $\mathrm{Conv}3{\times}3(32{\to}32)$ $\to$ $\mathrm{GELU}$ $\to$ $\mathrm{Conv}3{\times}3(32{\to}2)$, with the final convolution zero-initialized (weights and bias). The displacement is $f_k=\rho\tanh(\cdot)$ with maximum latent offset $\rho{=}2.0$, and neighbors are bilinearly resampled.

\noindent\textbf{Projection and local attention.} Aligned slots pass through $\mathrm{Conv}1{\times}1(C{\to}96)$ and a depthwise $\mathrm{Conv}3{\times}3$ ($\mathrm{groups}{=}96$), then per-pixel local attention over the $K{=}2r{+}1{=}7$ slots ($r{=}3$), using pre-LayerNorm multi-head attention with $4$ heads, query = reference slot, keys/values = all slots, dropout $0$, followed by a pre-LayerNorm FFN $\mathrm{Linear}(96{\to}192)$ $\to$ $\mathrm{GELU}$ $\to$ $\mathrm{Linear}(192{\to}96)$ (ratio $2.0$), both with residual connections.

\noindent\textbf{Strength FiLM.} A scalar per-clip strength statistic (temporal variance of the input video, detached) drives $\mathrm{Linear}(1{\to}32)$ $\to$ $\mathrm{GELU}$ $\to$ $\mathrm{Linear}(32{\to}192)$, chunked into $(\gamma,\beta)\in\mathbb{R}^{96}$ each, and the final layer is zero-initialized, so FiLM starts as identity.

\noindent\textbf{Canonical anchor.} Slot weights are $w=\mathrm{softmax}_k(a_k+b_k(h_0))$ with learnable logits $a\in\mathbb{R}^{K}$ and a content-bias head $\mathrm{Conv}1{\times}1(C{\to}16)$ $\to$ $\mathrm{GELU}$ $\to$ $\mathrm{Conv}1{\times}1(16{\to}K)$ whose final layer is zero-initialized, so aggregation starts as a uniform mean. The anchor is embedded with the shared projection and added to the refined features before $\mathrm{Conv}1{\times}1(96{\to}C)$ produces $\Delta h$.

\noindent\textbf{Gates.} The latent gate is $g=\sigma(\mathrm{Conv3d}\,1{\times}1{\times}1(h))$ ($C{\to}C$). The learned residual scale $\alpha$ is initialized to $0.15$ (MambaTM), $0.20$ (VRT-T), and $0.25$ (SimpleUNet3D). The output blend/fallback gate consumes the 12-channel concatenation $[x,\hat y_{\mathrm{base}},\hat y_{\mathrm{corr}},|\hat y_{\mathrm{corr}}{-}\hat y_{\mathrm{base}}|]$ through $\mathrm{Conv}3{\times}3(12{\to}16)$ $\to$ $\mathrm{GELU}$ $\to$ $\mathrm{Conv}3{\times}3(16{\to}16)$ $\to$ $\mathrm{GELU}$ $\to$ $\mathrm{Conv}3{\times}3(16{\to}1)$ $\to$ $\sigma$, final weights zero-initialized with bias $-1.25$ (MambaTM), $-0.50$ (VRT-T), $-0.25$ (SimpleUNet3D), i.e., $\lambda\approx0.22$/$0.38$/$0.44$ at initialization. Initialization is therefore \emph{conservative and biased toward the uncorrected decode}, not an exact-zero-output initialization. The corrected stream contributes from the first step, and the zero-initialized last layers of the offset, FiLM, and canonical-bias heads make each geometric component start at identity.

\endgroup
\noindent\textbf{Enabled components per backbone.} MambaTM and SimpleUNet3D use the geometry-aware branch (warp alignment $+$ canonical anchor $+$ strength FiLM), while VRT-T uses the generic branch (strength FiLM only, no warp or canonical anchor), as its transformer body is not flow-aligned. No backbone uses LPD-prior or LPD-fusion components in the correction branch, and those exist only in the \fulllpd{} ablation (Sec.~\ref{sec:supp_lpd_ablation}).

\subsection{Backbones}
\label{sec:supp_repro_hosts}
\noindent\textbf{MambaTM} follows the public architecture with $16$ base features and $6$ blocks per stage. Guided Mamba blocks build a multi-scale latent using the backbone's internal learned-latent-phase-distortion (LPD) representation, and the corrector reads the post-aggregation, pre-decoder latent (Supplementary Fig.~\ref{fig:insertion}).

\noindent\textbf{VRT-T} is a reduced VRT preset with shallow feature extraction, $4\times$ spatial reduction, a body of $5$ factorized spatial-plus-temporal attention blocks (embed dims $24/48/128$, $4$ heads, FFN ratio $4$, no deformable convolution or flow warping), and a reconstruction head with an input residual ($\approx$1.9\,M parameters). The corrector taps the post-norm body output ($1/4$ resolution, $128$ channels), and both streams share the reconstruction head.

\noindent\textbf{SimpleUNet3D} is a four-level 3D U-Net (channels $32{\to}64{\to}128{\to}256$, two $\mathrm{Conv3d}{+}\mathrm{GroupNorm}{+}\mathrm{GELU}$ layers per level, spatial-only stride-$(1,2,2)$ downsampling and transposed-convolution upsampling, residual output, $\approx$7.0\,M parameters). The corrector taps the $1/8$-resolution bottleneck ($256$ channels).

\subsection{Training configurations}
\label{sec:supp_repro_train}
The nine original twin pairs use Adam ($\beta{=}(0.9,0.99)$, $\varepsilon{=}10^{-8}$), initial learning rate $10^{-4}$ with gradual warmup for the first $2{,}500$ iterations followed by cosine annealing with warm restarts, batch size $1$, seed $3275$ for both twins, checkpoints every $1{,}000$ iterations, and validation every $2{,}000$ iterations. MambaTM twins are trained with the backbone objective of the main paper, with $\eta{=}0.01$ (LPIPS, VGG backbone), $\mu{=}0.2$, and $\kappa{=}0.01$. VRT-T and SimpleUNet3D twins use the Charbonnier term ($\eta{=}\mu{=}0$). The trainers also contain an optional Laplacian-pyramid edge term (weight $0.05$) that activates only after $300{,}000$ iterations. No run changes this setting, so the term is inactive in every reported run. For MambaTM, correction runs add $\mathcal R_{\mathrm{corr}}$ with weight $10^{-4}$ on the latent-edit magnitude and $10^{-4}$ on its frame-to-frame variation. The optional flow, canonical-consistency, and gate-sparsity terms of Sec.~\ref{sec:supp_backbone_configs} are disabled ($0$) in all primary runs. The original nine twin-pair training and evaluation runs used a single NVIDIA A100-SXM4 (40\,GB) GPU on a Slurm-managed Linux cluster, with $8$ CPU cores and $38$\,GB of host memory per job. The software stack was PyTorch~2.x with CUDA~12 and cuDNN~8.9.2, using the \texttt{mamba-ssm} selective-scan kernels for the MambaTM backbone.

\begin{table}[h]
\centering
\caption{Per-run training configuration (intended identical for each corrector run and its twin baseline run, except the ATSyn MambaTM learning-rate horizon marked $\dagger$). Crops are square, TSRWGAN test clips are fixed $15$-frame sequences, and ATSyn and TMT test sequences ($144$ and $80$ frames) are processed with windowed inference.}
\label{tab:supp_repro_train}
\small
\begin{tabular}{llccc}
\toprule
Backbone & Dataset & Crop & Frames & Cosine horizon \\
\midrule
MambaTM & ATSyn & $256^2$ & 16 & 110{,}000 ($80{,}000^{\dagger}$) \\
MambaTM & TSRWGAN & $240^2$ & 15 & 110{,}000 \\
MambaTM & TMT & $192^2$ & 16 & 110{,}000 \\
VRT-T & ATSyn & $192^2$ & 16 & 80{,}000 \\
VRT-T & TSRWGAN & $240^2$ & 15 & 110{,}000 \\
VRT-T & TMT & $192^2$ & 16 & 110{,}000 \\
SimpleUNet3D & ATSyn & $256^2$ & 16 & 60{,}000 \\
SimpleUNet3D & TSRWGAN & $240^2$ & 15 & 110{,}000 \\
SimpleUNet3D & TMT & $192^2$ & 16 & 110{,}000 \\
\bottomrule
\end{tabular}\\[2pt]
{\footnotesize $^{\dagger}$Bare-baseline horizon; the \geo{} run uses $110{,}000$.}
\end{table}

\subsection{Twin-run protocol and baseline purity}
\label{sec:supp_repro_twin}
Each (backbone, dataset) cell trains two runs from scratch with the same seed and intended data ordering, augmentation and paired iterations, namely the twin baseline run (correction pathway disabled) and the \lecat{} run. Disabling the pathway removes it at construction time, so the baseline twin is the pure backbone with zero added parameters. It is not a gated-off corrector, and the reported gains never use the corrected model's internal uncorrected decode as the comparison point. Checkpoints are paired by exact training iteration (the intersection of both runs' saved checkpoints). The learning-rate schedule is shared in every cell except ATSyn MambaTM, where the baseline uses an $80$k cosine horizon and \geo{} a $110$k horizon (Table~\ref{tab:supp_repro_train}). The gain there is already positive before the baseline's $80$k restart ($+0.105$\,dB at $77$k, Table~\ref{tab:sensB_wms}).

\subsection{Checkpoint selection and held-out evaluation}
\label{sec:supp_repro_eval}
Validation sweeps evaluate matched checkpoint pairs on the validation split only (a deterministic $70\%$ subsample of common iterations for the larger sweeps), and the primary checkpoint is chosen by the frozen validation-only rule with the artifact filter of Sec.~\ref{sec:supp_checkpoint_selection}. The selected iterations for the main MambaTM \geo{} runs are $83{,}000$ (ATSyn) and $37{,}000$ (TSRWGAN). Held-out test evaluation loads the twin checkpoints at the selected iteration and processes full test sequences with temporally windowed, spatially tiled inference. PSNR and SSIM are computed on $[0,255]$ RGB frames and LPIPS with a VGG backbone on $[-1,1]$ inputs, per video and per turbulence regime. Paired statistics (bootstrap confidence intervals, win rates, Wilcoxon tests) follow Sec.~\ref{sec:supp_checkpoint_selection}. The temporal suite (Table~\ref{tab:temporal} of the main paper, $45$ held-out videos, $80$-frame clips, ground-truth-seeded Kanade--Lucas--Tomasi tracks) and the mechanism suite ($90$ balanced clips) follow Secs.~\ref{sec:supp_temporal_qual} and~\ref{sec:mechanism}.

\subsection{Reproduction checklist}
\label{sec:supp_repro_checklist}
\begin{enumerate}\itemsep0.1em
\item Build the LMDB training/validation/test splits for ATSyn, TSRWGAN, and TMT with the counts of the main paper (Experiments).
\item For each backbone and dataset, train the twin baseline run and the \lecat{} run from scratch with the shared optimizer settings and Table~\ref{tab:supp_repro_train}, using the per-backbone corrector configuration of Secs.~\ref{sec:supp_repro_corrector}--\ref{sec:supp_repro_hosts}.
\item Sweep matched checkpoint pairs on validation only and select the primary iteration with the frozen rule of Sec.~\ref{sec:supp_checkpoint_selection}.
\item Evaluate the selected pair on the held-out test split (windowed inference, PSNR/SSIM/LPIPS as above) and compute paired per-video statistics.
\item Run the temporal suite and the mechanism suite on the specified held-out subsets.
\end{enumerate}

\section{Ablations and attribution}
\label{sec:supp_attribution}\label{sec:attribution}

\noindent\textbf{What the original component study compares.}
Table~\ref{tab:variant_context} places the MambaTM component variants on both evaluated datasets. On ATSyn, warp-and-canonical \geo{} has the largest paired gain among the saved variants for PSNR, SSIM, and LPIPS. That observation motivated the main geometry-aware configuration, but it is not an isolated estimate of the value of geometry. The generic branch has fewer added parameters, and the ATSyn variants were selected at different updates with separately trained twins. On TSRWGAN, the generic branch has larger PSNR and LPIPS gains, while \geo{} has the larger SSIM gain. The reversal rules out a dataset-independent ranking of the structural ingredients. The full-LPD variant was evaluated on ATSyn only, where it improves PSNR but worsens LPIPS relative to its own twin. The backbone's original LPD pathway remains present in every MambaTM model. The label ``no LPD'' describes only conditioning within the added corrector branch.

\begin{table}[t]
\caption{\textbf{MambaTM correction-branch variants at their own selected checkpoints.} Every gain compares a variant with its separate, matched-update twin, and a positive LPIPS gain means lower LPIPS. The ATSyn best paired gain and the TSRWGAN reversal are both shown. Different checkpoints and capacities prevent a causal structure-versus-capacity reading. Full per-regime results are given in Sec.~\ref{sec:supp_lpd_ablation}.}
\label{tab:variant_context}
\centering\footnotesize\setlength{\tabcolsep}{4.5pt}
\begin{tabular}{@{}lccccccl@{}}
\toprule
 & Added & \multicolumn{3}{c}{ATSyn ($N=100$)} & \multicolumn{3}{c}{TSRWGAN ($N=1000$)} \\
\cmidrule(lr){3-5}\cmidrule(l){6-8}
Corrector branch & params & Iter & $\Delta$PSNR & LPIPS gain & Iter & $\Delta$PSNR & LPIPS gain \\
\midrule
Generic (no warp/canon) & $0.076$M & 36k & $+0.123$ & $+0.0026$ & 35k & $+0.552$ & $+0.0069$ \\
\geo{} (warp/canon) & $0.213$M & 83k & $+0.366$ & $+0.0195$ & 37k & $+0.412$ & $+0.0012$ \\
Full LPD conditioning & -- & 99k & $+0.062$ & $-0.0037$ & \multicolumn{3}{c}{not evaluated} \\
\bottomrule
\end{tabular}
\end{table}

\noindent\textbf{What the output study attributes.}
The distinction among $B$, $U$, $C$, and $Y$ (Sec.~\ref{sec:mechanism}) matters because an output difference across two trained models is not the edit inside one model. Table~\ref{tab:attribution_boundary} separates those questions. The $r{=}0.48$ statistic measures spatial association of $|Y-B|$ with $|B-y|$ and does not measure the internal candidate $C-U$. The final applied $Y-U$ is effectively zero at the selected MambaTM checkpoint, so the main $Y-B$ gain cannot be credited to an inference-time edit there. A training-time role for the pathway remains possible but unproved. A matched-capacity, equal-compute intervention is needed to identify it.

\begin{table}[t]
\caption{\textbf{Four outputs, distinct attribution questions (ATSyn MambaTM \geo{}).} $B$ is the separately trained bare-backbone twin, $U$ and $C$ share the \lecat{} checkpoint and decoder, and $Y$ is the final blend. These quantities cannot be substituted for one another.}
\label{tab:attribution_boundary}
\centering\footnotesize\setlength{\tabcolsep}{3.5pt}
\begin{tabular}{@{}p{0.13\columnwidth}p{0.30\columnwidth}p{0.46\columnwidth}@{}}
\toprule
Contrast & Question & Observation \\
\midrule
$Y-B$ & Jointly trained system vs.\ twin & $+0.366$\,dB PSNR at the selected ATSyn pair. \\
$Y-B$ & Separate-run spatial association & $|Y-B|$ versus $|B-y|$ correlation $r=0.48$ on 90 clips. \\
$C-U$ & Pre-blend candidate within one model & No direct candidate/error-map statistic is available. \\
$Y-U$ & Edit actually applied at inference & Maximum per-video PSNR difference $1.2\times10^{-7}$\,dB on 100 clips. \\
\bottomrule
\end{tabular}
\end{table}

\begin{figure}[t]
\centering
\includegraphics[width=0.88\textwidth]{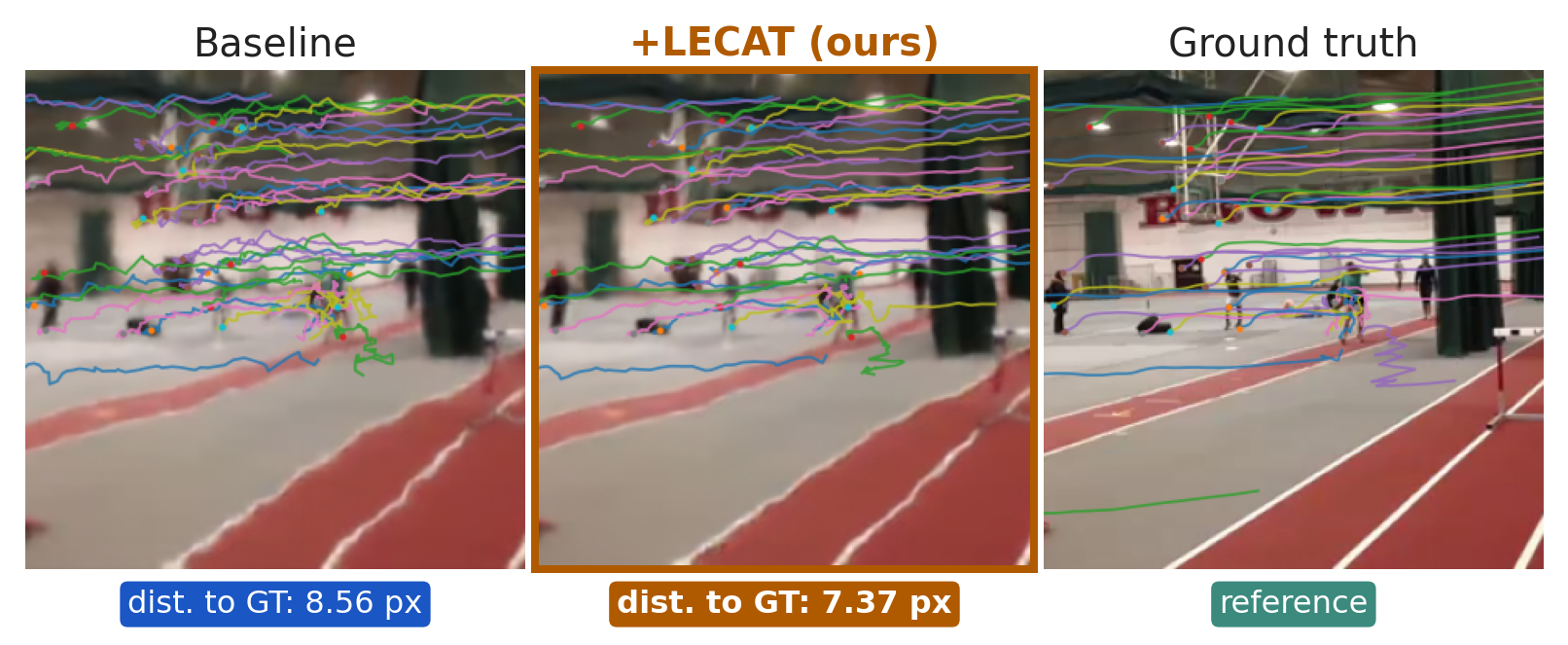}
\caption{\textbf{GT-referenced tracks on one ATSyn clip.} Identical GT-seeded KLT points are followed in the separately trained MambaTM twin and \geo{} output. Mean trajectory deviation from GT is $8.56\to7.37$\,px on this clip, and main-paper Table~\ref{tab:temporal} reports the valid-cohort comparison ($41/45$ videos). The panel compares twin outputs and does not isolate a final applied edit.}
\label{fig:gt_tracks_selected}
\end{figure}

\noindent\textbf{Temporal fidelity versus visual smoothness.}
The original ATSyn temporal table contains raw jitter/flow metrics and GT-referenced checks on the valid tracked cohort. Lower jitter alone can reward an over-smoothed sequence or a changed set of surviving tracks. The MambaTM \geo{} result in main-paper Table~\ref{tab:temporal} is stronger because GT trajectory deviation and GT-relative warp and slice measures also move toward the reference on its $41/45$ valid clips. Figure~\ref{fig:gt_tracks_selected} illustrates one of those clips but does not establish the population result by itself. VRT-T's raw stability gains do not imply identical GT fidelity, and the two backbones' configurations cannot be used as a controlled geometry ablation.

\noindent\textbf{Operating point, data, and output gate.}
At the ATSyn MambaTM high-baseline checkpoint ($77$k), the paired gain is $+0.105$\,dB, against $+0.366$\,dB at the selected $83$k checkpoint. Both are positive. On the independent-source TMT dataset, using $3\times$ the small-data training subset yields smaller selected-checkpoint PSNR gains (Table~\ref{tab:tmtbox_trajectory}). The 27k row uses 300 test videos and the later rows 210, so these values are separate operating points rather than a same-support learning curve. In an earlier TSRWGAN evaluation setup, an ungated variant gives $-0.128$\,dB under strong turbulence and only $+0.059$\,dB overall relative to its bare baseline, with an interval crossing zero (Table~\ref{tab:outgate_ablation}). No gated variant was run in that setup, so this motivates a controlled gate comparison but does not show that the gate prevents regression.

\subsection{Why a near-zero final edit does not identify the training mechanism}
At one output pixel, write the final prediction as $Y=U+\lambda(C-U)$, with all three terms depending on the trainable parameters $\vartheta$ during joint optimization. Its differential is
\begin{equation}
\mathrm dY=\mathrm dU+\lambda(\mathrm dC-\mathrm dU)+(C-U)\,\mathrm d\lambda.
\label{eq:training_path_differential}
\end{equation}
Thus a negligible $Y-U$ at the \emph{selected} MambaTM checkpoint does not imply that the candidate branch, gate, or their gradients were negligible earlier in training. Conversely, Eq.~\eqref{eq:training_path_differential} does not prove that those gradients caused the difference from the separately trained twin $B$, because the optimizer path, initialization coupling, numerical variability, and learning-rate-horizon exception also matter. What the data support directly is narrower, but still useful. The selected MambaTM inference result is essentially $U$, while the separately trained twin gives a lower output score. Measuring a causal training contribution requires a matched-budget intervention that removes or replaces the branch throughout training, not simply disabling it after training.

\subsection{Selection, source overlap, and what each metric answers}
Four ATSyn validation sources share identical GT video content with test sources. Since validation selected the checkpoints, those test rows are not independent of selection. Table~\ref{tab:overlap_integrated} removes the known colliding test videos while keeping every checkpoint fixed. The sign and interval of the paired gain persist for the three primary ATSyn backbones. This is a sensitivity check on one known overlap, not a new test split or proof that all source families are disjoint.

\begin{table}[t]
\caption{\textbf{Fixed-checkpoint ATSyn sensitivity after removing known GT-content collisions with validation.} No checkpoint is reselected. VRT-T's 90-video support contains three of the four collisions, and the other backbones' 100-video support contains all four. Values are paired PSNR gains with video-bootstrap 95\% intervals (Sec.~\ref{sec:supp_overlap}).}
\label{tab:overlap_integrated}
\centering\footnotesize\setlength{\tabcolsep}{5pt}
\begin{tabular}{@{}lccccc@{}}
\toprule
Model & Checkpoint & All $N$ & All $\Delta$PSNR & Reduced $N$ & Known overlaps removed $\Delta$PSNR \\
\midrule
MambaTM-\geo{} & 83k & 100 & $+0.366$ $[+0.312,+0.423]$ & 96 & $+0.361$ $[+0.308,+0.415]$ \\
VRT-T & 30k & 90 & $+0.202$ $[+0.165,+0.241]$ & 87 & $+0.204$ $[+0.166,+0.243]$ \\
SimpleUNet3D & 26k & 100 & $+0.030$ $[+0.020,+0.041]$ & 96 & $+0.028$ $[+0.018,+0.039]$ \\
\bottomrule
\end{tabular}
\end{table}

The measurements answer different residual-error questions. Table~\ref{tab:evidence_boundaries} makes the support and remaining ambiguity explicit. Framewise PSNR/SSIM/LPIPS establish reconstruction differences, not the physical type of each remaining distortion. GT-referenced trajectories directly probe displacement on a tracked subset, while raw jitter and flow-TV can improve through smoothing. The spatial output-pair association cannot locate a potential within-model correction, and direct $C-U$ maps would be needed for that. Keeping these measurements separate prevents a stronger mechanism claim than any single measurement supports.

\begin{table}[t]
\caption{\textbf{Evidence boundary by measured quantity.} The paper's residual-error descriptions are motivated by turbulence physics, and only the listed quantities are measured directly.}
\label{tab:evidence_boundaries}
\centering\footnotesize\setlength{\tabcolsep}{3pt}
\begin{tabular}{@{}p{0.30\columnwidth}p{0.30\columnwidth}p{0.31\columnwidth}@{}}
\toprule
Question & Direct measure & Limit \\
\midrule
Frame quality & Paired PSNR, SSIM, LPIPS & Does not identify a unique geometric cause. \\
Track fidelity & KLT deviation vs.\ GT on 41 MambaTM clips & Four clips lack valid tracks. \\
Raw stability & Jitter, flow-TV & Can reward smoothing or changed track survival. \\
Output-pair association & $|Y-B|$ vs.\ $|B-y|$ on 90 clips & Between-run measure, neither $C-U$ nor $Y-U$. \\
Real capture & One no-GT KLT example & Cannot rank restoration fidelity. \\
\bottomrule
\end{tabular}
\end{table}

\noindent\textbf{Boundaries of the external comparison.}
The RMFAT comparison in main-paper Table~\ref{tab:rmfat} uses the same test videos, ground-truth frames and scorer as every other row, with RMFAT run under its own recursive inference. It is an absolute system comparison across different architectures, training data and budgets, not a general ranking. The main numerical claim is narrower. Separately trained twins of the \emph{same} backbone improve under the recorded protocols, with one schedule exception and unequal compute. Main-paper Table~\ref{tab:external} reports absolute quality and measured inference cost for one ATSyn MambaTM pair, so the reader can assess the size of the paired gain at its operating point. A broader common-support leaderboard and an equal-compute control are needed for a general cross-method ranking.

\section{Selected implementation and evaluation details}
\label{sec:supp_selected_protocol}\label{sec:selected_protocol}

\noindent\textbf{Correction interface.}
Each configuration reads a post-aggregation latent from its backbone and returns a residual in that latent's original channel dimension. The shared decoder is called on both uncorrected and corrected latents. The geometry-aware variant predicts bounded latent-resolution offsets, aligns seven temporal slots ($r=3$), projects to width $96$, uses four-head local slot attention with a two-layer FFN, applies strength FiLM, and adds a weighted canonical anchor before the output projection. The offset head, FiLM output, and canonical-bias output start at identity or zero, while the residual scale $\alpha$ is small but nonzero at initialization. These are established components assembled at the pre-decoder interface, not individually new alignment or attention operators. Table~\ref{tab:implementation_selected} gives the backbone insertion and gate initialization relevant to reproduction. Full configurations and objective weights are given in Sec.~\ref{sec:supp_repro}.

\begin{table}[!tbp]
\caption{\textbf{Selected implementation details from the trained configurations.} The output blend gate's final convolution starts with zero weights and the shown negative bias, so its sigmoid favors the uncorrected decode at initialization but does not make the corrected stream exactly zero. All variants have fixed parameters at test time.}
\label{tab:implementation_selected}
\centering\footnotesize\setlength{\tabcolsep}{5pt}
\begin{tabular}{@{}llllccc@{}}
\toprule
Backbone & Latent insertion & Branch type & Shared reconstruction & Width / radius & $\alpha$ initial & Output-gate bias \\
\midrule
MambaTM & post-aggregation, pre-decoder & warp/canon/FiLM & original decoder & $96/3$ & $0.15$ & $-1.25$ \\
VRT-T & post-norm body output & generic FiLM & reconstruction head & $96/3$ & $0.20$ & $-0.50$ \\
SimpleUNet3D & spatiotemporal bottleneck & warp/canon/FiLM & U-Net decoder & $96/3$ & $0.25$ & $-0.25$ \\
\bottomrule
\end{tabular}
\end{table}

\noindent\textbf{Twin comparison and selection.}
The bare-backbone twin and the jointly trained \lecat{} model use the same dataset, seed, augmentation, batch size and matched checkpoint iteration. The twins are separate optimization runs. An output from the internal uncorrected branch $U$ is never substituted for the bare twin $B$ in a reported gain. Validation checkpoints first pass a baseline-collapse filter (more than $0.15$\,dB below the local rolling median is discarded), then a fixed rank-sum rule across PSNR, SSIM and LPIPS gains selects a positive-gain primary operating point, with positive PSNR required at every supplied turbulence level. Test videos are not used to choose that point. A predefined high-baseline sensitivity uses the top decile of baseline validation PSNR. The $77$k ATSyn MambaTM row in the paper is this sensitivity checkpoint, before the baseline's $80$k learning-rate restart. Four ATSyn GT-content collisions between validation and test are disclosed, and Table~\ref{tab:overlap_integrated} reports the fixed-checkpoint result after their removal.

\noindent\textbf{Metrics and uncertainty.}
For PSNR and SSIM, a gain is the \lecat{} output minus the separate twin, and for LPIPS, where lower is better, the gain reverses that order. Paired confidence intervals resample independent videos, never their frames or pixels. They quantify variation across the evaluated video set at fixed trained checkpoints, not training-seed uncertainty. The temporal study uses 80-frame ATSyn clips and GT-seeded KLT tracks. MambaTM's valid cohort is $41/45$ videos, and per-video tracking failure is a limit on its reported population. Raw KLT jitter and dense-flow variation are reported alongside GT-referenced trajectory and warp/slice deviations so that a smooth but unfaithful output is not automatically called better. The one real BVI-CLEAR video has no GT, so its tracks remain illustrative.

\noindent\textbf{Cost and missing matched controls.}
The added MambaTM \geo{} branch has $0.213$M parameters ($+2.95\%$) and raises measured ATSyn inference time from $1.86$ to $2.21$ seconds per video on the reported H100 setting (main-paper Table~\ref{tab:external}). Reported training comparisons match updates but spend more compute on the corrected model. The generic MambaTM branch has $0.076$M parameters and is not a strict parameter match for \geo{}. A plain latent MLP or backbone widened to the same parameters/compute has not been evaluated under the same complete schedule. Consequently the validated twin gains support the value of the \emph{trained configuration} at the recorded operating points, not a unique causal attribution to alignment or canonicalization.

\noindent\textbf{Scope of the conclusions.}
Table~\ref{tab:questions_boundary} summarizes, for each question the paper addresses, the evidence reported here and the experiments that would extend it. The paired confidence intervals capture variation across test videos at fixed trained checkpoints. Seed-level variation, equal-compute controls, and broader external benchmarks are natural next steps.

\par\medskip\noindent\begin{minipage}{\textwidth}
\captionof{table}{\textbf{Evidence and future work by question.} The middle column lists the evidence reported in this paper, and the right column lists experiments that would extend it.}
\label{tab:questions_boundary}
\centering\footnotesize\setlength{\tabcolsep}{4pt}
\begin{tabular}{@{}p{0.25\textwidth}p{0.31\textwidth}p{0.34\textwidth}@{}}
\toprule
Question & Evidence in this paper & Future work \\
\midrule
Does \lecat{} improve trained backbones? & Nine within-backbone, matched-update pairs across three turbulence datasets, with video-level confidence intervals. & Seed-level variation, equal-compute comparisons, and other restoration tasks. \\
What drives the geometry-aware gain? & Variant ranking on ATSyn (\geo{} best) and TSRWGAN (generic branch best in PSNR and LPIPS), at separately selected checkpoints. & Same-site latent MLP and geometry ablations matched for parameters, schedule, and compute. \\
How does the final edit relate to MambaTM's gain? & $Y-B>0$ while measured $Y-U\approx0$ at the selected ATSyn checkpoint. The $r{=}0.48$ statistic concerns $Y-B$, not $C-U$. & Training-trajectory interventions, direct $C-U$ maps, and deployed-edit measurements for the other backbones. \\
Is temporal behavior more faithful to GT? & GT-relative tracking and slice/warp metrics on the valid ATSyn cohort, with raw jitter and flow metrics reported separately. & Full track-coverage accounting and replication beyond the $41/45$ MambaTM clips. \\
How does \lecat{} compare across systems and domains? & Absolute ATSyn MambaTM operating point and measured cost, a same-support RMFAT comparison, real no-GT examples, and the weaker reverse transfer. & A broader common-support external benchmark and calibrated out-of-domain evaluation. \\
\bottomrule
\end{tabular}
\end{minipage}

\FloatBarrier

\end{document}